\pdfoutput=1
\def\preprint{}
\documentclass[Afour,sageh,times]{sagej}
\usepackage{bm}
\usepackage{multirow,array}
\usepackage{tikz}
\usepackage{stfloats}   %
\usetikzlibrary{arrows.meta,positioning,calc,fit,backgrounds}
\definecolor{keyfill}{HTML}{FFF4C7}\definecolor{keyline}{HTML}{D9A21B}\definecolor{keyink}{HTML}{8A5A00}
\usepackage{algorithm}
\usepackage[noend]{algpseudocode}
\usepackage{listings}
\usepackage{xcolor}
\usepackage[hidelinks]{hyperref}

\def\journalname{The International Journal of Robotics Research}

\usepackage{latexml}
\iflatexml\else\input{ufca_ik_preprint}\fi

\newtheorem{lemma}{Lemma}
\newtheorem{proposition}{Proposition}
\newtheorem{conjecture}{Conjecture}

\newcommand{\ii}{\mathrm{i}}
\newcommand{\SE}{\mathrm{SE}}
\newcommand{\bv}[1]{\bm{#1}}
\definecolor{teal}{HTML}{008C82}
\definecolor{amber}{HTML}{C26A12}
\definecolor{violet}{HTML}{6B4FBB}
\usepackage{colortbl}
\definecolor{roleR}{HTML}{BFE3E0}\definecolor{roleE}{HTML}{F3D9B8}\definecolor{roleD}{HTML}{DEE2E6}
\definecolor{neutral}{HTML}{0072B2}
\newcommand{\CodeURL}{\url{https://anonymous.4open.science/r/trigo-ik-77D7}}
\newcommand{\NCandA}{5{,}346}

\newcommand{\NA}{4{,}045}
\newcommand{\SA}{19{,}380}
\newcommand{\NNonA}{827}
\newcommand{\NContA}{821}
\newcommand{\NNoConfA}{474}

\newcommand{\ExtraA}{4}

\newcommand{\FoundASel}{16{,}780}
\newcommand{\MissASel}{462}
\newcommand{\PctASel}{87}

\newcommand{\FoundACla}{5{,}947}
\newcommand{\MissACla}{2{,}763}
\newcommand{\PctACla}{31}

\newcommand{\FoundARouteA}{8{,}738}

\newcommand{\PathPctAFixed}{91}

\newcommand{\PathPctAFirst}{49}

\newcommand{\PathPctALast}{48}

\newcommand{\KeptAZero}{3{,}620}
\newcommand{\KeptAFive}{405}
\newcommand{\KeptAOther}{20}

\newcommand{\ContFlagA}{679}
\newcommand{\ContNoneA}{142}

\newcommand{\NCandB}{1{,}000}

\newcommand{\NB}{740}
\newcommand{\SB}{2{,}937}

\newcommand{\NContB}{213}

\newcommand{\ExtraB}{1}

\newcommand{\FoundBSel}{2{,}917}
\newcommand{\MissBSel}{5}

\newcommand{\ContFlagB}{202}
\newcommand{\ContNoneB}{11}

\newcommand{\NResBig}{2}
\newcommand{\NAB}{4{,}785}
\newcommand{\NStructReg}{220}
\newcommand{\NStructNone}{23}
\newcommand{\NManipA}{635}
\newcommand{\LinesNumpy}{283}
\newcommand{\LinesCpp}{783}
\newcommand{\KindGRef}{5{,}502}
\newcommand{\KindGCla}{1{,}624}

\newcommand{\KindGInst}{1{,}270}
\newcommand{\KindMeetRef}{5{,}940}

\newcommand{\KindMeetSel}{5{,}280}

\newcommand{\KindParRef}{4{,}348}

\newcommand{\KindParSel}{3{,}750}

\newcommand{\KindThruRef}{1{,}842}

\newcommand{\KindThruSel}{1{,}082}

\newcommand{\KindWrRef}{1{,}748}

\newcommand{\KindWrSel}{1{,}166}

\newcommand{\ChkN}{1{,}000}
\newcommand{\ChkGapLo}{2.1\times10^{-3}}
\newcommand{\ChkGapHi}{3.1\times10^{-14}}
\newcommand{\ChkEig}{3{,}200}
\newcommand{\ChkEigRobots}{200}
\newcommand{\ChkEigTol}{1.1\times10^{-11}}
\newcommand{\ChkRealSol}{3{,}592}
\newcommand{\ChkCondMed}{3\times10^{3}}
\newcommand{\ChkCondMax}{4\times10^{6}}

\newcommand{\NCAll}{38{,}000}
\newcommand{\NCReg}{35{,}914}

\newcommand{\PoolC}{260{,}006}

\newcommand{\FoundCSel}{260{,}005}

\newcommand{\MissCSel}{1}
\newcommand{\NCSelf}{2{,}000}

\newcommand{\NCSingOther}{86}
\newcommand{\NCOtherKept}{223}

\newcommand{\FixedCFallback}{23{,}945}
\newcommand{\NCombos}{28}
\newcommand{\NCRef}{1{,}540}

\newcommand{\SCRef}{10{,}735}
\newcommand{\CrxSixteen}{23}
\newcommand{\CrxTwelve}{285}

\newcommand{\ND}{2{,}000}

\newcommand{\PoolD}{7{,}158}
\newcommand{\NDRef}{300}
\newcommand{\SDRef}{1{,}104}
\newcommand{\HistD}{849 targets with 2 solutions, 800 with 4, 284 with 6, 59 with 8, 6 with 10, and 2 with 12}
\newcommand{\MaxSolD}{12}
\newcommand{\TimeUs}{23}
\newcommand{\TimeUsExact}{23.2}
\newcommand{\TimeHz}{43}
\newcommand{\TimeMean}{23.8}

\newcommand{\TimePNN}{39.0}
\newcommand{\TimeMax}{67}
\newcommand{\TimeQueries}{20{,}000}
\newcommand{\SolPerQuery}{3.56}
\newcommand{\InitUs}{0.33}
\newcommand{\TimeArms}{27--42}
\newcommand{\TimeSix}{27--42}
\newcommand{\TimeSeven}{25--47}
\newcommand{\TimeArmsPNN}{129}

\newcommand{\BrkRead}{2.8}
\newcommand{\BrkClosed}{1.5}
\newcommand{\BrkRefine}{2.7}
\newcommand{\BrkTotal}{24.7}

\newcommand{\TimeTwentyFour}{42.6}

\newcommand{\ThrOne}{35{,}300}
\newcommand{\ThrAll}{632{,}000}
\newcommand{\ThrCrxAll}{504{,}000}

\newcommand{\PyNumpy}{1.40}

\newcommand{\PyOld}{1.10}

\renewcommand{\NCAll}{59{,}000}
\renewcommand{\NCReg}{56{,}896}
\renewcommand{\PoolC}{399{,}958}

\renewcommand{\FoundCSel}{398{,}933}
\renewcommand{\MissCSel}{408}
\renewcommand{\NCSelf}{2{,}000}

\renewcommand{\NCSingOther}{104}
\renewcommand{\NCOtherKept}{1{,}429}

\renewcommand{\FixedCFallback}{22{,}395}
\renewcommand{\NCombos}{49}
\renewcommand{\NCRef}{2{,}270}

\renewcommand{\SCRef}{15{,}634}

\renewcommand{\TimeArms}{27--42}
\renewcommand{\TimeSix}{27--42}
\renewcommand{\TimeSeven}{25--47}
\renewcommand{\TimeArmsPNN}{200.2}

\newcommand{\NCChains}{55}
\newcommand{\NCChainsNone}{52}

\newcommand{\ClaCFound}{18{,}845}
\newcommand{\ClaCPool}{19{,}018}
\newcommand{\MissCSelGen}{406}
\newcommand{\NCOtherKeptGen}{1{,}128}
\newcommand{\NCFallback}{2}
\newcommand{\NSixArms}{8}

\newcommand{\RelWith}{872}
\newcommand{\RelWithout}{398}
\newcommand{\BenGen}{344}
\newcommand{\BenFail}{14}
\newcommand{\NExcLoops}{24}
\newcommand{\NExcLoopSol}{136}
\newcommand{\NExcTargets}{4{,}785}
\newcommand{\NExcSets}{28{,}710}
\newcommand{\TpRobots}{200}
\newcommand{\TpAngles}{50}
\newcommand{\TpDevCoef}{5.1\times10^{-15}}
\newcommand{\TpDevDet}{4.8\times10^{-12}}
\newcommand{\TpDevRel}{1.1\times10^{-11}}
\newcommand{\TpRouteRobots}{1{,}000}
\newcommand{\TpRouteSol}{3{,}592}
\newcommand{\TpQfPPct}{85.5}
\newcommand{\TpQfPLost}{91}
\newcommand{\TpQfPLostPct}{2.5}
\newcommand{\TpQtPLost}{2}
\newcommand{\TpQfEMax}{2.0\times10^{-8}}

\newcommand{\TpQtRatio}{1.8}
\newcommand{\TpCppEig}{15.3}
\newcommand{\TpCppPoly}{114}
\newcommand{\TpCppRobots}{988}
\newcommand{\TpCppSol}{3{,}544}
\newcommand{\TpCppLost}{82}
\newcommand{\BrkCoef}{2.8}
\newcommand{\BrkEig}{15.0}
\newcommand{\BrkCoefPct}{11}
\newcommand{\CmpTargetsA}{20{,}000}
\newcommand{\CmpRegA}{19{,}998}
\newcommand{\CmpPoolA}{71{,}096}

\newcommand{\CmpIkgeoAccA}{19{,}998}

\newcommand{\CmpIkgeoFoundA}{2{,}236}

\newcommand{\CmpIkgeoPctA}{3.1}
\newcommand{\CmpIkgeoNearPctA}{75.1}

\newcommand{\CmpSsikCAccA}{19{,}998}

\newcommand{\CmpSsikCFoundA}{71{,}095}

\newcommand{\CmpSsikPyAccA}{19{,}998}

\newcommand{\CmpSsikPyFoundA}{71{,}095}

\newcommand{\CmpTimeOursA}{26.3}   %
\newcommand{\CmpTimeOursLibA}{24.0}   %
\newcommand{\CmpTimeIkgeoA}{8{,}050}
\newcommand{\CmpTimeSsikCA}{197}
\newcommand{\CmpTimeSsikPyA}{879}

\newcommand{\CmpRegBone}{4{,}045}
\newcommand{\CmpPoolBone}{19{,}384}
\newcommand{\CmpEaikAccBone}{756}
\newcommand{\CmpEaikPoolBone}{3{,}698}
\newcommand{\CmpEaikFoundBone}{3{,}452}

\newcommand{\CmpIkgeoAccBone}{4{,}045}

\newcommand{\CmpIkgeoFoundBone}{6{,}441}

\newcommand{\CmpSsikCAccBone}{4{,}045}

\newcommand{\CmpSsikCFoundBone}{14{,}987}

\newcommand{\CmpSsikCPctBone}{77.3}

\newcommand{\CmpSsikPyAccBone}{4{,}045}

\newcommand{\CmpSsikPyFoundBone}{18{,}530}

\newcommand{\CmpSsikPyPctBone}{95.6}

\newcommand{\CmpIkgeoCfTargetsBone}{576}
\newcommand{\CmpIkgeoCfFoundBone}{2{,}036}
\newcommand{\CmpIkgeoCfPoolBone}{2{,}696}

\newcommand{\CmpIkgeoOneFoundBone}{4{,}342}
\newcommand{\CmpIkgeoOnePoolBone}{13{,}388}

\newcommand{\CmpIkgeoTwoFoundBone}{63}
\newcommand{\CmpIkgeoTwoPoolBone}{3{,}300}

\newcommand{\CmpTimeOursBone}{28.5}   %
\newcommand{\CmpTimeEaikBone}{11.7}
\newcommand{\CmpTimeIkgeoBone}{333}
\newcommand{\CmpTimeSsikCBone}{345}
\newcommand{\CmpTimeSsikPyBone}{2{,}970}
\newcommand{\CmpTimeIkgeoCfBone}{2.8}

\newcommand{\CmpRegBtwo}{740}
\newcommand{\CmpPoolBtwo}{2{,}938}
\newcommand{\CmpEaikAccBtwo}{89}
\newcommand{\CmpEaikPoolBtwo}{370}
\newcommand{\CmpEaikFoundBtwo}{344}

\newcommand{\CmpIkgeoAccBtwo}{740}

\newcommand{\CmpIkgeoFoundBtwo}{964}

\newcommand{\CmpSsikCAccBtwo}{740}

\newcommand{\CmpSsikCFoundBtwo}{2{,}554}

\newcommand{\CmpSsikCPctBtwo}{86.9}

\newcommand{\CmpSsikPyAccBtwo}{740}

\newcommand{\CmpSsikPyFoundBtwo}{2{,}830}

\newcommand{\CmpSsikPyPctBtwo}{96.3}

\newcommand{\CmpTimeOursBtwo}{26.6}   %
\newcommand{\CmpTimeEaikBtwo}{14.5}
\newcommand{\CmpTimeIkgeoBtwo}{1{,}520}
\newcommand{\CmpTimeSsikCBtwo}{255}
\newcommand{\CmpTimeSsikPyBtwo}{989}

\newcommand{\CmpFirstOurs}{0.36--0.38}   %
\newcommand{\CmpFirstEaik}{0.09}   %
\newcommand{\CmpSsikPrep}{46--75}   %
\newcommand{\CmpSsikPrepOther}{0.15}   %
\newcommand{\CmpSsikRatioA}{7.5}
\newcommand{\CmpMsIkgeoOneBone}{0.3}   %
\newcommand{\CmpMsIkgeoTwoA}{8}
\newcommand{\CmpMsIkgeoTwoBone}{16}
\newcommand{\CmpMsSsikPyMin}{0.9}   %
\newcommand{\CmpMsSsikPyMax}{3.0}

\newcommand{\CmpEaikGenPool}{1{,}096}
\newcommand{\CmpEaikSpecFound}{2{,}356}
\newcommand{\CmpEaikSpecPool}{2{,}602}
\newcommand{\CmpSsikCGenFound}{5{,}290}
\newcommand{\CmpSsikCGenPool}{5{,}506}
\newcommand{\CmpSsikCSpecFound}{9{,}697}
\newcommand{\CmpSsikCSpecPool}{13{,}878}

\newcommand{\CmpIkgeoCfPureFound}{396}
\newcommand{\CmpIkgeoCfPurePool}{396}

\newcommand{\CmpPoolAll}{93{,}418}
\newcommand{\CmpRawMiss}{8}   %

\begin{document}

\iflatexml\else\runninghead{Wan and Harada}\fi

\title{Unified, fast, and complete algebraic inverse kinematics for 6R manipulators}

\author{Weiwei Wan and Kensuke Harada}

\affiliation{Both authors are with the Graduate School of Engineering Science, The University of Osaka, Toyonaka, Osaka 560-0043, Japan.}

\makeatletter
\def\corrauth#1{\gdef\@corrauth{\footnotetext[0]{\par\vskip-3pt\sagesf\noindent\textbf{Corresponding author:} #1}}}
\makeatother
\corrauth{Weiwei Wan (wan.weiwei.es@osaka-u.ac.jp)}

\newcommand{\NManipSpecial}{1{,}375}
\renewcommand{\CodeURL}{\url{https://wanweiwei07.github.io/ufca_ik/}}
\begin{abstract}
Computing all inverse kinematics (IK) solutions of a general six-revolute (6R) manipulator is a long-standing
problem. The elimination method of Raghavan and Roth solves
it in principle, but the method has seen limited use for two reasons. The matrices of the elimination consist of long symbolic expressions
that have to be derived, and they become singular for the intersecting and parallel joint axes found in most
practical robots. This paper overcomes both obstacles. First, we show that the matrices need not be derived. Their
entries are coefficients of trigonometric polynomials and follow exactly from values of the forward kinematics at
a few equally spaced angles. Second, we merge two arrangements of the loop-closure equation that retain the same
three joint angles. Each arrangement yields six equations, and we show that together they provide eight
independent ones. When the angle of the middle retained joint is fixed, these equations form an $8\times8$
linear system for the eight products of the sines and cosines of the other two angles. No equation has to be
created by multiplication, which is the step that fails in the classical elimination. We show that the
intersecting and parallel axes that cause this failure do not affect the merged system. When a rank test rejects
the retained joints, three other consecutive joints are retained. One multiplication serves as a fallback, and
we conjecture that the solver is then complete for every geometry. The solver treats general and special geometry in the same way, requiring no classification of the
robot, no symbolic derivation, and no generated code. It can be applied to a new robot at once, including a
seven-axis arm with any joint held at any angle. A
C++ implementation computes all solutions in \TimeUs\,$\mu$s for general geometry and \TimeArms\,$\mu$s for
commercial six-axis arms. In experiments on \ND\ random manipulators, \NManipSpecial\ manipulators with special
geometry, and 15~commercial arms, it finds every solution of a multistart numerical reference. \iflatexml\newline\fi Project page:
\CodeURL.
\end{abstract}


\maketitle

\begin{figure*}[!b]
\centering
\iflatexml
\includegraphics[width=\textwidth]{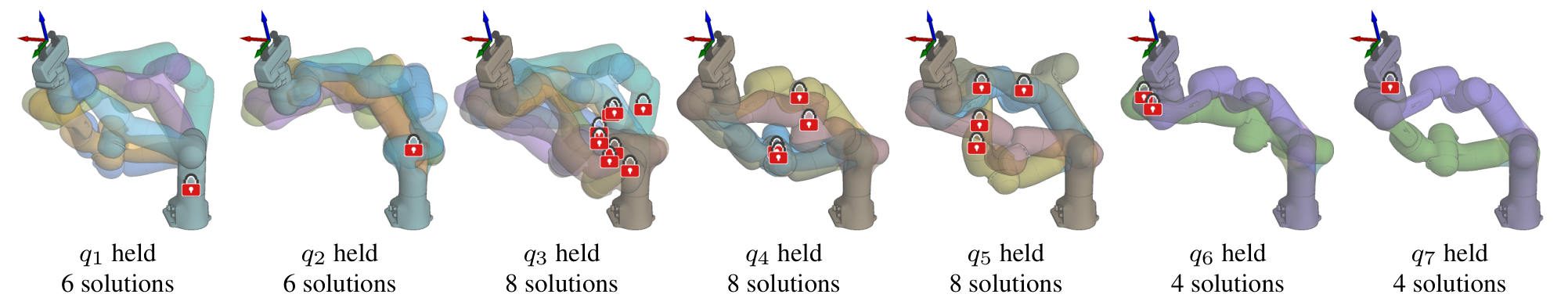}
\else
{\footnotesize\setlength{\tabcolsep}{0pt}\renewcommand{\arraystretch}{0.95}%
\begin{tabular}{@{}c@{}}\includegraphics[width=0.138\textwidth]{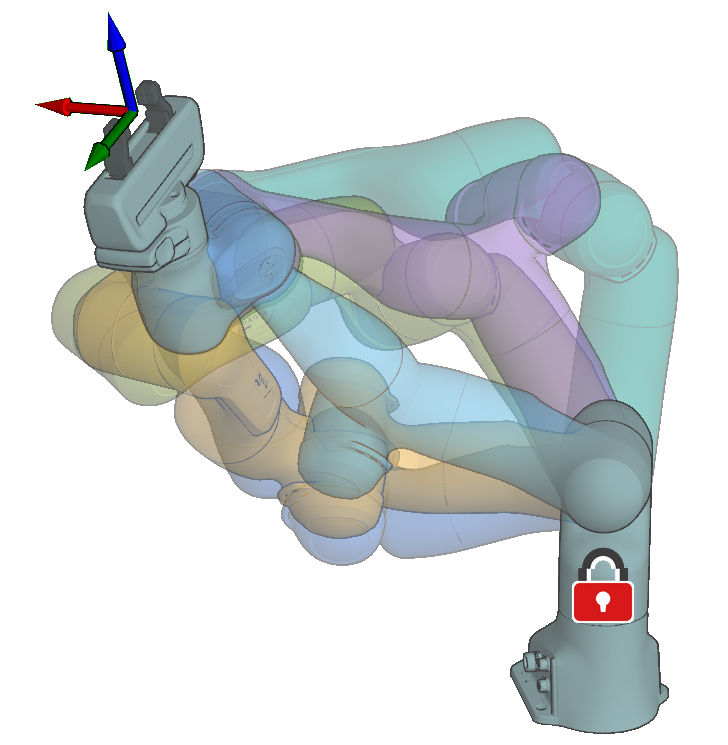}\\[-1pt]$q_1$ held\\6 solutions\end{tabular}%
\begin{tabular}{@{}c@{}}\includegraphics[width=0.138\textwidth]{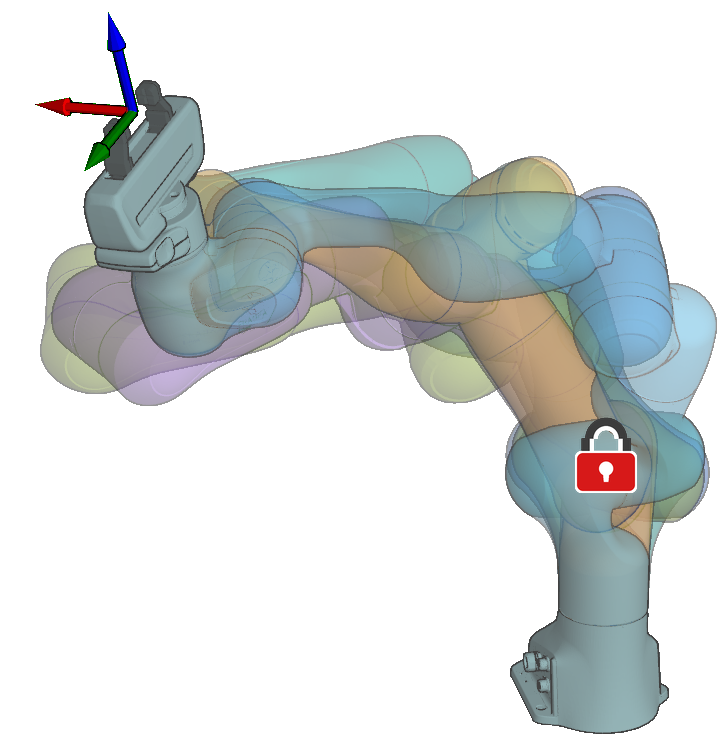}\\[-1pt]$q_2$ held\\6 solutions\end{tabular}%
\begin{tabular}{@{}c@{}}\includegraphics[width=0.138\textwidth]{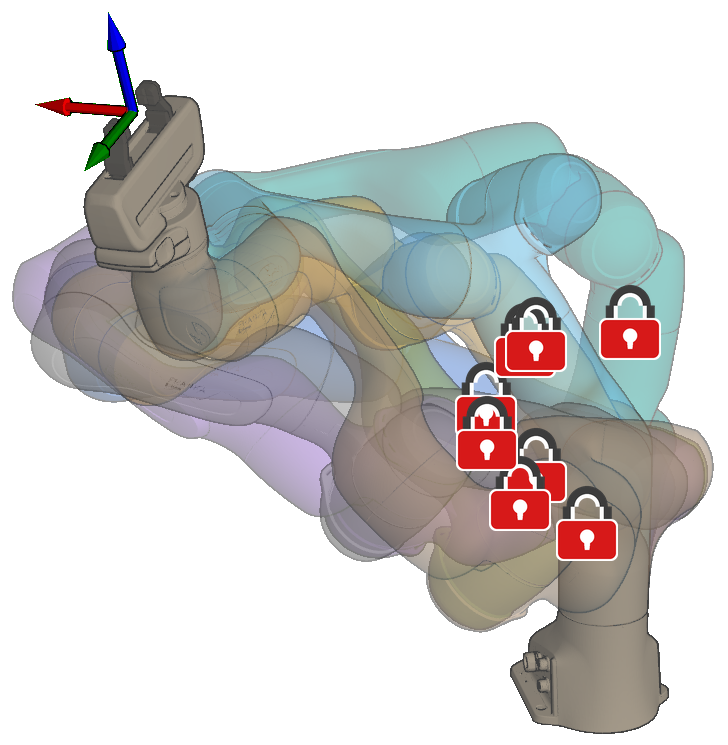}\\[-1pt]$q_3$ held\\8 solutions\end{tabular}%
\begin{tabular}{@{}c@{}}\includegraphics[width=0.138\textwidth]{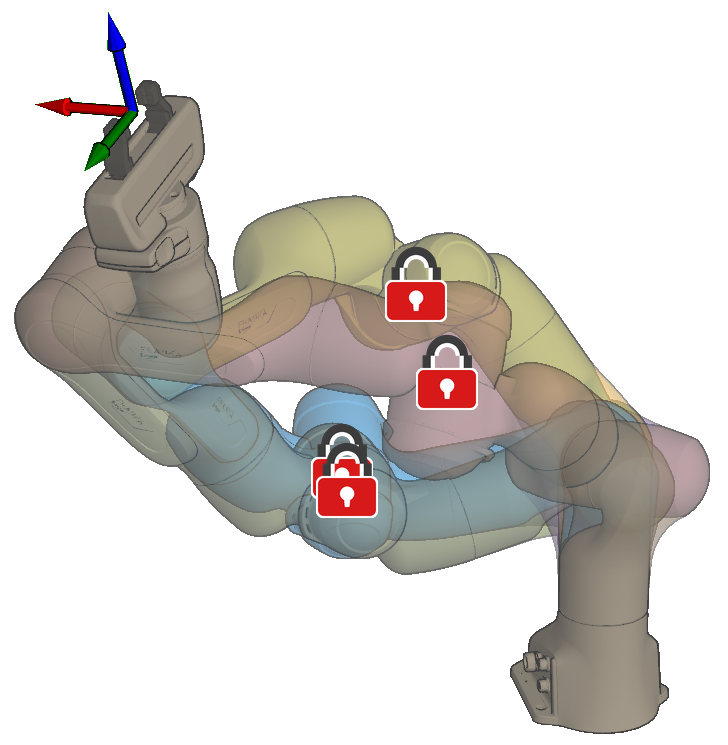}\\[-1pt]$q_4$ held\\8 solutions\end{tabular}%
\begin{tabular}{@{}c@{}}\includegraphics[width=0.138\textwidth]{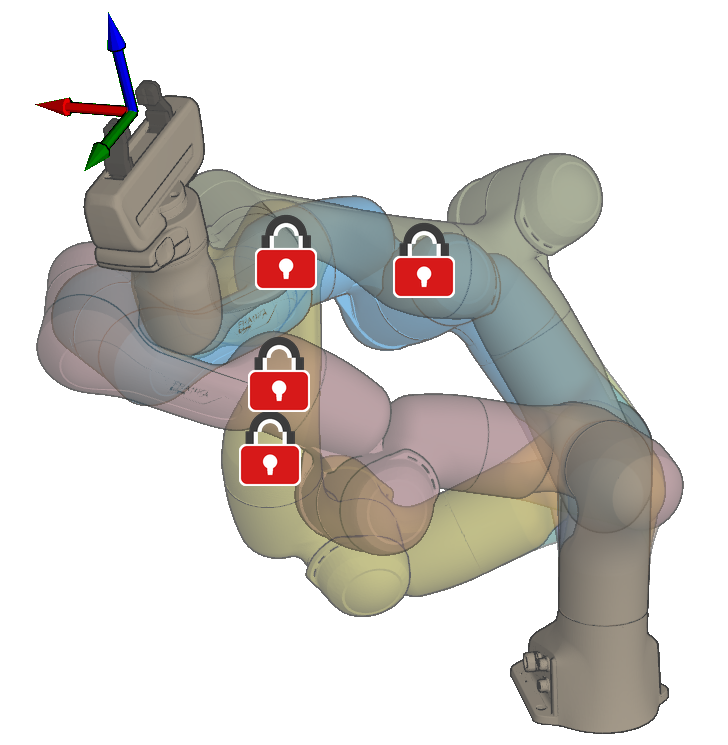}\\[-1pt]$q_5$ held\\8 solutions\end{tabular}%
\begin{tabular}{@{}c@{}}\includegraphics[width=0.138\textwidth]{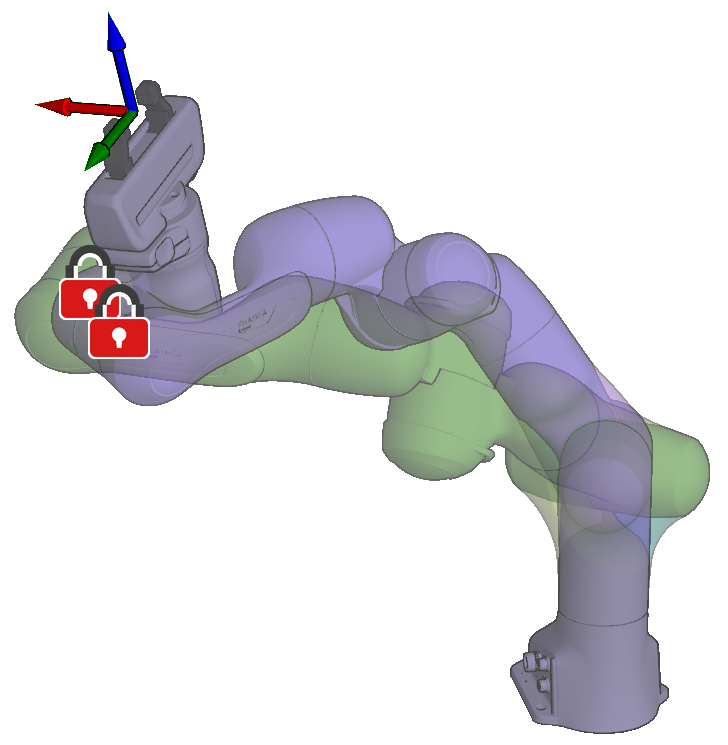}\\[-1pt]$q_6$ held\\4 solutions\end{tabular}%
\begin{tabular}{@{}c@{}}\includegraphics[width=0.138\textwidth]{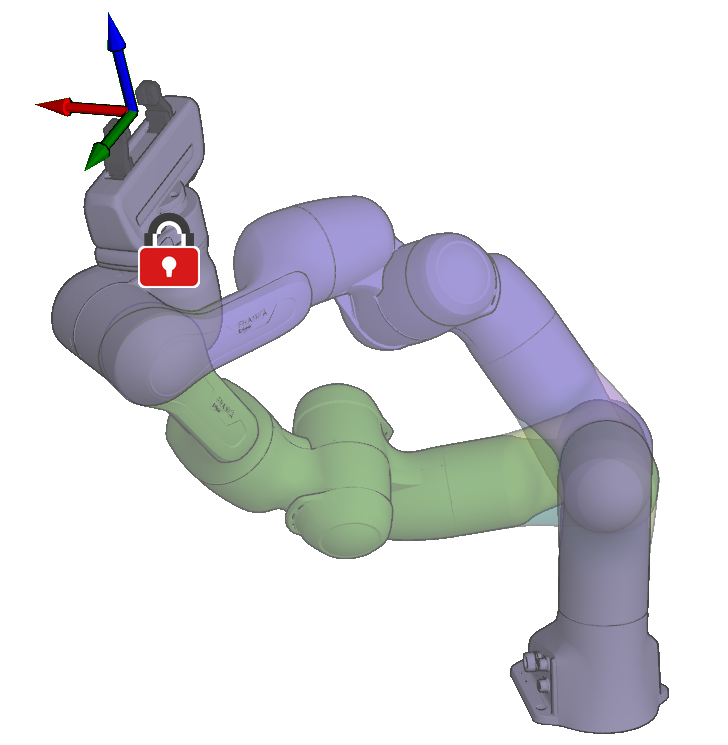}\\[-1pt]$q_7$ held\\4 solutions\end{tabular}%
}
\fi

\caption{A seven-axis arm with one joint held is a 6R manipulator, and each choice of the held joint gives a
different one. The panels show a Franka Research 3 (FR3) with each joint held in turn at its angle in one common
configuration. For one target pose, a single query of the proposed solver returns all IK solutions of each of the
seven chains. Padlocks mark the held joint, and the frame marks the target pose. By contrast, a solver based on a
classification of the robot would have to treat each of the seven manipulators separately, because each of them
has its own relations between the joint axes, and the target adds further relations.}
\label{fig:fr3held}
\end{figure*}
\section{Introduction}

A six-axis arm can usually reach a given end-effector pose in several joint configurations. There
are up to 8 of them for industrial arms with a spherical wrist and up to 16 for a general six-revolute (6R)
chain \citep{primrose1986,lee1988,manseur1989}. Many applications require
the complete set of these configurations and not merely one of them. Task and motion planners select among the
solutions in order to respect joint limits and avoid collisions, to remain close to the previous waypoint, or to
keep away from singularities. Sampling-based planners issue thousands of inverse kinematics (IK) queries for a
single planning problem. Moreover, the manipulator is often not one of the few geometries for which a closed-form
solution exists, and it may not even be fixed. Figure~\ref{fig:fr3held} shows an example. A common way to treat a
seven-axis arm is to hold one joint at a chosen angle, which leaves a 6R manipulator \citep{diankov2010}. Each
choice of the held joint and of its angle gives a different 6R geometry, and a planner may change this choice from
one query to the next. For the target of the figure, the seven choices of the held joint give between four and
eight solutions. An IK solver for these applications should therefore have the following three properties.
\begin{itemize}
\item \emph{Unified.} It treats every 6R geometry by the same computation, without a classification of the robot
  and without a derivation for each robot.
\item \emph{Fast.} It answers a query well within a control cycle.
\item \emph{Complete.} It returns every isolated solution, that is, every solution outside a continuum.
\end{itemize}

Existing solvers achieve at most two of these properties. Table~\ref{tab:related} lists the solver families with
the geometries that they accept, the solutions that they return, and the preparation that they require for each
robot. Closed-form solvers are complete and fast, but they
exist only for the geometries for which they were derived \citep{pieper1968,paden1985,diankov2010,elias2025}.
Iterative numerical solvers accept any geometry, but they return one solution per initial guess and cannot
certify that all solutions have been found \citep{buss2004,beeson2015}. Homotopy continuation reaches all
solutions of any geometry in theory, but it has to track many solution paths numerically for each query and is
not fast \citep{wampler1991,sommese2005}. The algebraic elimination method of \citet{raghavan1993}, which \citet{manocha1994} turned into a practical numerical
algorithm, is complete and general in principle. The method starts from the loop-closure equation. This equation expresses that the base, the six links, and
the target pose form a closed kinematic loop. Because the loop is closed, the loop-closure equation can be
written starting from any joint, and each starting joint gives a different order of elimination. In the usual
order of elimination, the method forms 14 quantities from this equation and eliminates the
angles $q_1$ and $q_2$ of the first two joints. It arrives at \emph{six} equations in the angles $q_3$, $q_4$,
and $q_5$. For a fixed $q_3$, these equations are linear in the eight products of the sines and cosines of
$q_4$ and $q_5$, namely $\cos q_4$, $\sin q_4$, $\cos q_5$, $\sin q_5$, and their four pairwise products. However, six equations cannot determine eight unknowns. Six additional equations are therefore
created by multiplying the six equations by a function of one of these angles. The twelve equations form a
$12\times12$ matrix polynomial in $q_3$. It is solved as a $24\times24$ eigenvalue
problem \citep{manocha1994} or, after further reduction, as an eigenvalue problem of the minimal size
16 \citep{kohli1993,liu2007,cao2023}.

Despite its generality, the method has seen limited practical use, for two reasons. First, the
entries of its matrices are lengthy symbolic expressions that have to be derived and implemented. Second, and
more importantly, \emph{the method degenerates for special geometry}. Its $12\times12$ matrix is singular for
every value of $q_3$ when certain pairs of adjacent axes intersect or are parallel. The same holds when certain
triples of consecutive axes intersect at a common point or are all parallel. The order of elimination decides which of these pairs and which triples matter.

Such relations arise from two sources. The design of the robot is one. Intersecting and parallel axes are the
rule rather than the exception, and in the usual order of elimination the matrix is singular for every arm with
a spherical wrist. Existing implementations therefore switch to another order when a singular matrix is
detected \citep{cao2023}. The target pose is the other source, and it is equally important. The axes of the last
and the first joints are adjacent in the closed kinematic loop, and their relation is determined by the target.
For example, the tool of a floor-mounted arm points vertically downward in top-down grasping. The axis
of the last joint is then parallel to the axis of the first joint. An order that has been chosen to suit the design
of the robot can therefore still fail for such targets. To the best of our knowledge, no previous work on the
elimination method explains which intersecting or parallel axes cause which failure. Nor does it state when an
order exists for which the matrix is not singular.

\begin{figure}[t]
\centering
\resizebox{\columnwidth}{!}{%
\begin{tikzpicture}[
  box/.style={draw=neutral, line width=0.6pt, rounded corners=1.5pt, fill=neutral!6, align=center,
              font=\footnotesize, inner sep=2pt},
  arr/.style={-{Stealth[length=1.5mm]}, line width=0.6pt, draw=black!70}]
\node[box, text width=24mm, minimum height=19mm] (imp) at (0,0)
  {\emph{Implicit form} $f(q)$,\\ a computable function such as a determinant, of degree $K$ in $\cos q$, $\sin q$};
\node[box, text width=22mm, minimum height=19mm] (ev) at (3.02,0) {};
\begin{scope}[shift={(2.12,-0.05)}, x=1.65mm, y=2.2mm]
  \draw[black!35, line width=0.3pt] (-0.3,1.6) -- (5.3,1.6);
  \draw[neutral!70!black, line width=0.6pt, domain=-0.3:5.3, samples=80, smooth]
    plot (\x, {1.6 + 0.9*sin(72*\x) + 0.5*cos(144*\x)});
  \foreach \j in {0,...,4}
    \fill[neutral!70!black] (\j, {1.6 + 0.9*sin(72*\j) + 0.5*cos(144*\j)}) circle (0.9pt);
  \node[font=\footnotesize, text=neutral!70!black, anchor=west, align=left, inner sep=0pt] at (6.0,1.6) {dots:\\ $f(\theta_j)$};
\end{scope}
\node[font=\footnotesize, align=center, anchor=north] at (3.02,-0.05)
  {Values at $2K{+}1$\\ equally spaced $\theta_j$};
\node[box, text width=24mm, minimum height=19mm] (dft) at (6.10,0)
  {These values give\\ the $2K{+}1$\\ coefficients $c_k$\\ of $f$ exactly};
\node[box, draw=black, fill=black!4, text width=84mm, align=center] (exp) at (3.05,-1.85)
  {\emph{Explicit form} $f(q)=\sum_{k=-K}^{K}c_k\,z^{k}$ with $z=e^{\ii q}$\\[1pt]
   Roots: eigenvalues $z$ of the companion matrix, $q=\arg z$ for $|z|=1$};
\draw[arr] (imp) -- (ev);
\draw[arr] (ev) -- (dft);
\draw[arr] (dft.south) -- (dft.south |- exp.north);
\node[anchor=south west, inner sep=0pt, font=\footnotesize] at ([yshift=1.5pt]imp.north west)
  {(a)\quad Trigonometric polynomial method};
\end{tikzpicture}}\\[4pt]
\resizebox{\columnwidth}{!}{%
\begin{tikzpicture}[
  box/.style={draw=neutral, line width=0.6pt, rounded corners=1.5pt, fill=neutral!6, align=center,
              font=\footnotesize, inner sep=2pt, text width=25mm, minimum height=14mm},
  key/.style={draw=keyline, line width=0.6pt, rounded corners=1.5pt, fill=keyfill, align=center,
              font=\footnotesize, inner sep=2pt, text width=25mm, minimum height=14mm},
  arr/.style={-{Stealth[length=1.5mm]}, line width=0.6pt, draw=black!70}]
\node[box] (p) at (0,0) {Equations of two arrangements,\\ by the method of~(a)};
\node[key] (q) at (3.05,0) {$q_4$ fixed: \emph{full-rank} $8\times8$ linear system\\ $A(q_4)\,\bv x=\bv b(q_4)$};
\node[box] (r) at (6.10,0) {Six relations on $\bv x$ are trigonometric polynomials in $q_4$};
\draw[arr] (p) -- (q); \draw[arr] (q) -- (r);
\node[anchor=south west, inner sep=0pt, font=\footnotesize] at ([yshift=1.5pt]p.north west)
  {(b)\quad Overview of the solver};
\end{tikzpicture}}
\caption{(a) Trigonometric polynomial method. A function $f(q)$ of the elimination is a trigonometric polynomial
of known degree $K$ in a joint angle $q$. Its $2K+1$ coefficients follow exactly from its values at $2K+1$
equally spaced angles, and no symbolic expression is derived (Section~\ref{sec:background}). (b) Overview of the
solver. The equations of two arrangements of the loop-closure equation are obtained in this way. For a fixed
middle angle $q_4$, they form a linear system for the vector $\bv x$, which holds the eight products of the
sines and cosines of $q_3$ and $q_5$ (Section~\ref{sec:merge}). The six relations that $\bv x$ must satisfy are
trigonometric polynomials in $q_4$, and their common roots are the angles $q_4$ of the solutions.}
\label{fig:idea}
\end{figure}
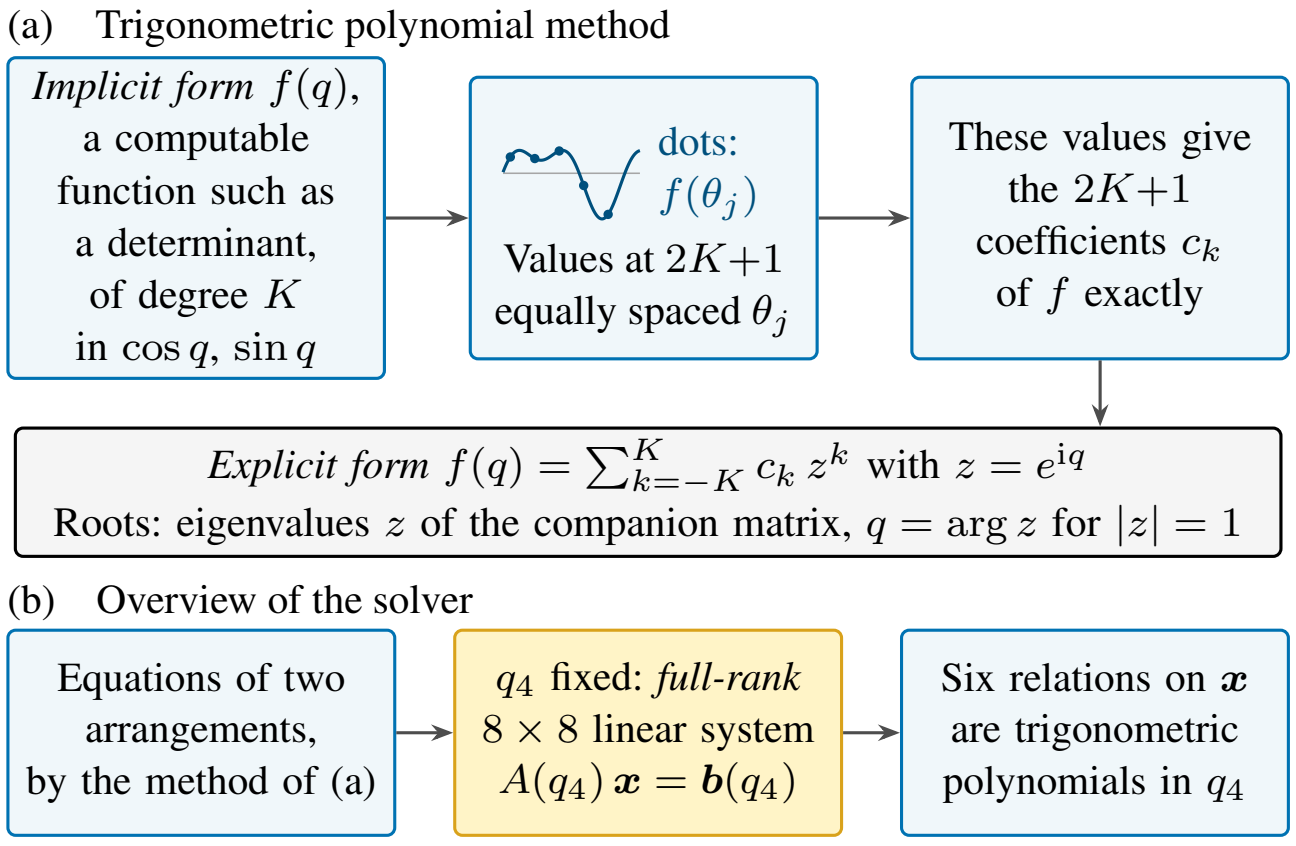
This paper overcomes both obstacles in two steps. The first step concerns the symbolic derivation. The entries of the matrices of the elimination are the coefficients of
trigonometric polynomials in the joint angles. The value of such a polynomial at given angles is easy to compute,
because it is a product of $4\times4$ matrices. The coefficients therefore follow exactly from values at a few
equally spaced angles. We refer to this approach as the trigonometric polynomial method.
Figure~\ref{fig:idea}(a) illustrates it. A function of the elimination is given in an implicit form, which can be
evaluated but is not expanded. Its values at $2K+1$ equally spaced angles give the $2K+1$ coefficients of its
explicit form exactly, where $K$ is the known degree of the function. The roots are then computed from the
explicit form. In this way, the matrix of the elimination and its
determinant are obtained exactly and without a single symbolic expression. The elimination then accepts any 6R
geometry without a derivation per robot.

The second step concerns special geometry. We first analyze which intersecting or
parallel axes make the matrix of the elimination singular. The analysis shows that the cause lies in the way in
which the method obtains its equations. It has six equations for eight unknown products, and it creates the
missing equations by multiplication. A single observation makes this step unnecessary. The loop-closure equation can
be arranged in two ways that retain the same three joint angles. The first arrangement is the classical one. Its
equations describe the axis of joint~6 as seen from link~2, and the angles $q_1,q_2$ are eliminated. In the
second arrangement, the equations describe the axis of joint~2 as seen from link~5, and the angles $q_6,q_1$ are
eliminated. Both arrangements retain $q_3,q_4,q_5$, but the two resulting sets of six equations are not
identical. They have exactly \emph{four} equations in common, in the sense that four independent linear
combinations of the first set are also linear combinations of the second. Together, the two sets therefore
contain $6+6-4=8$ independent equations. Eight is also the number of products of the
sines and cosines of two angles. Consequently, if the angle $q_4$ of the middle retained joint is fixed, the eight equations constitute a linear system $A(q_4)\,\bv x=\bv b(q_4)$ with a square matrix, which
we call the merged system. The
vector $\bv x$ holds the eight products associated with $q_3$ and $q_5$. For general
geometry, the matrix has \emph{full rank}, so that the merged system determines these products uniquely. No
additional equations are needed. The relations that make the matrix of the classical elimination singular do
not affect this system. The IK problem then reduces to finding the values of $q_4$ for which the entries of the
solution $\bv x$ are the sines and cosines of two angles and their products. Figure~\ref{fig:idea}(b)
summarizes these steps. The equations of the two arrangements are obtained from values, the merged system gives
$\bv x$ for a fixed $q_4$, and the six relations that $\bv x$ must satisfy determine $q_4$. The formulation is described here
for joints 3, 4, and 5. Because the loop-closure equation can be written starting from any joint, any three
consecutive joints of the loop can be retained, which gives six sets of retained joints.

The resulting solver is unified in the sense stated above. One formulation and one program handle general and
special geometry without a classification of the robot and without generated code. The absence of a
classification is essential, because the special cases cannot be listed in advance. There are three reasons.
First, the geometry may change during operation, as for the seven-axis arm of Figure~\ref{fig:fr3held}. The seven
choices of the held joint give seven manipulators with different relations between their axes, and the solver uses
four different sets of retained joints for them (Table~\ref{tab:arms}). A solver that relies on a classification
would need a separate case for each of these manipulators and for each held angle. The proposed solver treats all
of them by the same computation. Second, the target creates relations of its own.
Whether the axis of the last joint intersects the axis of the first joint or is parallel to it is not a property
of the robot. It is known only when the target is given, and it changes from target to target. Third, the special
cases are not limited to intersecting and parallel axes. Particular proportions of the links also make the
classical elimination fail (Section~\ref{sec:exp-special}), and an arm can be close to a special case without
belonging to it, such as an arm whose wrist axes miss a common point by a fraction of a millimeter
(Section~\ref{sec:exp-arms}). Moreover, intersecting and parallel axes alone do not provide a closed form. The
classical closed forms require a spherical wrist or three parallel axes, and several commercial arms have
neither. For these reasons, the proposed solver does not decide from the geometry which case is present. It applies
a rank test to each target instead (Section~\ref{sec:fallback}).

\begin{table*}[t]
\centering
\caption{IK solver families for six-axis arms}
\label{tab:related}
\footnotesize
\setlength{\tabcolsep}{3pt}
\begin{tabular*}{\textwidth}{@{\extracolsep{\fill}}lllllll@{}}
\toprule
Family & Type & Geometry & Guess & Returns & Preparation per robot & Special geometry\\
\midrule
Pieper, subproblems\textsuperscript{a} & Analytic (closed form) & Special only & No & All & Derivation per family & Required\\
IKFast\textsuperscript{b} & Analytic (generated code) & Solvable families & No & All & Generated code & Required\\
IK-Geo\textsuperscript{c} & Analytic + 1-D/2-D search & Any 6R & No & All, up to grid & Classification & Exploited\\
EAIK\textsuperscript{d} & Analytic (subproblems) & Solvable families & No & All & Classification & Required\\
ssik\textsuperscript{e} & Analytic + elimination & Any 6R & No & All & Classification, code & Exploited\\
CRX-specific\textsuperscript{f} & Algebraic / geometric & CRX family & No & All & Derivation per family & Required\\
Elimination\textsuperscript{g} & Algebraic, $24\times24$ eigenvalues & Any 6R & No & All & Symbolic, once & Degenerates\\
Homotopy\textsuperscript{h} & Global numerical (path tracking) & Any & No & All & None & Singular paths\\
Iterative\textsuperscript{i} & Local numerical & Any & Yes & One per seed & None & No issue\\
Learned\textsuperscript{j} & Data-driven & Trained robot & No & Samples & Training & No issue\\
\midrule
This paper & Algebraic, real $16\times16$ eigenvalues & Any 6R & No & All & None & No issue\\
\bottomrule
\end{tabular*}\\[2pt]
\parbox{\textwidth}{\footnotesize The column Guess states whether an initial guess is needed. In the last column, Required means that the solver works only for special geometry. Exploited means that it uses special geometry where present. Degenerates means that it fails for special geometry. Singular paths means that the solution paths that are tracked become singular for special geometry. \textsuperscript{a}\citet{pieper1968}; \citet{paden1985}. \textsuperscript{b}\citet{diankov2010}. \textsuperscript{c}\citet{elias2025}. \textsuperscript{d}\citet{ostermeier2025}. \textsuperscript{e}\citet{srinivasa2026}. \textsuperscript{f}\citet{carbonari2023}; \citet{abbes2024}. \textsuperscript{g}\citet{raghavan1993}; \citet{manocha1994}. \textsuperscript{h}\citet{tsai1985}; \citet{wampler1991}; \citet{sommese2005}. \textsuperscript{i}\citet{beeson2015}; \citet{yuan2025}; \citet{sundaralingam2023}. \textsuperscript{j}\citet{ames2022}.}
\end{table*}

The main contributions of this paper are as follows.
\begin{enumerate}
\item \emph{Elimination without symbolic derivation.} We show that the matrices of the Raghavan--Roth
  elimination are obtained exactly from values of the forward kinematics at equally spaced angles, as
  coefficients of trigonometric polynomials. The
  same holds for the determinant from which the first angle is computed. No symbolic expression has to be derived or implemented
  for a particular robot geometry. The solver can therefore be applied to a new robot at once, whereas a symbolic method
  first requires a derivation or generated code (Sections~\ref{sec:background} and~\ref{sec:exp-trigpoly}).
\item \emph{Merged formulation.} We show that two arrangements of the
  loop-closure equation with the same retained joints share four equations, so that together they provide eight
  independent ones. The count has a geometric origin. Both arrangements describe the same two lines, the
  axes of joints 2 and~6, so that six of their 14 quantities coincide, and four common equations remain after the
  elimination. For a fixed middle angle $q_4$, the eight equations form
  the merged system $A(q_4)\,\bv x=\bv b(q_4)$, an $8\times8$ linear system for the eight products of the sines
  and cosines of $q_3$ and $q_5$. For general geometry, this system has full rank and determines the eight
  products uniquely, which the six classical equations cannot do (Sections~\ref{sec:eight}
  and~\ref{sec:linsys}).
\item \emph{Unified, fast, and complete solver.} Of the eight equations of the merged system, at most six are
  independent if the axes of joints 3 and~5 intersect or are parallel for every value of $q_4$. The solver then
  retains three other consecutive joints, and a rank test selects one of the six possible sets for
  each target. We found one kind of geometry in which all six sets fail. For this geometry, a fallback extends the merged system
  by one multiplication. We conjecture that the fallback fails only for targets with
  infinitely many solutions. The solver is complete in this sense, and no exception was found in our
  experiments. For computation, the angle $q_4$ of every solution is a real eigenvalue of a real $16\times16$
  matrix, which is the smallest possible size, because a general 6R manipulator has up to 16 solutions. One
  program handles general and special geometry. A C++ implementation computes all solutions in
  \TimeUs\,$\mu$s on a single core for general geometry and \TimeArms\,$\mu$s for commercial six-axis arms
  (Sections~\ref{sec:fallback} to~\ref{sec:algorithm} and~\ref{sec:exp}).
\item \emph{Analysis of intersecting and parallel axes.} We prove which intersecting or parallel axes cause
  which failure of the classical elimination. In the usual order of elimination, it fails in two cases. If the
  axes of joints 1 and~2 intersect or are parallel, ten of its twelve equations have four common solutions, and
  at most eight of them are independent. If the axes of joints 4, 5, and~6 intersect at a common point or are
  all parallel, as in a spherical wrist, at most four of the six equations are independent. Because the last
  and the first joints are adjacent in the closed loop, a target pose can create the same relations. We also
  show why none of these relations affects the merged system (Section~\ref{sec:analysis}).
\end{enumerate}

The remainder of this paper is organized as follows. Section~\ref{sec:related} reviews related work.
Section~\ref{sec:background} presents the elimination without symbolic derivation and the cases in
which it fails. Section~\ref{sec:merge} derives the merged formulation, computes the solutions from it, and
treats the geometries in which it loses rank. Section~\ref{sec:analysis} analyzes the effect of intersecting and
parallel axes on the classical elimination and on the merged formulation. Section~\ref{sec:exp} presents the
experiments and discusses the limitations, and Section~\ref{sec:conclusion} concludes the paper.

\section{Related work}\label{sec:related}
IK solvers for serial manipulators differ in how they compute the solutions and in which geometries they accept.
They also differ in whether they return all solutions and in how much preparation each robot requires.
Table~\ref{tab:related} summarizes the main families, which are reviewed in this section together with their
relation to the present work.

\subsection{Closed-form and geometric solvers}
\citet{pieper1968} showed that a 6R arm with three consecutive intersecting or parallel axes decouples into a position
subproblem and an orientation subproblem. \citet{paden1985} reduced such problems to a few
canonical geometric subproblems \citep[see also][]{murray1994}. Most industrial arms are designed to fit this
pattern and have at most eight solutions \citep{siciliano2009}. IKFast searches for a decomposition of a given
chain and generates robot-specific code \citep{diankov2010}. The generated solvers are very fast, but they exist
only for chains that admit a closed form. IK-Geo \citep{elias2025} extends the set of subproblems. For chains
without a closed form, it reduces IK to the zeros of an error function of one or two angles. These zeros are
located by sampling, so that completeness depends on the resolution of the grid.
EAIK \citep{ostermeier2025} automates the decomposition into subproblems for the arms that admit it. The
software ssik \citep{srinivasa2026} assigns each arm to a kinematic family and generates a solver for it. Arms
without a closed form are solved by an elimination of the Raghavan--Roth type, in which the roles of the joint
angles are selected per arm. Designs outside the classical pattern,
such as the FANUC CRX with its offset wrist, have required dedicated
derivations \citep{carbonari2023,abbes2024}. Even an arm designed for Pieper's method loses its special
geometry once its kinematic parameters are calibrated \citep{mooring1991}. Moreover, a seven-axis arm with one
joint held is a different 6R chain for each choice of the held joint and of its angle.

\emph{Relation to this paper.} Closed-form solvers \emph{require} special geometry. The proposed solver neither
requires special geometry nor is disturbed by it. The same program solves a general chain, an arm with a
spherical wrist, and the CRX. It needs neither a classification of the arm nor generated code, which is the
sense in which we call it unified. IK-Geo and ssik also cover every 6R arm, but they classify the arm and treat
the arms without a closed form by a separate method.

\subsection{Algebraic elimination}
\citet{primrose1986} and \citet{lee1988} showed that the general 6R problem leads to a
polynomial of degree 16. \citet{manseur1989} constructed an arm with 16 real solutions.
\citet{weiss2015} described a family of manipulators whose 16 solutions can be written in closed form. \citet{raghavan1993,raghavan1995} proposed the elimination on which
most later solvers are built. It forms 14 quantities from two columns of the loop-closure equation, and a
projection eliminates two joint angles. The six remaining equations are multiplied by the half-angle
tangent of a second angle. The result is a $12\times12$ matrix whose determinant is the polynomial of degree 16
in a third angle. Building on resultant-based methods for multipolynomial systems \citep{manocha1993}, \citet{manocha1994} replaced the expansion of this determinant by a $24\times24$ generalized eigenvalue
problem, which made the method practical. They report approximately 11\,ms per query on
a workstation of that time. Several authors subsequently attained the minimal problem size. \citet{kohli1993} obtain a $16\times16$ matrix that is linear in the remaining unknown and free of
spurious roots. \citet{liu2007} reduce the $24\times24$ problem to order 16. \citet{cao2023} add six multiplied equations to the fourteen original ones and eliminate two angles
by a single singular value decomposition. They obtain four equations that give an $8\times8$ quadratic matrix
polynomial, which they solve as a real $16\times16$ generalized eigenvalue problem. They fix the angle of
the middle one of the three remaining joints and remark that this choice is arbitrary. Other formulations change the
algebraic setting. \citet{husty2007} intersect constraint manifolds in the Study kinematic
image, and \citet{qiao2010} employ double quaternions. \citet{cao2023} report 0.45--0.51\,ms per query for a compiled implementation of their solver.
They also quote 1.2--2.4\,ms for the solver of Liu and Zhu and approximately 10\,ms for that of Husty
\emph{et al.}, as measured by \citet{angerer2013}.

Special geometry has been studied mainly with respect to its effect on the number of solutions. \citet{mavroidis1994} classify the parallel, perpendicular, and intersecting axes that lower the degree of
the problem. That the elimination itself may degenerate is known to implementers. The matrix that eliminates
two joints may lose rank \citep{manocha1994}. The construction of Raghavan and Roth fails when a link length
vanishes \citep{cao2023}. Solvers therefore change the order of elimination when they detect a singular
matrix \citep{cao2023}. However, we are not aware of an analysis of which coincidences of axes cause which
failure, or of a formulation that avoids these failures.

\emph{Relation to this paper.} We adopt the 14 quantities of Raghavan and Roth as well as the idea of Manocha
and Canny to compute the roots as eigenvalues. The novelty lies in the formulation between these two steps.
(i)~Two arrangements of the loop-closure equation with the same retained joints provide eight equations instead
of six. For a fixed middle angle, a linear system of full rank therefore determines the eight unknown products,
and no additional equations have to be created. To our knowledge, the two arrangements have not
been combined before. (ii)~This linear system yields an elementary completeness argument and reveals which
coincidences of axes matter. In particular, the middle joint is not an arbitrary choice but the one for which
intersecting or parallel adjacent axes are harmless. (iii)~The minimal $16\times16$ eigenvalue problem is
obtained by a projection as a real standard eigenvalue problem. All coefficients are obtained exactly
from values at equally spaced angles, and the chain is specified by arbitrary constant transforms. (iv)~The resulting solver is evaluated
systematically on manipulators with special geometry.

\subsection{Numerical and learned solvers}
Numerical solvers iterate on the pose error starting from an initial guess \citep{buss2004}. TRAC-IK runs two
such solvers concurrently \citep{beeson2015}, IKSel selects the initial guess from sampled
configurations \citep{yuan2025}, and cuRobo solves a large number of seeds in parallel on a
GPU \citep{sundaralingam2023}. Learned solvers such as IKFlow \citep{ames2022} sample diverse approximate
solutions, which are subsequently refined by a numerical step. Polynomial homotopy
continuation \citep{tsai1985,wampler1991,sommese2005} tracks solution paths to all isolated solutions and is the
general-purpose tool for computing complete solution sets.

\emph{Relation to this paper.} Numerical and learned solvers are general and fast, but the seed or the sample
determines which solution is reached. No number of restarts can certify that all solutions have been found.
In this paper, dense multistart numerical IK is used only as the independent reference of the experiments.
Homotopy continuation reaches all isolated solutions with probability one in theory. However, it has to track
many paths for each query, whereas the proposed solver solves a single eigenvalue problem of fixed
size.

\section{Elimination without symbolic derivation}\label{sec:background}
This section presents the elimination method of \citet{raghavan1993} in a form that requires no
symbolic derivation. We start from the loop-closure equation and remove the three joint angles
$q_6$, $q_1$, and $q_2$. We then show how the coefficients of the resulting equations are obtained from values,
derive a condition on $q_3$ alone, and finally compute all six joint angles.

\subsection{Loop-closure equation}
We consider a 6R chain and attach a frame to each link such that every joint axis is the $z$ axis of a frame.
With the base transform $B$ and the constant link transforms $F_1,\dots,F_6\in\SE(3)$, its forward kinematics is
\begin{equation}
T=B\,L_1L_2L_3L_4L_5L_6,\qquad L_i=R_z(q_i)\,F_i ,\label{eq:fk}
\end{equation}
where $R_z(q)$ denotes the rotation by the angle $q$ about the $z$ axis. Each joint thus rotates about the
$z$ axis of the frame that precedes it. This choice is a convention and no restriction. A joint axis with
another direction, as it may be given by Denavit--Hartenberg parameters or by a URDF file, is turned into the
$z$ axis by a constant rotation, which is absorbed into the neighboring link transforms. Given a target pose $T$, the IK problem consists in finding all joint
vectors $\bv q=(q_1,\dots,q_6)$ that satisfy~\eqref{eq:fk}. The base, the six links, and the target
pose form a closed kinematic loop. We therefore refer to~\eqref{eq:fk} as the loop-closure equation. In this loop, joints 6
and 1 are adjacent, and the transform between them is determined by the target. Throughout the paper, we assume that the solutions
are isolated. Targets that admit a continuum of solutions (self-motion) are outside its scope, and the solver
does not enumerate them. The loop-closure equation is written as
\begin{equation}
W=B^{-1}\,T\,F_6^{-1}=L_1L_2L_3L_4L_5\,R_z(q_6),\label{eq:W}
\end{equation}
so that the target enters only through the matrix $W$. A statement is said to hold for \emph{general geometry} if
it holds for all link transforms and targets outside a set of measure zero. \emph{Special geometry} refers to the
link transforms and targets of such a set, of which intersecting and parallel joint axes are the most common
examples.

\subsection{Removal of $q_6$, $q_1$, and $q_2$}\label{sec:classical}\label{sec:rr}
The angle $q_6$ is removed first. It \emph{drops out} without any computation. Equation~\eqref{eq:W} gives
\begin{equation}
L_3L_4L_5=L_2^{-1}L_1^{-1}\,W\,R_z(-q_6).\label{eq:split}
\end{equation}
The last factor, $R_z(-q_6)$, is a rotation about the $z$ axis. It changes neither the third nor the fourth
column of the right-hand side. These two columns of the two sides are therefore equal, and they do not contain
$q_6$. The third column is the direction $\bv u$ of the axis of joint~6, and the fourth column is a point
$\bv p$ of this axis. Both are expressed in the frame of link~2. Their equality gives six equations. The left-hand side contains
$q_3,q_4,q_5$, and the right-hand side contains $q_1,q_2$.

Next, $q_1$ and $q_2$ are \emph{eliminated}. They enter the right-hand side only through their sines and cosines. Each
entry of $\bv u$ and $\bv p$ is of degree one in $\cos q_1$ and $\sin q_1$ and of degree one in $\cos q_2$
and $\sin q_2$. The right-hand side is therefore the sum of a constant and a linear combination of eight
products. For two angles $\alpha$ and $\beta$, the constant $1$ and these products form
\begin{multline}
\bv m(\alpha,\beta)=(1,\ \cos\alpha,\ \sin\alpha,\ \cos\beta,\ \sin\beta,\ \cos\alpha\cos\beta,\\
\cos\alpha\sin\beta,\ \sin\alpha\cos\beta,\ \sin\alpha\sin\beta)^\top.\label{eq:m}
\end{multline}
The vector $\bv m_8$ denotes $\bv m$ without its constant entry. If the eight products are regarded as unknowns, they can be eliminated by linear algebra. However, six equations
are too few to eliminate eight unknowns. Further equations can be formed from products of the entries of
$\bv u$ and $\bv p$, but such products raise the degree in general. For example, $\cos^2q_1$ contains
$\cos2q_1$, which would be a new unknown. \citet{raghavan1993} observed that four combinations
do not raise the degree. The reason is that rotations preserve lengths, angles, and cross products. Together with $\bv u$
and $\bv p$, these combinations form 14 quantities. For a transform matrix $X\in\SE(3)$ with the third column
$\bv u$ and the fourth column $\bv p$, we write these quantities as
\begin{multline}
\bv\rho(X)=\bigl(\underbrace{\bv u}_{3},\ \underbrace{\bv p}_{3},\ \underbrace{\bv p\!\cdot\!\bv p}_{1},\
\underbrace{\bv p\!\cdot\!\bv u}_{1},\ \underbrace{\bv p\times\bv u}_{3},\\
\underbrace{(\bv p\!\cdot\!\bv p)\bv u-2(\bv p\!\cdot\!\bv u)\bv p}_{3}\bigr)\in\mathbb R^{14}.\label{eq:rho}
\end{multline}
The vectors $\bv u$ and $\bv p$ describe a line in space, which is always the axis of a joint in this paper.
Two properties of the 14 quantities are used throughout the paper.

\emph{(i) Degree one.} If $X$ is a product of joint transforms, every component of $\bv\rho(X)$ is of degree one
in $\cos q_i$ and $\sin q_i$ for each joint angle involved. With $\bv\phi(q)=(1,\cos q,\sin q)^\top$, a
quantity that depends on $q_a,q_b,q_c$ is therefore a linear combination of the 27 products
$\phi_i(q_a)\phi_j(q_b)\phi_k(q_c)$.

\emph{(ii) Closure under a change of frame.} For a constant $G\in\SE(3)$, every component of $\bv\rho(GX)$ is a
linear combination of $1$ and the components of $\bv\rho(X)$ with constant coefficients. The matrices $X$
and $GX$ describe the same line in two different frames. The linear span of $1$ and the 14 quantities therefore
does not depend on the frame.

Applying $\bv\rho$ to both sides of~\eqref{eq:split} gives 14 equations,
\begin{equation}
\bv\rho\bigl(L_3L_4L_5\bigr)=\bv\rho\bigl(L_2^{-1}L_1^{-1}W\bigr).\label{eq:A}
\end{equation}
Both sides represent the axis of joint~6 in the frame of link~2. By property~(i), the
right-hand side is the sum of a constant vector and a linear combination of the eight products of $q_1$ and
$q_2$. The left-hand side has the same form in the products of $q_4$ and $q_5$ if $q_3$ is regarded as a
parameter. Its constant term belongs to the entry $1$ of $\bv m$. Hence
\begin{equation}
P(q_3)\,\bv m(q_4,q_5)=Q\,\bv m_8(q_1,q_2)+\bv d.\label{eq:lA}
\end{equation}
The matrix $Q\in\mathbb R^{14\times8}$ holds the coefficients of the products, and $\bv d\in\mathbb R^{14}$ is the
constant vector. The entries of $P(q_3)\in\mathbb R^{14\times9}$ are of degree one in $\cos q_3$ and
$\sin q_3$. Now 14 equations are available for the eight products of $q_1$ and $q_2$. Let the rows of
$N\in\mathbb R^{6\times14}$ span the left null space of $Q$, so that $NQ=0$. Multiplying~\eqref{eq:lA} by $N$
eliminates $q_1$ and $q_2$ and yields the six equations
\begin{equation}
N\bigl(P(q_3)\,\bv m(q_4,q_5)-\bv d\bigr)=\bv 0.\label{eq:sixA}
\end{equation}
These are six equations in $q_3,q_4,q_5$ only. We refer to these three angles as the \emph{retained} angles and
to their joints as the retained joints. For a given $q_3$, the six equations are linear in the eight products of
$q_4$ and $q_5$. The target enters them through $Q$ and $\bv d$, whereas
$P$ depends on the robot alone. The remaining problem is how to obtain $Q$ and $\bv d$.

\subsection{Trigonometric polynomial method}\label{sec:dft}
In the original method \citep{raghavan1993}, the coefficients of all equations are derived symbolically from the
link parameters and the target. In addition, the sines and cosines are converted into polynomials by the
half-angle substitution. The resulting expressions fill pages, which is the main obstacle to implementing the method. We
proceed differently. We regard each equation as a trigonometric polynomial and obtain its coefficients from
values, without any derivation. We refer to this approach as the trigonometric polynomial method.

A trigonometric polynomial of degree $K$ in an angle $q$ is a sum of powers of $z=e^{\ii q}$,
\begin{equation}
f(q)=\sum_{k=-K}^{K}c_k\,z^{k},\label{eq:fourier}
\end{equation}
with $2K+1$ complex coefficients $c_k$. In terms of $z$, the cosine and the sine of the angle are
\begin{equation}
\cos q=\tfrac12\bigl(z+z^{-1}\bigr),\qquad\sin q=\tfrac1{2\ii}\bigl(z-z^{-1}\bigr).\label{eq:zsub}
\end{equation}
An expression of degree one in $\cos q$ and $\sin q$ is therefore of the form~\eqref{eq:fourier} with $K=1$.

The right-hand side of~\eqref{eq:lA} is of degree one in the cosines and sines of $q_1$ and of $q_2$, as
the entries of $\bv m$ in~\eqref{eq:m} show. With $z_1=e^{\ii q_1}$ and $z_2=e^{\ii q_2}$, it is
therefore a trigonometric polynomial in two angles. Together with~\eqref{eq:A}, the same function is thus
written in three ways,
\begin{equation}
\begin{aligned}
\underbrace{\bv\rho\bigl(L_2^{-1}L_1^{-1}W\bigr)}_{\text{implicit form}}
&=Q\,\bv m_8(q_1,q_2)+\bv d\\
&=\underbrace{\sum_{j=-1}^{1}\sum_{k=-1}^{1}\bv c_{jk}\,z_1^{j}z_2^{k}}_{\text{explicit form}},
\end{aligned}\label{eq:fjk}
\end{equation}
with nine coefficient vectors $\bv c_{jk}\in\mathbb C^{14}$. The first expression is the right-hand side
of~\eqref{eq:A}. Its value can be computed for given angles, but it shows no coefficient. We refer to it as the
\emph{implicit form}. The last expression shows the coefficients, and we refer to it as the \emph{explicit
form}. The matrix $Q$ and the vector $\bv d$ of the middle expression are linear combinations of the coefficient vectors
$\bv c_{jk}$.

The coefficients of the explicit form are determined by values of the implicit form at a few angles. Consider
first one angle. The trigonometric polynomial~\eqref{eq:fourier} has $2K+1$ coefficients, so that $n=2K+1$
values are required. We take them at the equally spaced angles
\begin{equation}
\theta_j=2\pi j/n,\qquad j=0,\dots,n-1.\label{eq:theta}
\end{equation}
Over these $n$ angles, the sum of $z^{m}$ is zero for every power $m$ with $0<|m|<n$, and it is $n$ for
$m=0$. Dividing~\eqref{eq:fourier} by $z^{k}$ and summing over the $n$ angles therefore leaves the coefficient
$c_k$ alone on the right-hand side,
\begin{equation}
c_k=\frac1n\sum_{j=0}^{n-1}\Bigl[z^{-k}f(q)\Bigr]_{q=\theta_j}.\label{eq:dftc}
\end{equation}
This finite sum over the $n$ values of $f$ is known as the discrete Fourier transform \citep{cooley1965}.

For~\eqref{eq:fjk}, three values per angle suffice. Each of the two angles takes the three values
$\theta_a=2\pi a/3$ with $a=0,1,2$ in turn. Applying~\eqref{eq:dftc} to both angles gives the coefficient
vectors from nine values of the implicit form,
\begin{equation}
\bv c_{jk}=\frac19\sum_{a,b=0}^{2}\Bigl[z_1^{-j}z_2^{-k}\,\bv\rho\bigl(L_2^{-1}L_1^{-1}W\bigr)\Bigr]_{\substack{q_1=\theta_a\\q_2=\theta_b}}.\label{eq:dft2}
\end{equation}

It remains to assemble $Q$ and $\bv d$ from the vectors $\bv c_{jk}$. The function~\eqref{eq:fjk} is
real, whereas the single terms of its explicit form are complex. These terms occur in pairs. The vector
$\bv c_{-j,-k}$ is the complex conjugate of $\bv c_{jk}$, and $z_1^{-j}z_2^{-k}$ is the complex conjugate of
$z_1^{j}z_2^{k}$. The sum of the two terms of a pair is therefore a real vector,
\begin{multline}
\bv c_{jk}\,z_1^{j}z_2^{k}+\bv c_{-j,-k}\,z_1^{-j}z_2^{-k}\\
=2\,\mathrm{Re}\,\bv c_{jk}\cos(jq_1+kq_2)-2\,\mathrm{Im}\,\bv c_{jk}\sin(jq_1+kq_2).\label{eq:pair}
\end{multline}
The nine terms of~\eqref{eq:fjk} are the constant $\bv c_{00}$ and four such pairs, namely those with
$(j,k)=(1,0)$, $(0,1)$, $(1,1)$, and $(1,-1)$. The first two pairs contain one angle each. For the last two
pairs, the cosine and the sine of $q_1\pm q_2$ are expanded by the addition theorems. With the
abbreviation $\bv c^{\pm}=\bv c_{11}\pm\bv c_{1,-1}$, the sum of all nine terms is
\begin{equation}
\begin{aligned}
&Q\,\bv m_8(q_1,q_2)+\bv d=\bv c_{00}\\
&\quad{}+2\,\mathrm{Re}\,\bv c_{10}\cos q_1-2\,\mathrm{Im}\,\bv c_{10}\sin q_1\\
&\quad{}+2\,\mathrm{Re}\,\bv c_{01}\cos q_2-2\,\mathrm{Im}\,\bv c_{01}\sin q_2\\
&\quad{}+2\,\mathrm{Re}\,\bv c^{+}\cos q_1\cos q_2-2\,\mathrm{Im}\,\bv c^{-}\cos q_1\sin q_2\\
&\quad{}-2\,\mathrm{Im}\,\bv c^{+}\sin q_1\cos q_2-2\,\mathrm{Re}\,\bv c^{-}\sin q_1\sin q_2.
\end{aligned}\label{eq:freal}
\end{equation}
Comparing the two sides term by term gives the constant vector and the eight columns of $Q$ in the order
of~\eqref{eq:m},
\begin{equation}
\begin{aligned}
\bv d&=\bv c_{00},\\
Q&=2\,\bigl[\,\mathrm{Re}\,\bv c_{10},\ -\mathrm{Im}\,\bv c_{10},\ \mathrm{Re}\,\bv c_{01},\ -\mathrm{Im}\,\bv c_{01},\\
&\qquad\ \ \mathrm{Re}\,\bv c^{+},\ -\mathrm{Im}\,\bv c^{-},\ -\mathrm{Im}\,\bv c^{+},\ -\mathrm{Re}\,\bv c^{-}\,\bigr].
\end{aligned}\label{eq:Qd}
\end{equation}

\subsection{Condition on $q_3$}\label{sec:sigma}
With $Q$ and $\bv d$ from~\eqref{eq:Qd}, the matrix $N$ is obtained as a basis of the left null space of $Q$,
and~\eqref{eq:sixA} gives the six equations. They no longer contain $q_1$ and $q_2$, but they still contain
$q_4$ and $q_5$ in addition to $q_3$. This subsection derives from them a condition on $q_3$
alone.

By property~(i), the left-hand sides of the six equations are of degree one in each of $q_4$ and $q_5$. They
are therefore trigonometric polynomials like~\eqref{eq:fjk}. With $z_4=e^{\ii q_4}$ and $z_5=e^{\ii q_5}$, they
contain the powers of $z_4$ and of $z_5$ from $-1$ to $1$. For $Q$ and $\bv d$, the coefficients of such a
polynomial were only read off. Here, the elimination goes further. It regards the products of powers of $z_4$
and $z_5$ as unknowns, and it multiplies the equations by one of the variables in order to obtain further
equations. For this purpose, the six equations are first multiplied by $z_4z_5$, which turns them into ordinary
polynomials of degree two in each variable,
\begin{equation}
z_4z_5\,N\bigl(P\bv m-\bv d\bigr)=\sum_{j=0}^{2}\sum_{k=0}^{2}\bv g_{jk}(q_3)\,z_4^{j}z_5^{k}=\bv 0,\label{eq:gjk}
\end{equation}
where each $\bv g_{jk}$ is a complex vector of six coefficients, one for each equation. These vectors differ from
the $\bv c_{jk}$ of~\eqref{eq:fjk} and are used again below, so that they carry a letter of their own. Because $z_4z_5$ is not
zero, these equations are equivalent to~\eqref{eq:sixA}. The nine vectors $\bv g_{jk}$ are the columns of a matrix
$H(q_3)\in\mathbb C^{6\times9}$, and the six equations read
\begin{equation}
\begin{gathered}
H(q_3)\,\bv y=\bv 0,\\
\setlength{\arraycolsep}{1.6pt}
\begin{array}{@{}r@{\;}c@{\;}l@{\,}ccccccccc@{\,}l@{}}
H&=&\bigl[&\bv g_{00}&\bv g_{01}&\bv g_{02}&\bv g_{10}&\bv g_{11}&\bv g_{12}&\bv g_{20}&\bv g_{21}&\bv g_{22}&\bigr],\\[3pt]
\bv y&=&\bigl(&1,&z_5,&z_5^2,&z_4,&z_4z_5,&z_4z_5^2,&z_4^2,&z_4^2z_5,&z_4^2z_5^2&\bigr)^{\!\top}.
\end{array}
\end{gathered}\label{eq:H}
\end{equation}
The vector $\bv y$ holds the nine monomials $z_4^{j}z_5^{k}$ of~\eqref{eq:gjk}. Each column $\bv g_{jk}$ of $H$
stands above the monomial that it multiplies. Six equations cannot determine nine
monomials. The six equations are therefore multiplied by $z_4$, which gives six further equations,
$H(q_3)\,(z_4\bv y)=\bv 0$. The following list shows the monomials of $\bv y$ on the left and those of
$z_4\bv y$ on the right, with equal monomials in the same row. The frame marks the six monomials that occur in both vectors.
\begin{equation}
\begin{tikzpicture}[baseline=(current bounding box.center), every node/.style={inner sep=1.5pt}]
\node (hy) at (0,0) {$\bv y$};
\node (hz) at (3.0,0) {$z_4\bv y$};
\node (y1) at (0,-0.52) {$1,\ z_5,\ z_5^2$};
\node (y2) at (0,-1.10) {$z_4,\ z_4z_5,\ z_4z_5^2$};
\node (y3) at (0,-1.60) {$z_4^2,\ z_4^2z_5,\ z_4^2z_5^2$};
\node (z2) at (3.0,-1.10) {$z_4,\ z_4z_5,\ z_4z_5^2$};
\node (z3) at (3.0,-1.60) {$z_4^2,\ z_4^2z_5,\ z_4^2z_5^2$};
\node (z4) at (3.0,-2.18) {$z_4^3,\ z_4^3z_5,\ z_4^3z_5^2$};
\begin{scope}[on background layer]
\node[draw=keyline, fill=keyfill, line width=0.6pt, rounded corners=2pt, inner xsep=4pt, inner ysep=2pt,
      fit=(y2)(y3)(z2)(z3)] (both) {};
\end{scope}
\node[text=keyink, anchor=east] at ($(both.west)+(-0.12,0)$) {Shared:};
\end{tikzpicture}\label{eq:monomials}
\end{equation}
Six of the nine monomials of $z_4\bv y$ already occur in $\bv y$, and only the three monomials that contain
$z_4^3$ are new. The two vectors thus contain twelve different monomials, forming
\begin{multline}
\bv v=\bigl(1,\,z_5,\,z_5^2,\,z_4,\,z_4z_5,\,z_4z_5^2,\\
z_4^2,\,z_4^2z_5,\,z_4^2z_5^2,\,z_4^3,\,z_4^3z_5,\,z_4^3z_5^2\bigr)^{\!\top}.\label{eq:v}
\end{multline}
The twelve equations are linear in $\bv v$ and can be written as
\begin{equation}
\Sigma(q_3)\,\bv v=\bv 0,\qquad
\Sigma=\begin{bmatrix}H&0_{6\times3}\\0_{6\times3}&H\end{bmatrix}.\label{eq:classical}
\end{equation}
In the first six rows, $H$ multiplies the first nine entries of $\bv v$, which are $\bv y$. In the last six
rows, it multiplies the last nine entries, which are $z_4\bv y$. We refer to
$\Sigma(q_3)\in\mathbb C^{12\times12}$ as the classical matrix. The vector $\bv v$ is not zero, because one
of the monomials is~$1$. Equation~\eqref{eq:classical} can therefore hold only if the classical matrix is
singular, that is, if
\begin{equation}
\det\Sigma(q_3)=0.\label{eq:det}
\end{equation}
This is an equation for $q_3$ alone.

\subsection{Computation of the joint angles}\label{sec:q3}
In the original method, the entries of $\Sigma(q_3)$ are long symbolic functions of $q_3$, and the
determinant~\eqref{eq:det} is expanded symbolically. In this work, both derivations are avoided by the
trigonometric polynomial method of Section~\ref{sec:dft}, as described in the following.

\emph{Angle $q_3$.} The angle $q_3$ enters $\Sigma$ only once, through
$L_3=R_z(q_3)F_3$. Every entry
of $\Sigma$ is therefore of degree one in $\cos q_3$ and $\sin q_3$. The determinant is a sum of products of twelve entries, so
that it is a trigonometric polynomial of degree at most 12. It is of the form~\eqref{eq:fourier} with
$K=12$. With $z_3=e^{\ii q_3}$,~\eqref{eq:det} becomes
\begin{equation}
\underbrace{\det\Sigma(q_3)}_{\text{implicit form}}
=\underbrace{\sum_{k=-12}^{12}c_k\,z_3^{k}}_{\text{explicit form}}=0,\label{eq:detfourier}
\end{equation}
where $c_k$ now denotes the coefficients of this particular function. They follow from~\eqref{eq:dftc} with
$n=25$. The implicit form is evaluated at the equally spaced angles
$q_3=2\pi j/25$,
\begin{equation}
c_k=\frac1{25}\sum_{j=0}^{24}\Bigl[z_3^{-k}\det\Sigma(q_3)\Bigr]_{q_3=2\pi j/25}.\label{eq:dftdet}
\end{equation}
Multiplying the explicit form by $z_3^{12}$ gives a polynomial of degree 24 in $z_3$. Its roots are the eigenvalues of its $24\times24$ companion matrix \citep{edelman1995}.\footnote{The roots of a polynomial of high degree are sensitive to rounding errors in its coefficients \citep{wilkinson1963}. In practice, the same angles are computed from three values of the matrix as the eigenvalues of a pair of $24\times24$ matrices (Appendix~\ref{app:block}). Section~\ref{sec:exp} uses this form.} A
real angle corresponds to a root on the unit circle. The roots with $|z_3|=1$ therefore give the real values
$q_3=\arg z_3$. Not every root belongs to a solution. The polynomial can have up to 24 roots, whereas a 6R
manipulator has at most 16 solutions \citep{primrose1986,lee1988}. Such
extraneous roots already occur in the original method \citep{raghavan1993}. They do no harm, because only roots
on the unit circle are used and every configuration is finally verified by the forward kinematics against the target.

\emph{Classical matrix for a given $q_3$.} Formula~\eqref{eq:dftdet} requires the value of
$\det\Sigma(q_3)$ at each of the 25 angles. For each of these values of $q_3$, the matrix $\Sigma(q_3)$ is
therefore computed first. By~\eqref{eq:H} and~\eqref{eq:classical}, the entries of this matrix are the
coefficients $\bv g_{jk}(q_3)$ of~\eqref{eq:gjk}. For a given $q_3$, the six left-hand sides $N(P\bv m-\bv d)$ are computed on
the $3\times3$ grid $q_4=\theta_a=2\pi a/3$ and $q_5=\theta_b=2\pi b/3$ with $a,b\in\{0,1,2\}$. Each value requires the
product $L_3L_4L_5$, the quantities $\bv\rho$, and a multiplication by $N$. The matrix $P$ is not formed, because $P\bv m$ is the left-hand side of~\eqref{eq:A}. Applying~\eqref{eq:dftc}
to the two angles in turn then gives the nine coefficient vectors of~\eqref{eq:gjk},
\begin{equation}
\bv g_{jk}(q_3)=\frac19\sum_{a,b=0}^{2}\Bigl[z_4^{1-j}z_5^{1-k}\,N\bigl(P\bv m-\bv d\bigr)\Bigr]_{\substack{q_4=\theta_a\\q_5=\theta_b}}.\label{eq:gdft}
\end{equation}
The exponents $1-j$ and $1-k$ contain the factor $z_4z_5$ of~\eqref{eq:gjk}. No entry of $\Sigma$ is written as a formula.

\begin{figure}[t]
\centering
\begin{tikzpicture}[
  st/.style={draw=#1, line width=0.6pt, rounded corners=1.5pt, align=flush center, font=\footnotesize,
             text width=67mm, inner sep=2.5pt, minimum height=5.5mm},
  st/.default=neutral,
  arr/.style={-{Stealth[length=1.6mm]}, line width=0.6pt, draw=#1},
  arr/.default=black!70,
  lab/.style={font=\footnotesize, anchor=west, inner sep=0pt, text=#1, xshift=1.5mm},
  lab/.default=black!75]
\node[st, fill=neutral!6] (in) at (0,0.35)
  {25 equally spaced angles $q_3=2\pi j/25$ to identify the 25\\ coefficients $c_k$ of the trigonometric polynomial~\eqref{eq:detfourier}};
\node[font=\footnotesize\bfseries, text=keyink, align=center] (hdr) at (0,-1.55)
  {The entries of $\Sigma$ are coefficients in $(q_4,q_5)$.\\
   For a given $q_3$, they follow from values.};
\node[st=keyline, fill=white] (g)  at (0,-2.35)
  {Compute $N\bigl(\bv\rho(L_3L_4L_5)-\bv d\bigr)$\\ on the $3\times3$ grid of $(q_4,q_5)$};
\node[st=keyline, fill=white] (c9) at (0,-3.3) {Nine coefficient vectors $\bv g_{jk}(q_3)$};
\node[st=keyline, fill=white] (sg) at (0,-4.2) {Matrix $\Sigma(q_3)$ for this $q_3$};
\begin{scope}[on background layer]
  \node[draw=keyline, fill=keyfill, line width=0.6pt, rounded corners=2pt, inner xsep=1.8mm,
        inner ysep=1.2mm, fit=(hdr)(g)(sg)] (key) {};
\end{scope}
\node[st, fill=neutral!6] (dv) at (0,-5.3) {One value $\det\Sigma(q_3)$};
\draw[black!45, dashed, line width=0.5pt, rounded corners=2pt]
  ($(key.north west)+(-0.12,0.42)$) rectangle ($(dv.south east -| key.east)+(0.75,-0.14)$);
\node[st, fill=neutral!6] (ck) at (0,-6.6) {25 coefficients $c_k$ of the trigonometric polynomial~\eqref{eq:detfourier}};
\node[st, fill=neutral!6] (rt) at (0,-7.55) {Roots $z_3$ with $|z_3|=1$ give $q_3=\arg z_3$};
\coordinate (join) at ($(key.north)+(0,0.22)$);
\draw[arr] (in) -- (key.north);
\node[lab] at ($(in.south)+(0,-0.22)$) {One $q_3$ at a time};
\draw[arr=keyline] (g) -- (c9) node[lab=keyink, midway] {Coefficients by~\eqref{eq:gdft}};
\draw[arr=keyline] (c9) -- (sg) node[lab=keyink, midway] {Fill in};
\draw[arr] (key.south) -- (dv) node[lab, midway] {Determinant};
\draw[arr] (dv) -- (ck) node[lab, pos=0.62] {25 values, coefficients by~\eqref{eq:dftdet}};
\draw[arr] (ck) -- (rt) node[lab, midway] {Companion matrix};
\draw[arr] (dv.east) -| ($(key.east)+(0.4,0)$) |- (join);
\node[font=\footnotesize, text=black!75, rotate=90, anchor=south] at ($(key.east)+(0.4,-0.25)$)
  {Next $q_3$, until all 25 are done};
\end{tikzpicture}
\caption{Computation of $q_3$ without symbolic derivation. The steps run from top to bottom. The highlighted steps obtain the classical matrix $\Sigma(q_3)$ for a given $q_3$ from values
of the forward kinematics. The trigonometric
polynomial of the determinant then follows from 25 values, and its roots give $q_3$.}
\label{fig:q3flow}
\end{figure}
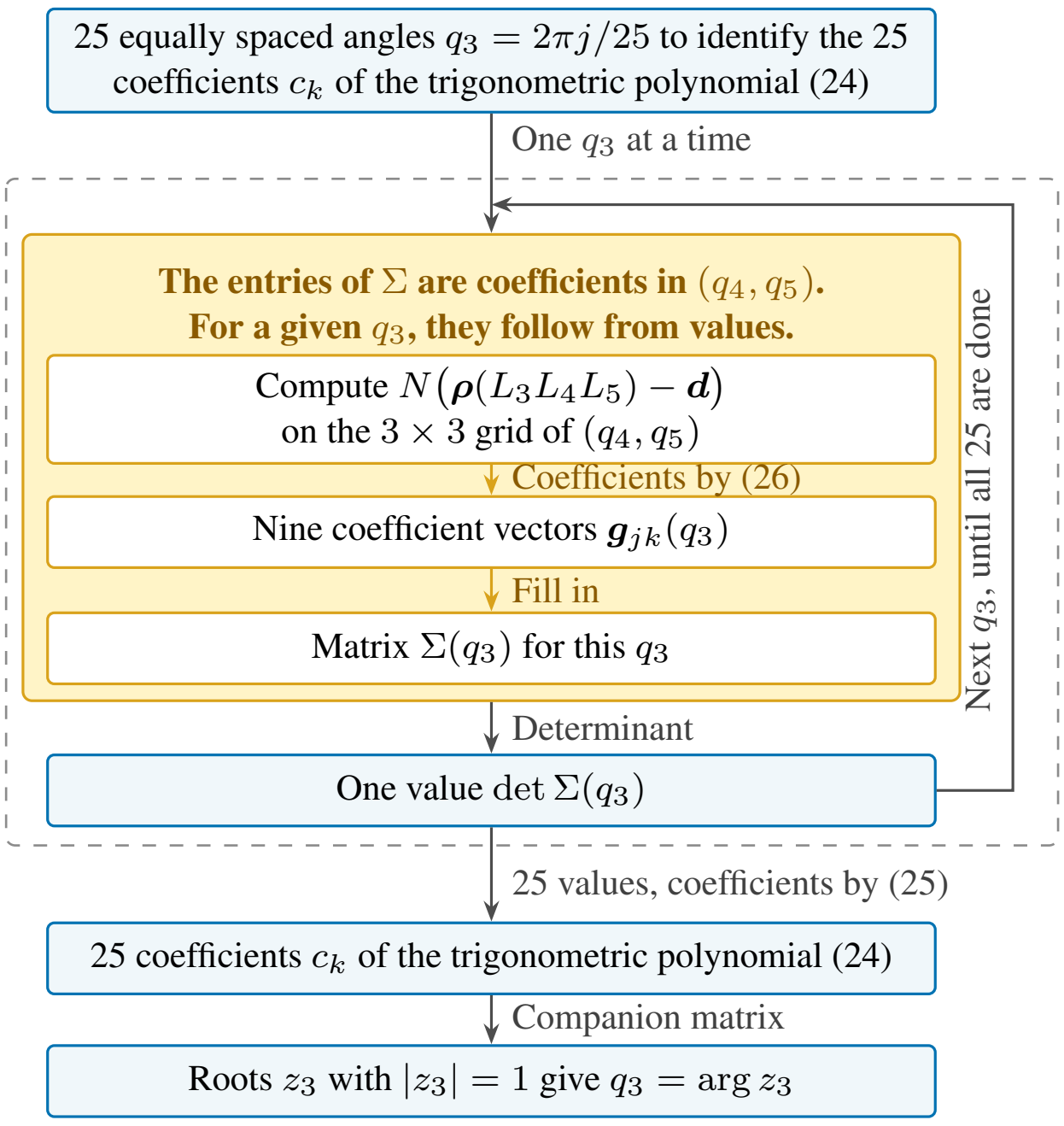
Figure~\ref{fig:q3flow} summarizes the computation of $q_3$. For each of the 25 angles, the classical matrix is
obtained from nine values of the six left-hand sides by~\eqref{eq:gdft}, and its determinant is computed. The 25
determinants then give the coefficients~\eqref{eq:dftdet}, and the roots of the polynomial give $q_3$.

\emph{Remaining angles.} For each of these angles $q_3$, the six equations~\eqref{eq:gjk} contain only $q_4$ and
$q_5$. They are solved in the same way, one angle at a time. Equation~\eqref{eq:lA} is linear in
the eight products of $q_1$ and $q_2$ and then gives $q_1$ and $q_2$. The angle $q_6$ follows from~\eqref{eq:W}. Finally, each
configuration is verified by the forward kinematics against the target pose.

All steps operate on matrices of fixed size, and the robot enters only through the entries of its link
transforms. No step approximates the elimination, and all coefficients are exact up to rounding errors. The procedure is therefore fast and applies to any 6R geometry without
a derivation per robot. However, it relies on the equation $\det\Sigma(q_3)=0$. If the determinant vanishes for
every value of $q_3$, this equation gives no information, and the method fails. The following
subsection lists the known cases in which this happens.

\subsection{Failures}\label{sec:special}
\begin{figure*}[t]
\centering
\includegraphics[width=\textwidth]{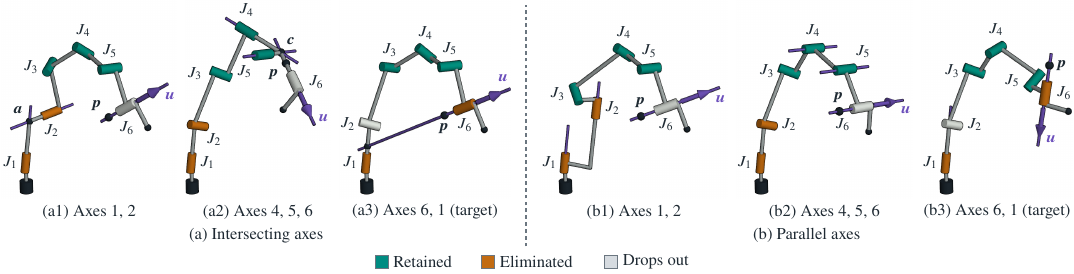}
\caption{Relations between joint axes for which the classical matrix is identically rank deficient (Section~\ref{sec:special}),
shown for general 6R chains. The violet lines are the axes concerned. Every panel shows the axis of joint~6
with its point $\bv p$ and its direction $\bv u$. (a)~Intersecting axes. (a1)~The axes of the eliminated
joints 1 and 2 intersect at a point $\bv a$. (a2)~The axes of joints 4, 5, and 6 intersect at a point $\bv c$, as
in a spherical wrist. (a3)~A relation created by the target. The tool is placed such that the axis of joint~6
intersects the axis of joint~1. (b)~The same relations with parallel axes. (b1)~The axes of joints 1 and 2
are parallel. (b2)~The axes of joints 4, 5, and 6 are all parallel. (b3)~The target points the tool straight down,
so that the axis of joint~6 is parallel to the axis of joint~1. The joint colors of panels (a3) and (b3) refer to
the order that eliminates joints 6 and~1.}
\label{fig:geometry}
\end{figure*}

The classical matrix $\Sigma(q_3)$ is singular at the angle $q_3$ of every solution, and the method uses this
property. The method fails if the matrix is rank deficient for every value of $q_3$. We call a matrix with this
property \emph{identically rank deficient}. The determinants of the square submatrices of the matrices in this
paper are trigonometric polynomials in one angle, and such a polynomial has finitely many roots unless it is
zero for every value of the angle. A matrix that is not identically rank deficient therefore has full rank
except at finitely many values of the angle.
This subsection lists the known cases in which the classical matrix is identically rank deficient. They are relations between joint axes that are frequent in practical
robots and that can also be created by the target pose. Figure~\ref{fig:geometry} shows them for intersecting and for parallel axes. The
subsection only states the cases. Section~\ref{app:failure} proves them and shows why the same relations do not
affect the merged formulation of Section~\ref{sec:merge}. These cases are the common ones, but other cases exist (Section~\ref{sec:exp-special}).

\emph{Relations in the robot.} Two cases occur in the usual order of elimination. In the first case, the axes of
the eliminated joints~1 and~2 intersect (Figure~\ref{fig:geometry}(a1)) or are parallel
(Figure~\ref{fig:geometry}(b1)). The rank of
$\Sigma(q_3)$ is then at most~10. In the second case, the axes of joints~4, 5, and~6 intersect at one point, as in
a spherical wrist (Figure~\ref{fig:geometry}(a2)), or are all parallel (Figure~\ref{fig:geometry}(b2)). The rank
of $\Sigma(q_3)$ is then at most~8.

\emph{Relations created by the target.} In the closed kinematic loop, the target pose is the link between
joint~6 and joint~1, so that the axes of these two joints are adjacent. A target can therefore create the
relations above at this place of the loop, even if the robot itself has none of them. The tool axis may
intersect the axis of joint~1 (Figure~\ref{fig:geometry}(a3)) or be parallel to it
(Figure~\ref{fig:geometry}(b3)). It may also pass through the common point of the axes of
joints~1 and~2, or the common point of the axes of joints~5 and~6 may lie on the axis of joint~1. In the last
two situations, three consecutive axes of the loop are concurrent. These relations defeat the elimination in
every order in which these axes are the eliminated pair or the concurrent triple.

\section{Merged formulation}\label{sec:merge}\label{sec:order}
Existing implementations respond to the failures of Section~\ref{sec:special} by changing the order of
elimination \citep{cao2023}. Because the loop is closed, the elimination can start from any of the six joints and
proceed in either direction, which gives twelve equivalent orders. In another order, other joints are
eliminated, so that a given relation may no longer make the matrix identically rank deficient. This remedy has two limits. First,
an order that is chosen for the robot cannot anticipate a relation that the target creates. Second, a robot can
have such relations at several places of the loop, so that every order is affected by one of them.
Section~\ref{sec:exp-special} shows that a selection of the order per robot recovers only a part of the missed
solutions. The cause of the failure is not the order. It is the multiplication by which the classical method creates the
equations that it lacks.

This section shows how this cause is avoided. The classical elimination has six equations for the eight products of the
sines and cosines of two angles and therefore lacks two. We provide these two equations without any
multiplication. The loop-closure equation is arranged in a second way that retains the same three joints. The
two arrangements are shown to provide eight independent equations, from which a linear system is formed. We
then compute all solutions from this system, show how the three retained joints are chosen, and treat the one
known geometry for which every choice fails.

\subsection{Second arrangement and eight equations}\label{sec:eight}
\begin{figure}[t]
\centering
\includegraphics[width=\columnwidth]{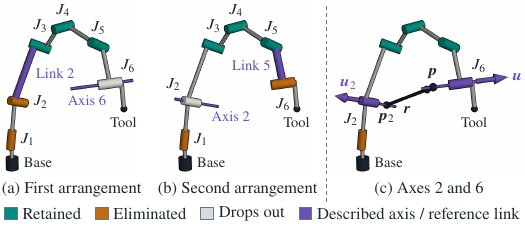}
\caption{The two arrangements of the loop-closure equation, shown for a general 6R chain. Both retain joints 3, 4,
and 5. (a)~In the first arrangement, $q_6$ drops out and $q_1,q_2$ are eliminated. It describes the axis of joint~6
(violet line) in the frame of link~2 (violet link). (b)~In the second arrangement, $q_2$ drops out and $q_6,q_1$
are eliminated. It describes the axis of joint~2 (violet line) in a frame attached to link~5 (violet link). (c)~Both arrangements involve the same two lines, the axes of joints 2 and~6, which are drawn in violet. The axis of joint~2
has the direction $\bv u_2$ and contains the point $\bv p_2$, and the axis of joint~6 has the direction $\bv u$ and
contains the point $\bv p$.}
\label{fig:writeups}
\end{figure}
\emph{Roles of the joint angles.} In the elimination of Section~\ref{sec:rr}, the six joint angles have three
roles (Figure~\ref{fig:writeups}(a)). The angle $q_6$ drops out, the angles $q_1$ and $q_2$ are eliminated, and the angles $q_3$, $q_4$, and
$q_5$ are retained. These roles do not belong to particular joints. They follow from the joint at which the
elimination starts and from its direction along the loop. The angle of the starting joint drops out, the angles
of the next two joints are eliminated, and the other three angles are retained. Because the loop is closed, the
starting joint and the direction can be chosen freely. We therefore refer to the angles by their roles wherever
a statement does not depend on this choice.
\begin{table}[t]
\centering
\caption{Roles of the joint angles, listed in their order along the loop. An angle that drops out disappears
without computation. An eliminated angle is removed by linear algebra. A retained angle remains in the equations.
The cell colors are those of the
joints in Figures~\ref{fig:geometry}, \ref{fig:writeups}, \ref{fig:loopsides}, and~\ref{fig:fourpoints}.}
\label{tab:roles}
\footnotesize
\setlength{\tabcolsep}{4pt}\renewcommand{\arraystretch}{1.15}
\begin{tabular*}{\columnwidth}{@{\extracolsep{\fill}}cccc@{}}
\toprule
Angle & First arrangement & Second arrangement & Merged system\\
\midrule
$q_6$ & \cellcolor{roleD}Drops out & \cellcolor{roleE}Eliminated & \\
$q_1$ & \cellcolor{roleE}Eliminated & \cellcolor{roleE}Eliminated & \\
$q_2$ & \cellcolor{roleE}Eliminated & \cellcolor{roleD}Drops out & \\
$q_3$ & \cellcolor{roleR}Retained & \cellcolor{roleR}Retained & Free\\
$q_4$ & \cellcolor{roleR}Retained & \cellcolor{roleR}Retained & Fixed\\
$q_5$ & \cellcolor{roleR}Retained & \cellcolor{roleR}Retained & Free\\
\bottomrule
\end{tabular*}
\end{table}

Equation~\eqref{eq:A} is one way of arranging the loop-closure equation. From now on, we refer to it as the
\emph{first arrangement} (Figure~\ref{fig:writeups}(a)). A \emph{second arrangement} is obtained by inverting the
loop-closure equation and moving $F_5$ and $L_2=R_z(q_2)F_2$ to the other side of the equation, which gives
\begin{multline}
\bv\rho\bigl(R_z(-q_5)F_4^{-1}R_z(-q_4)F_3^{-1}R_z(-q_3)F_2^{-1}\bigr)\\
=\bv\rho\bigl(F_5R_z(q_6)\,W^{-1}R_z(q_1)F_1\bigr).\label{eq:B}
\end{multline}
The left-hand side again depends on $q_3,q_4,q_5$ and the right-hand side on $q_6,q_1$, whereas $q_2$ drops
out. In this case, both sides represent the axis of joint~2 expressed in a frame attached to link~5
(Figure~\ref{fig:writeups}(b)). The second arrangement thus starts from joint~2 and proceeds in the opposite
direction along the loop, so that $q_6$ and $q_2$ exchange their roles. Table~\ref{tab:roles} lists the roles in
both arrangements. Its last column names two roles among the retained angles, which are introduced in
Section~\ref{sec:linsys} together with the merged system.

The second arrangement is treated in the same way as the first, and a prime marks its quantities. The
counterparts of~\eqref{eq:lA} and~\eqref{eq:sixA} for the second arrangement are
\begin{subequations}
\begin{align}
P'(q_3)\,\bv m(q_4,q_5)&=Q'\,\bv m_8(q_6,q_1)+\bv d',\label{eq:lB}\\
N'\bigl(P'(q_3)\,\bv m(q_4,q_5)-\bv d'\bigr)&=\bv 0.\label{eq:sixB}
\end{align}
\end{subequations}
We refer to~\eqref{eq:sixA} and~\eqref{eq:sixB} as the six equations of the first and of the second
arrangement. Together, they are twelve equations in the angles $q_3,q_4,q_5$.

The twelve equations~\eqref{eq:sixA} and~\eqref{eq:sixB} are not independent, because both arrangements describe
the same loop. What matters is the number of independent equations. The classical method has six equations for
eight unknown products and therefore lacks two. The following proposition shows that the second arrangement
supplies exactly the two equations that are missing.
\begin{proposition}\label{prop:eight}
For general geometry, the twelve equations~\eqref{eq:sixA} and~\eqref{eq:sixB} contain exactly eight linearly
independent equations. Four equations are thus common to the two arrangements, in accordance with $6+6-4=8$.
\end{proposition}
\begin{proof}
The proof counts the equations before the elimination. The first arrangement~\eqref{eq:lA} and the second
arrangement~\eqref{eq:lB} consist of 14 equations each. We first show that six of these equations are common to
both arrangements.

Both arrangements concern the same two lines, the axes of joints~2 and~6. The first arrangement describes the
axis of joint~6 as seen from the axis of joint~2, and the second describes the axis of joint~2 as seen from the
axis of joint~6. Some combinations of the 14 quantities depend only on the relative position of these two lines. They are found as follows.
Let $\bv u_2$ and $\bv p_2$ denote the direction
and a point of the axis of joint~2 in the frame of link~2. Both are constants. Let $\bv u$ and $\bv p$ denote the
direction and the point of the axis of joint~6 that the left-hand side of~\eqref{eq:A} gives in the same frame
(Figure~\ref{fig:writeups}(c)). We now describe the axis of joint~6 in a frame that is attached to the axis of joint~2,
with origin $\bv p_2$ and $z$ axis $\bv u_2$. In this frame, the point of the axis of joint~6 is
$\bv r=\bv p-\bv p_2$, and the 14 quantities~\eqref{eq:rho} are formed with $\bv r$ in place of $\bv p$. A rotation
about the axis of joint~2 changes the two components of a vector that are perpendicular to $\bv u_2$. It changes
neither the component along $\bv u_2$ nor a scalar product. The left column of the following list holds the 14 quantities. The right column holds the part of each
quantity that is not changed by this rotation. The number next to each entry counts its components.
\begin{equation}
\begingroup\renewcommand{\arraystretch}{1.2}
\begin{array}{@{}l@{\hspace{4pt}}r@{\hspace{9pt}}l@{\hspace{4pt}}r@{}}
\text{Quantity} & & \text{Unchanged part} & \\
\hline
\bv u & 3 & \bv u_2\!\cdot\!\bv u & 1\\
\bv r & 3 & \bv r\!\cdot\!\bv u_2 & 1\\
\bv r\!\cdot\!\bv r & 1 & \bv r\!\cdot\!\bv r & 1\\
\bv r\!\cdot\!\bv u & 1 & \bv r\!\cdot\!\bv u & 1\\
\bv r\times\bv u & 3 & (\bv r\times\bv u)\!\cdot\!\bv u_2 & 1\\
(\bv r\!\cdot\!\bv r)\bv u-2(\bv r\!\cdot\!\bv u)\bv r & 3 &
(\bv r\!\cdot\!\bv r)(\bv u_2\!\cdot\!\bv u)-2(\bv r\!\cdot\!\bv u)(\bv r\!\cdot\!\bv u_2) & 1\\
\hline
\multicolumn{2}{@{}l@{\hspace{9pt}}}{\text{Total}\hfill 14} & & 6
\end{array}
\endgroup\label{eq:six}
\end{equation}
The right column contains six quantities. By property~(ii) of Section~\ref{sec:rr}, each of them is a linear
combination of $1$ and the 14 quantities of the first arrangement. They are scalar and triple products of
$\bv u_2$, $\bv u$, and $\bv r$. Such products do not depend on the frame in which the two axes are described, but
only on the relative position of the two axes.

The second arrangement describes the same two axes with exchanged roles. It describes the axis of joint~2 in a
frame attached to link~5, where the axis of joint~6 is constant. Here, $\bv u_2,\bv p_2$ belong to the axis of
joint~6 and $\bv u,\bv p$ to the axis of joint~2. This exchange replaces $\bv r$ by $-\bv r$ and exchanges
$\bv u_2$ and $\bv u$. Under it, $\bv r\!\cdot\!\bv u$ and $\bv r\!\cdot\!\bv u_2$ are exchanged up to sign, and the
other four quantities of~\eqref{eq:six} change at most their sign. The second arrangement therefore contains the
same six quantities. In both arrangements, the two sides of an equation give the same quantity, once through
joints~3, 4, and~5 and once through the base and the target. The six quantities therefore give the same six
equations in both arrangements. The following list places the 14 quantities of the two arrangements side by
side, split into the parts of~\eqref{eq:six}. The frame marks the six unchanged parts, which are shared by both
arrangements.
\begin{equation}
\begin{tikzpicture}[baseline=(current bounding box.center), every node/.style={inner sep=1.5pt}]
\node (ha) at (0,0) {First arrangement};
\node (hb) at (3.15,0) {Second arrangement};
\draw[line width=0.4pt] ($(ha.south west)+(0,-0.03)$) -- ($(ha.south east)+(0,-0.03)$);
\draw[line width=0.4pt] ($(hb.south west)+(0,-0.03)$) -- ($(hb.south east)+(0,-0.03)$);
\node (a1) at (0,-0.58) {8 changed parts};
\node (a2) at (0,-1.16) {6 unchanged parts};
\node (b2) at (3.15,-1.16) {6 unchanged parts};
\node (b3) at (3.15,-1.74) {8 changed parts};
\begin{scope}[on background layer]
\node[draw=keyline, fill=keyfill, line width=0.6pt, rounded corners=2pt, inner xsep=3pt, inner ysep=2pt,
      fit=(a2)(b2)] (both) {};
\end{scope}
\node[text=keyink, anchor=east] at ($(both.west)+(-0.12,0)$) {Shared:};
\end{tikzpicture}\label{eq:shared}
\end{equation}
In total, $14+14-6=22$ distinct equations are therefore available from the two arrangements.

It remains to count the functions that are eliminated. The right-hand sides of the first arrangement are linear
combinations of $1$ and the eight products of $q_1$ and $q_2$. Those of the second arrangement are linear
combinations of $1$ and the eight products of $q_6$ and $q_1$. Since $\cos q_1$ and $\sin q_1$ occur in both
lists, the 22 equations involve $8+8-2=14$ nonconstant functions of the eliminated angles. Eliminating 14
functions from 22 equations leaves eight equations in $q_3,q_4,q_5$ alone, as the following count shows.
\begin{equation}
\begingroup\renewcommand{\arraystretch}{1.2}
\begin{array}{@{}l@{\qquad}r@{}l@{}}
\text{Distinct equations} & 14+14-6 & {}=22\\
\text{Eliminated functions} & 8+8-2 & {}=14\\
\hline
\text{Remaining equations} & 22-14 & {}=\mathbf{8}
\end{array}
\endgroup\label{eq:count}
\end{equation}
The twelve
equations~\eqref{eq:sixA} and~\eqref{eq:sixB} result from this elimination, so that at most eight of them are
independent. For general geometry, all eight are independent. The rank is eight for the random manipulators of
Section~\ref{sec:exp-checks}, and it can only be smaller for special link parameters and targets.
\end{proof}

\subsection{Joint angles from the merged system}\label{sec:linsys}
Proposition~\ref{prop:eight} provides eight independent equations in $q_3,q_4,q_5$. They are linear
combinations of~\eqref{eq:sixA} and~\eqref{eq:sixB}. In those equations, $q_3$ is fixed, and the products of
$q_4$ and $q_5$ are the unknowns. We refer to the retained angle that is fixed as the \emph{fixed angle} and to
the other two as the \emph{free angles} (last column of Table~\ref{tab:roles}). By property~(i) of
Section~\ref{sec:rr}, the left-hand sides of both arrangements are of degree one in every angle, so that any
retained angle can be the fixed angle. We fix the middle one, $q_4$, for the reason given in
Section~\ref{sec:fallback}. Stacked into one system, the twelve equations then read
\begin{equation}
\begin{bmatrix}N\,P(q_4)\\[2pt] N'P'(q_4)\end{bmatrix}\bv m(q_3,q_5)
-\begin{bmatrix}N\bv d\\[2pt] N'\bv d'\end{bmatrix}=\bv 0.\label{eq:regroup}
\end{equation}
Here, $P(q_4)$ is not the matrix of~\eqref{eq:lA} at another angle. It collects the same left-hand side by the
products of $q_3$ and $q_5$ instead of those of $q_4$ and $q_5$. The matrix of~\eqref{eq:regroup} has twelve
rows and nine columns. Its first column multiplies the constant $1$ of $\bv m$, and its other eight columns
multiply the other eight entries of $\bv m(q_3,q_5)$. We denote the vector of these eight entries by $\bv x$,
\begin{multline}
\bv x=(\cos q_3,\ \sin q_3,\ \cos q_5,\ \sin q_5,\ \cos q_3\cos q_5,\\
\cos q_3\sin q_5,\ \sin q_3\cos q_5,\ \sin q_3\sin q_5)^\top.\label{eq:x}
\end{multline}
Only eight of the twelve rows are independent. The
following scheme shows how the system is reduced.
\begin{equation}
\begin{tikzpicture}[baseline=(current bounding box.center), x=1cm, y=1cm, font=\footnotesize,
  every node/.style={inner sep=1.5pt}]
\fill[neutral!14] (0,0) rectangle (0.3,2.4);
\draw[line width=0.6pt] (0,0) rectangle (2.7,2.4);
\draw[line width=0.4pt] (0.3,0) -- (0.3,2.4);
\draw[line width=0.4pt, dashed] (0,1.2) -- (2.7,1.2);
\node at (1.5,1.8) {$N\,P(q_4)$};
\node at (1.5,0.6) {$N'P'(q_4)$};
\node[anchor=south] at (0.15,2.42) {$1$};
\node[anchor=south] at (1.5,2.42) {$\bv x$};
\node[anchor=north] at (1.35,-0.04) {12 rows, 9 columns};
\draw[-{Stealth[length=1.6mm]}, line width=0.6pt, draw=black!70] (2.95,1.2) -- (4.55,1.2);
\node[anchor=south, text=black!75] at (3.75,1.23) {Proposition~\ref{prop:eight}};
\node[anchor=north, text=black!75, align=center] at (3.75,1.17) {(8 independent\\combinations)};
\node[draw=keyline, fill=keyfill, line width=0.6pt, minimum width=1.6cm, minimum height=1.6cm, inner sep=0pt]
  (A) at (5.6,1.2) {$A(q_4)$};
\node[anchor=south] at (5.6,2.02) {$\bv x$};
\node[anchor=north] at (5.6,0.36) {8 rows, 8 columns};
\node at (6.72,1.2) {$=$};
\node[draw, fill=neutral!14, line width=0.6pt, minimum width=0.3cm, minimum height=1.6cm, inner sep=0pt]
  (b) at (7.2,1.2) {};
\node[anchor=south] at (7.2,2.02) {$\bv b$};
\end{tikzpicture}\label{eq:scheme}
\end{equation}
The shaded column holds the constant terms. They are moved to the right-hand side, where they form $\bv b$ together
with the vectors $N\bv d$ and $N'\bv d'$. This gives the square system
\begin{equation}
A(q_4)\,\bv x=\bv b(q_4),\qquad A\in\mathbb R^{8\times8},\label{eq:lin}
\end{equation}
where every entry of $A$ and $\bv b$ is of the form $a+b\cos q_4+c\sin q_4$. We refer to~\eqref{eq:lin} as
the \emph{merged system}. Its fixed angle is $q_4$, and its free angles are $q_3$ and $q_5$. The eight equations are
independent as functions of the three angles $q_3,q_4,q_5$. This does not imply that they remain independent as
linear equations in $\bv x$ after $q_4$ is fixed. The rank of $A(q_4)$ is therefore a separate question. For general geometry, the matrix
$A(q_4)$ is not identically rank deficient (Sections~\ref{sec:fallback} and~\ref{sec:exp-checks}). It then has
full rank except at finitely many values of $q_4$, and the solution $\bv x$ is unique at all other values. A solution $\bv x$
of~\eqref{eq:lin} corresponds to an IK solution only if its entries are the sines and cosines of two angles and
their products. In terms of the entries of $\bv x$, this requires the following six relations.
\begin{equation}
\begin{gathered}
x_1^2+x_2^2=1,\quad x_3^2+x_4^2=1,\\ x_5=x_1x_3,\quad x_6=x_1x_4,\quad x_7=x_2x_3,\quad x_8=x_2x_4 .
\end{gathered}\label{eq:consistent}
\end{equation}
At the angle $q_4$ of every IK solution, the solution $\bv x$ of~\eqref{eq:lin} satisfies these relations.
For general geometry, these are the only such angles (Appendix~\ref{sec:sixteen}).

\emph{Comparison with the classical method.} The classical method of Section~\ref{sec:sigma} has no
counterpart of the six relations~\eqref{eq:consistent}, because its multiplication by $z_4$ takes their place.
The six equations~\eqref{eq:H} have nine unknowns, the monomials in $\bv y$. Their products with $z_4$ are the
same six equations for the nine monomials in $z_4\bv y$. If the entries of $\bv y$ and of $z_4\bv y$ were
treated as eighteen independent unknowns, these would be two separate systems of six equations for nine unknowns
each. Such systems have nonzero solutions for every value of $q_3$, and no condition on $q_3$ would follow. The
condition arises because six monomials of $z_4\bv y$ are identified with monomials of $\bv y$
in~\eqref{eq:monomials}. This identification uses the relations between the unknowns. It reduces the eighteen
unknowns to the twelve entries of $\bv v$, so that the twelve equations form the square
system~\eqref{eq:classical} with the condition~\eqref{eq:det}. The merged system needs no multiplication,
because it has as many equations as unknowns. The relations between its unknowns are therefore not used when the
system is formed. They are stated separately as~\eqref{eq:consistent}, and they give the conditions on $q_4$.\footnote{Appendix~\ref{app:eig}
applies the multiplication to the merged system as well. Its eight equations are multiplied by $1$, $z_3$, $z_5$,
and $z_3z_5$, which gives 32 equations for 16 monomials. The six relations~\eqref{eq:consistent} are then not
stated. They are used when the monomials of the multiplied equations are identified, as in the classical method,
and the condition on $q_4$ is the singularity of the matrix formed by these equations.}

\emph{Computation of $q_4$.}\label{sec:compute}\label{sec:q4eig}\label{sec:rest}\label{sec:completeness} Since
$\bv x$ depends on $q_4$ alone, the relations~\eqref{eq:consistent} are conditions on $q_4$ alone. They are
solved from values, like~\eqref{eq:det} in Section~\ref{sec:q3}. By Cramer's rule,
\begin{equation}
x_j=\frac{D_j(q_4)}{D(q_4)},\qquad j=1,\dots,8.\label{eq:cramerx}
\end{equation}
Here, $D=\det A$, and $D_j$ is the determinant of $A$ with its $j$th column replaced by
$\bv b$. Every entry of $A$ and $\bv b$ is of degree one in $\cos q_4$ and $\sin q_4$, so that $D$ and $D_j$ are
trigonometric polynomials in $q_4$ of degree at most~8. Inserting~\eqref{eq:cramerx} into~\eqref{eq:consistent} and multiplying by $D^2$ gives
\begin{equation}
\begin{gathered}
D_1^2+D_2^2-D^2=0,\quad D_3^2+D_4^2-D^2=0,\\
D\,D_5-D_1D_3=0,\quad D\,D_6-D_1D_4=0,\\
D\,D_7-D_2D_3=0,\quad D\,D_8-D_2D_4=0.
\end{gathered}\label{eq:sixpoly}
\end{equation}
The product of two trigonometric polynomials is again a trigonometric polynomial, and the degrees add. Each
left-hand side of~\eqref{eq:sixpoly} is therefore a trigonometric polynomial in $q_4$ of degree at most~16. It can
thus be written in two ways, which are shown here for the first one with $z_4=e^{\ii q_4}$,
\begin{equation}
\underbrace{D_1^2+D_2^2-D^2}_{\text{implicit form}}
=\underbrace{\sum_{k=-16}^{16}c_k\,z_4^{k}}_{\text{explicit form}},\label{eq:sixfourier}
\end{equation}
and the other five likewise. The implicit form is not expanded. As for the determinant
in~\eqref{eq:detfourier}, only its values are computed. For a given $q_4$, the two left-hand sides are
evaluated on the $3\times3$ grid of $(q_3,q_5)$. These values give the matrices $P(q_4)$ and $P'(q_4)$
of~\eqref{eq:regroup}, in the same way as the vectors $\bv g_{jk}$ in~\eqref{eq:gdft}. They give $A$ and $\bv b$ as
numbers, and the nine determinants $D$ and $D_j$ give the value of each implicit form. The coefficients $c_k$
of the explicit form follow from the values at 33 equally spaced angles by~\eqref{eq:dftc}. The roots of each polynomial then follow from its companion matrix as in
Section~\ref{sec:q3}. The common roots of the six polynomials on
the unit circle are the angles $q_4$ at
which $\bv x$ satisfies~\eqref{eq:consistent}.\footnote{As in Section~\ref{sec:q3}, the polynomial coefficients are avoided in practice. The same
angles are obtained as the eigenvalues of a real problem of size 16 (Section~\ref{sec:fallback} and
Appendix~\ref{app:eig}), and the released code computes them in this way. Appendix~\ref{app:rest} gives the details for the remaining angles.}
Since the relations hold at the angle $q_4$ of every solution, no solution is lost. The finitely many zeros of
$D$, at which $\bv x$ is not unique, are examined separately. For each root, $\bv x$ gives $q_3$ and $q_5$, and
the remaining angles follow as in Section~\ref{sec:q3}. A target is called
\emph{nondegenerate} if it has finitely many solutions and the Jacobian is nonsingular at each of them. Its
solutions are then isolated. We call any other target \emph{degenerate} in this paper.

\subsection{Choice of the retained joints}\label{sec:fallback}\label{sec:complete}\label{sec:unknown}
\begin{figure*}[t]
\centering
\includegraphics[width=\textwidth]{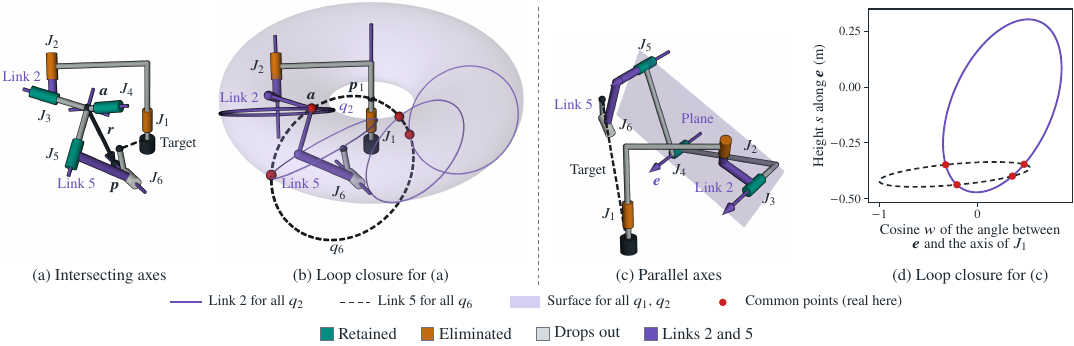}
\caption{Reason why at most six of the eight equations are independent when the axes of joints 3 and~5
intersect or are parallel at a fixed $q_4$ (Lemma~\ref{prop:six}). The loop connects link~2 and link~5 on two sides.
One side passes through the retained joints 3, 4, and 5. The other side passes through joint~6, the
target, the base, and joints 1 and~2. The thin violet lines are joint axes. (a)~Retained side with the
axes of joints 3, 4, and 5 intersecting at a point $\bv a$. Relative to link~2, link~5 can only rotate about
$\bv a$. The vector $\bv r$ points from $\bv a$ to the point $\bv p$ of the axis of joint~6 and is fixed on
link~5. (b)~Other side for (a), drawn without the retained joints. Link~2 and link~5 each carry the point
$\bv a$, and the loop closes when the two points coincide. The point $\bv a$ of link~5 moves on a circle about
the axis of joint~6 as $q_6$ varies. The point $\bv a$ of link~2 moves on a circle about the axis of joint~2 as
$q_2$ varies, and joint~1 turns this circle about its axis, so that it sweeps a surface. The point $\bv p_1$ lies on the axis
of joint~1. The two points coincide
at the four points at which the first circle meets this surface. (c)~Retained side with the axes of joints 3, 4,
and 5 parallel. Their common direction is $\bv e$. Relative to link~2, link~5 can only move in a plane
perpendicular to $\bv e$, which is shown as a rectangle. (d)~Other side for (c). Link~2 and link~5 each carry this
plane, and the loop closes when the plane of link~5 coincides with the plane of link~2. The plane of link~5 turns
about the axis of joint~6 as $q_6$ varies. The plane of link~2 turns about the axis of joint~2 as $q_2$ varies,
and joint~1 turns it further about the axis of joint~1. Two planes coincide when they have the same direction
$\bv e$ and the same height along $\bv e$. A direction and a height are not a point of space as in (b), so they
are shown in a plot. The horizontal axis shows the cosine $w$ of the angle between $\bv e$ and the axis of
joint~1. The vertical axis shows the height $s$ of the plane along $\bv e$, measured from a point of the axis of
joint~1. Joint~1 changes neither $w$ nor $s$. As $q_2$ varies, the pair $(w,s)$ of the plane of link~2 moves on
an ellipse. As $q_6$ varies, the pair of the plane of link~5 moves on another ellipse. The two planes can be
brought to coincide at the four common points.}
\label{fig:loopsides}
\end{figure*}
Proposition~\ref{prop:eight} holds for general geometry. Eight is the largest number of independent equations
that the two arrangements provide, and special geometry can reduce it. The matrix $A(q_4)$ is then identically rank deficient
(Section~\ref{sec:special}), Cramer's rule does not apply, and the merged system does not determine $\bv x$. The following
lemma identifies one geometry of this kind. It concerns the axes of the two free
angles, which we call the \emph{free axes}.
\begin{lemma}\label{prop:six}
Let any one of the retained angles be the fixed angle, and suppose that at its value the free axes intersect
at a point or are parallel. Consider the equations obtainable from~\eqref{eq:A} and~\eqref{eq:B} as linear
equations in the eight products of the sines and cosines of the free angles. Then at most six of them are
independent.
\end{lemma}
\begin{proof}[Proof (axes intersecting at a point $\bv a$)]
We refer to the rigid body in front of the first free joint as the front body. The rigid body behind
the second free joint is the back body. The point $\bv a$ lies on both free axes and is therefore fixed on
both bodies. For all values of the two free angles, the back body can therefore only \emph{rotate about} $\bv a$
relative to the front body (Figure~\ref{fig:loopsides}(a)). Its placement is thus an orientation, which is described by nine numbers (the
coordinates of three orthogonal directions of the back body). Let $\bv p$ again denote the point of the axis of joint~6, and let $\bv r$ denote the vector from $\bv a$ to
$\bv p$, so that $\bv p=\bv a+\bv r$ (Figure~\ref{fig:loopsides}(a)). The points $\bv a$ and $\bv p$ are both
fixed on the back body. The vector $\bv r$ therefore rotates with the back body, whereas $\bv a$ is constant in
the frame of the front body. The direction $\bv u$ of the axis of joint~6 and the product $\bv r\times\bv u$
rotate with the back body as well, and the scalar products $\bv r\!\cdot\!\bv r$ and $\bv r\!\cdot\!\bv u$
are constants. The left column of the following list holds the quantities~\eqref{eq:rho}. The right column holds
what they become with this substitution.%
\predisplaypenalty=0\relax
\begin{equation}
\begin{aligned}
\bv u&=\bv u\\
\bv p&=\bv a+\bv r\\
\bv p\!\cdot\!\bv p&=\bv a\!\cdot\!\bv a+2\bv a\!\cdot\!\bv r+\bv r\!\cdot\!\bv r\\
\bv p\!\cdot\!\bv u&=\bv a\!\cdot\!\bv u+\bv r\!\cdot\!\bv u\\
\bv p\times\bv u&=\bv a\times\bv u+\bv r\times\bv u\\
(\bv p\!\cdot\!\bv p)\bv u-2(\bv p\!\cdot\!\bv u)\bv p&=(\bv a\!\cdot\!\bv a+\bv r\!\cdot\!\bv r)\bv u-2(\bv a\!\cdot\!\bv u)\bv a\\
&\quad{}-2(\bv r\!\cdot\!\bv u)(\bv a+\bv r)\\
&\quad{}-2\bv a\times(\bv r\times\bv u)
\end{aligned}\label{eq:pivot}
\end{equation}
\predisplaypenalty=10000\relax
Every entry of the right column is the sum of a constant and a linear combination of the nine numbers, because
$\bv a$ is constant and $\bv u$, $\bv r$, and $\bv r\times\bv u$ rotate with the back body.

Consider now the other side of the loop (Figure~\ref{fig:loopsides}(b)). It passes through joints 6, 1, and 2.
On this side, the point $\bv a$ of the back body must coincide with the point
$\bv a$ of the front body. The target fixes the axis of joint~6 relative to the base. As $q_6$ varies, the
point $\bv a$ of the back body therefore moves on a circle about this axis. As $q_2$ varies, the point
$\bv a$ of the front body moves on a circle about the axis of joint~2. Joint~1 turns this circle about its
axis, so that it sweeps a surface. The loop closes where the circle of the back
body meets this surface.
A circle meets such a surface in four points in general when complex points are included. The reason is
that joint~1 changes neither the height of a point along its axis nor its distance from a point $\bv p_1$ of this axis. In
the plane of these two quantities, each of the two circles becomes an ellipse, and two ellipses have four common points. The loop can thus be closed at $\bv a$ in four ways. In each
of them, the links outside the retained joints are fixed. A common point determines $q_6$ and $q_2$ and then
$q_1$. It thereby determines the
orientation of the back body, that is, one set of values of the nine numbers. Every equation obtained by removing $q_1,q_2,q_6$ is a consequence of the loop-closure equation. It therefore holds whenever both sides
of~\eqref{eq:A} and~\eqref{eq:B} describe the same placement, and in particular at each of the four sets of
values. Such an equation has the form $c_0+c_1n_1+\dots+c_9n_9=0$, where $n_1,\dots,n_9$ are the nine numbers and
$c_0,\dots,c_9$ are ten coefficients. It must hold for each of the four sets of values of the nine numbers, and
each set gives one linear condition on the ten coefficients. Ten coefficients with four conditions leave six undetermined
ones, just as a line in the plane has three coefficients and is determined by two of its points. Consequently, at most
$10-4=6$ independent equations exist. For a fixed $q_4$, the nine numbers are linear in the eight products. An
equation in the eight products is therefore an equation of this form, and the same bound applies.
\end{proof}
The proof also shows how this case differs from the general one. For general free axes and a fixed $q_4$,
the eight equations admit exactly one set of values of the eight products. For intersecting free axes, all
equations hold for the four orientations of the back body that close the loop, and only six of them remain
independent.

For parallel free axes, the common point is replaced by the common direction of the axes, which we denote by
$\bv e$ (Figure~\ref{fig:loopsides}(c)). Relative to the front body, the back body can then only move in a plane
perpendicular to $\bv e$. Its placement is a planar motion, which is again described by nine numbers. Both bodies
carry this plane, just as both carry the point $\bv a$ in the intersecting case. On the other side of the loop,
joints 6, 1, and 2 must therefore make the plane of the back body coincide with the plane of the front body. Two
planes coincide when they have the same direction $\bv e$ and the same height along $\bv e$. This condition cannot
be drawn like the one of Figure~\ref{fig:loopsides}(b), because a direction and a height along it are not a point
of space. Let $w$ denote the cosine of the angle between $\bv e$ and the axis of joint~1, and let $s$ denote the
height of the plane along $\bv e$, measured from a point of this axis. Joint~1 turns the plane of the front body
about the axis of joint~1, which changes neither $w$ nor $s$.
Both quantities are linear in the cosine and the sine of $q_2$ for the front body and of $q_6$ for the back body.
In a plot of $s$ against $w$, each body therefore gives an ellipse, and the loop closes at the four common points
of the two ellipses (Figure~\ref{fig:loopsides}(d)). The same count thus applies. In both cases, the
two arrangements yield the \emph{same} six equations, so that merging them adds no equation. The
ranks are confirmed numerically in Section~\ref{sec:exp-checks}.

Two measures keep this loss of rank away from the solver, and a rank test decides when the second one
is applied.

\emph{First measure: fixing the middle angle.}\label{sec:middle} Lemma~\ref{prop:six} is the reason why the middle
retained angle is fixed. If $q_3$ or $q_5$ were fixed, the free axes would be those of two adjacent joints.
Adjacent axes are mounted on one link. If they intersect or are parallel, they do so for every value of the fixed
angle, and adjacent axes of this kind are the rule in practical robots. With $q_4$ fixed, the free axes are
those of joints 3 and~5, which are not adjacent. They intersect or are parallel for every value of $q_4$ only in
particular robots, for example if the axes of joints 3, 4, and 5 are concurrent or all parallel. Section~\ref{sec:exp-special} quantifies the effect of this choice. Earlier
eliminations that fix the middle one of the three angles describe this choice as arbitrary \citep{cao2023}. For
the merged formulation, by contrast, this choice is not arbitrary.

\emph{Second measure: changing the set of retained joints.} The first measure does not remove every case. Robots such
as those with concurrent axes 3, 4, and 5 remain. Moreover, Lemma~\ref{prop:six} is a sufficient condition,
and other geometries with an identically rank-deficient $A(q_4)$ may exist. In such a case, three other consecutive joints are
retained. This is possible because the loop is closed. Equation~\eqref{eq:fk} is equivalent to
\begin{equation}
R_z(q_1)F_1\cdots R_z(q_5)F_5\,R_z(q_6)\bigl(F_6T^{-1}B\bigr)=I.\label{eq:cycle}
\end{equation}
The left-hand side is a product of six factors of the same form, in which the transform $F_6T^{-1}B$ through
the target and the base takes the place of $F_6$. Since the product is the identity, any of
the six factors can stand last. The angle of the last factor is the one that drops out in the first arrangement,
and the other roles of Table~\ref{tab:roles} follow from it along the loop. The result is the loop-closure
equation of a 6R chain whose base and target are the identity, and the method above applies to it without change.
The six choices thus provide six sets of retained joints, namely $(3,4,5)$, $(4,5,6)$, $(5,6,1)$,
$(6,1,2)$, $(1,2,3)$, and $(2,3,4)$.
The sets differ in cost. For $(3,4,5)$ and $(2,3,4)$, the left-hand sides of both arrangements are constants of
the robot. For $(1,2,3)$ and $(4,5,6)$, one of them contains the target and is recomputed for each query from 27
matrix products. For $(5,6,1)$ and $(6,1,2)$, both are recomputed.
The possibility of changing the set does not make the first measure unnecessary. With $q_3$ or $q_5$
fixed, an arm whose adjacent axes all intersect or are parallel would be left with the sets whose free axes
are joined through the target. These sets are the most expensive ones, and they fail as well when the tool axis
intersects the axis of joint~1 or is parallel to it, as in top-down grasping.

\emph{Rank test.} To change the set, the solver has to decide for each target whether the current set can be
used. It does not decide this from the geometry, because the list of geometries that fail is not known to be
complete. Instead, it applies a test to each target, which we call the rank test. The test is not applied to
$A(q_4)$ itself. The solver does not compute $q_4$ from the six polynomials of
Section~\ref{sec:linsys}, because this form is not suited for computation (Section~\ref{sec:algorithm}). It uses an equivalent form, which is a $16\times16$ matrix $S(q_4)$ that depends on
$q_4$ and is singular at the angle $q_4$ of every solution. These angles are obtained from it as eigenvalues, and
we refer to this computation as the $16\times16$ problem.\footnote{Appendix~\ref{app:eig} derives the matrix
$S(q_4)$, describes the test as it is implemented, and gives the details of the statements that follow.} The
rank test examines whether $S(q_4)$ is singular for every $q_4$, that is, whether it is identically rank
deficient. Every angle would then be an eigenvalue, and the set cannot be used. In the implementation, the test
accepts a set if a condition number of the $16\times16$ problem does not exceed $10^{7}$
(Section~\ref{sec:exp-arms}). If a set passes the test, the angle $q_4$ of every solution is
among the eigenvalues, so that no solution is lost with this set. If a set does not pass, the next set is taken.
The outcome of the test is closely related to the rank of $A(q_4)$, but the two are not equivalent, because the
step from the merged system to the matrix $S(q_4)$ can lose rank by itself. For an arm whose first two axes
intersect and whose wrist is spherical, such as the Kawasaki RS007L, $A(q_4)$ has rank~8 with joints 3, 4, and 5
retained, but this set does not pass the test. The solver then retains joints 2, 3, and 4, which has the same
cost. Conversely, a set can pass the test although $A(q_4)$ is identically rank deficient, which occurs for the
manipulators of Section~\ref{sec:exception}. For this reason, the solver relies on the outcome of the test alone.

At construction, the solver tests the six sets on three random targets. The sets that pass the test for all
three are placed first, in the order of their cost, and the other sets follow. For each query, the solver takes
the six sets in this order and uses the first one that passes the test for the given target. In the
experiments of Section~\ref{sec:exp}, a set passes the test for every nondegenerate target except
\NCFallback\ targets of one arm, for which the sets are rejected for numerical reasons
(Section~\ref{sec:exp-arms}). However, there is a kind of geometry for which the rank test fails for all six sets (Section~\ref{sec:exception}).

\subsection{Fallback and completeness}\label{sec:exception}
\begin{figure*}[t]
\centering
\includegraphics[width=\textwidth]{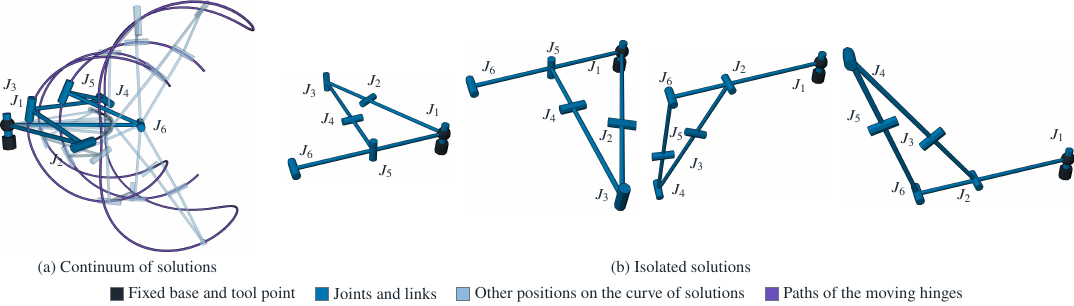}
\caption{Closed chains of six links with perpendicular adjacent axes and zero offsets, drawn as manipulators
whose target is the base frame. The tool point at the end of link~6 then lies on the base, and link~6 does not
move. (a)~The link lengths satisfy~\eqref{eq:bricard}. The chain moves with one degree of freedom, so that its
solutions form a continuum. Six positions along one closed curve of solutions and the paths of the four moving hinges are shown. (b)~The same chain with a longer sixth link, for which~\eqref{eq:bricard} does not hold. The
chain is rigid, and its four isolated solutions are shown one by one, seen from the same side. In each of them, the six hinges lie in one plane.
This is the failure case, for which no set of retained joints passes the rank test.}
\label{fig:failure}
\end{figure*}

We have found one kind of geometry for which none of the six sets of retained joints passes the rank test,
although the solutions are isolated. It is a closed chain of six links in which adjacent axes are perpendicular and all offsets are
zero (Figure~\ref{fig:failure}). In terms of the IK problem, this chain is a manipulator with such links whose target coincides with the
base frame. The chain is closed, so that every joint has two neighbors. The neighbors of joint~1 are joints 6 and~2, which are
joined through the target. For each of the six joints, the axes of its two neighbors lie in one plane for every
value of its angle. Lemma~\ref{prop:six} therefore applies to all six sets, and at most six equations are independent in
each of them. We generated \NExcLoops\ such chains with random link lengths. Each of them has four or eight real
solutions, all of which are isolated. The rank test fails for all six sets of each of these chains.
In our experiments, the failure occurs only when the target coincides with the base frame. For each of the same \NExcLoops\ manipulators, we also tested three targets that do not coincide with the base frame.
For every one of them, the rank test passes for at least five of the six sets, and all solutions are found
from the merged system.

Whether such a chain is rigid depends on its link lengths. Let $a_i$ denote the distance between the axes of
joints $i$ and $i+1$, where joint~7 stands for joint~1. If
\begin{equation}
a_1^2+a_3^2+a_5^2=a_2^2+a_4^2+a_6^2,\label{eq:bricard}
\end{equation}
the chain is a Bricard linkage \citep{baker1980}. It then moves with one degree of freedom, and its solutions form
closed curves (Figure~\ref{fig:failure}(a)). Such a target is degenerate, and the solver is not expected to solve it.
The \NExcLoops\ chains above do not satisfy~\eqref{eq:bricard}. They are rigid, like the chain of
Figure~\ref{fig:failure}(b), and their solutions are isolated. They are the failure case that this subsection treats.

\emph{Fallback.} For such a target, the solver uses a \emph{fallback}. It extends the
merged formulation by one multiplication and proceeds as in
Section~\ref{sec:sigma} with the roles of $q_3$ and $q_4$ exchanged. The angle $q_4$ is now the
fixed angle, and the unknowns are monomials in $z_3=e^{\ii q_3}$ and $z_5=e^{\ii q_5}$. The equations are the twelve
rows of the stacked system~\eqref{eq:regroup}, before its reduction to eight rows in~\eqref{eq:scheme}. That
reduction requires eight independent rows, whereas only six rows are independent in the present geometry. All
twelve rows are therefore kept. The dependent rows do no harm, because the rows are combined again below. As in~\eqref{eq:gjk}, the factor $z_3z_5$ turns them into polynomials of degree two in $z_3$ and in
$z_5$,
\begin{equation}
\begin{aligned}
z_3z_5\biggl(\begin{bmatrix}NP\\N'P'\end{bmatrix}\bv m-\begin{bmatrix}N\bv d\\N'\bv d'\end{bmatrix}\biggr)
&=\sum_{j=0}^{2}\sum_{k=0}^{2}\tilde{\bv g}_{jk}(q_4)\,z_3^{j}z_5^{k}\\
&=\tilde H(q_4)\,\tilde{\bv y}=\bv 0.
\end{aligned}\label{eq:htilde}
\end{equation}
Each $\tilde{\bv g}_{jk}$ is a vector of twelve coefficients. These nine vectors are the columns of
$\tilde H(q_4)\in\mathbb C^{12\times9}$, and $\tilde{\bv y}$ holds the nine monomials $z_3^{j}z_5^{k}$, in the
order of~\eqref{eq:H} with $z_3$ in place of $z_4$. This step adds no equation. The one multiplication is the
multiplication by $z_3$, which gives $\tilde H(q_4)\,(z_3\tilde{\bv y})=\bv 0$. The two sets of rows together read
\begin{equation}
\Gamma(q_4)\,\tilde{\bv v}=\bv 0,\qquad
\Gamma=\begin{bmatrix}\tilde H&0_{12\times3}\\0_{12\times3}&\tilde H\end{bmatrix},\label{eq:gamma}
\end{equation}
where $\tilde{\bv v}$ holds the twelve monomials $z_3^{j}z_5^{k}$ with $j\le3$ and $k\le2$, as $\bv v$
in~\eqref{eq:v},
\begin{multline}
\tilde{\bv v}=\bigl(1,\,z_5,\,z_5^2,\,z_3,\,z_3z_5,\,z_3z_5^2,\\
z_3^2,\,z_3^2z_5,\,z_3^2z_5^2,\,z_3^3,\,z_3^3z_5,\,z_3^3z_5^2\bigr)^{\!\top}.\label{eq:vtilde}
\end{multline}
In the first twelve rows, $\tilde H$ multiplies the first nine entries of $\tilde{\bv v}$, which are
$\tilde{\bv y}$. In the last twelve rows, it multiplies the last nine entries, which are $z_3\tilde{\bv y}$. The matrix $\Gamma(q_4)\in\mathbb C^{24\times12}$ has the form of the classical
matrix~\eqref{eq:classical} with twice as many rows, because both arrangements are used. Six independent equations
give twelve rows, and eight give sixteen. At the angle $q_4$ of a solution, the twelve monomials form
a nonzero vector that satisfies all rows, so that the rank of $\Gamma(q_4)$ is less than~12. A fixed random
matrix combines the rows into twelve, which gives a $12\times12$ matrix. Its determinant therefore vanishes at the angle $q_4$ of every solution. The entries of the matrix
are of degree one in $\cos q_4$ and $\sin q_4$, so that the determinant is a trigonometric polynomial of degree~12
in $q_4$. Its roots are computed as in Section~\ref{sec:q3}.\footnote{As there, the implementation avoids the
polynomial coefficients. It computes the same angles from a generalized eigenvalue problem of size~24, in a
form in which all matrices are real (Appendix~\ref{app:fallback}).} The combination of
the rows may introduce additional roots, which are rejected when the remaining angles are computed and the
pose is verified. No
solution is lost if the $12\times12$ matrix is not identically rank deficient, which the solver
tests at a test angle. For the \NExcLoops\ chains above, this test succeeds, and the solver
finds all \NExcLoopSol\ solutions. The fallback takes nearly twice as long as the computation of Section~\ref{sec:linsys} (Section~\ref{sec:exp-time}). It is thus used only if the rank test fails for all six sets.

\emph{Dependence on the retained joints.} Like the merged system, the fallback depends on the set of retained
joints. For a target with isolated solutions, $\Gamma(q_4)$ can be identically rank deficient with one set although
it is not with another. The following example was found by Joo-Ho Lee of Ritsumeikan University, who sent it to us
after reading an earlier version of this paper. In the standard Denavit--Hartenberg convention, the manipulator has the link lengths
$(1,1,0,0,2,1)$, the twist angles $(90^\circ,90^\circ,90^\circ,90^\circ,90^\circ,0^\circ)$, and zero offsets, and the
target is the base frame. This target has four solutions, all of which are real and isolated. With joints 3, 4,
and 5 retained, however, the rank of $\Gamma(q_4)$ is at most~10 for every $q_4$. A numerical examination shows that the
cause is a continuum of solutions at infinity. For every $q_4$, the twelve polynomials of~\eqref{eq:htilde} have a
common zero with $z_3=0$ and, in the same sense, one with $z_3=\infty$. Because $z_3=e^{\ii q_3}$ takes neither value
for any angle $q_3$, these zeros are not solutions of the IK problem. However, $\Gamma(q_4)$ does not distinguish
them from solutions. Which zeros lie at infinity depends on the retained joints. With each of the other five sets,
$\Gamma(q_4)$ is not identically rank deficient. Three of these sets pass the rank test, so that the solver returns
the four solutions from the merged system. One set is thus not sufficient for the fallback. The solver therefore
considers the six sets in the same order as before. It uses the first one for which the $12\times12$ matrix is
well conditioned at a test angle. If there is none, it uses the best-conditioned set.

\emph{Conjecture.} Whether the fallback succeeds for every target with finitely many solutions is an open
question. The example above shows that it does not succeed with every set of retained joints. The experiments of
this paper indicate that it succeeds with at least one of the six sets, and we state this as the following
conjecture.
\begin{conjecture}\label{conj:rank}
Consider a target that has finitely many solutions.\footnote{Solutions with complex
joint angles are counted as well, because the rank of $\Gamma(q_4)$ does not distinguish them from real solutions. A
target with finitely many real solutions and infinitely many complex ones is therefore not covered by the
conjecture.} Then $\Gamma(q_4)$ is not identically rank deficient for at least one of the six sets of
retained joints, so that the fallback loses no solution of this target.
\end{conjecture}
We have not found a proof. A proof has to cover every relation among the link parameters, and such relations are
not limited to intersecting and parallel axes. An example is the relation of the Bennett
linkage~\citep{bennett1914} between two consecutive links. The offset between the two links is zero, and the ratio
of the link length to the sine of the twist angle is the same for both. However, no exception to the conjecture
in this form has been found in our experiments. Sets B1 and B2 of Section~\ref{sec:exp-special} contain \NExcTargets\ nondegenerate targets.
Their manipulators cover the combinations of skew, intersecting, and parallel adjacent axes, and the relation of
the Bennett linkage. Each of these targets was tested with each of the six sets of retained joints, which gives
\NExcSets\ cases. In none of these cases is $\Gamma(q_4)$ identically rank deficient. If the conjecture
holds, no solution is lost for any geometry. This is the sense in which we call the solver complete.

\emph{Degenerate targets.} The solver is not expected to solve a target with a continuum of solutions. It reports
such a target as degenerate in three situations. In the first, the rank test fails for all six sets and the test of
the fallback fails as well. This occurs when every joint angle varies along the continuum, as in the movable chain
of Figure~\ref{fig:failure}(a). The matrix $\Gamma(q_4)$ of each set is then rank deficient on an interval of $q_4$
and is therefore identically rank deficient (Section~\ref{sec:special}). In the second, one of the remaining angles
is not determined at a root $q_4$, because the equations from which it is computed lose their rank there
(Appendix~\ref{app:rest}). In the third, the Jacobian is singular at a returned solution, which indicates a multiple
solution or a point of a continuum. Most targets with a continuum of solutions are detected in one of these three
ways. However, a continuum can also pass all of these tests, in which case the solver returns no solution
(Section~\ref{sec:exp-special}).

\subsection{Algorithm and computational cost}\label{sec:algorithm}
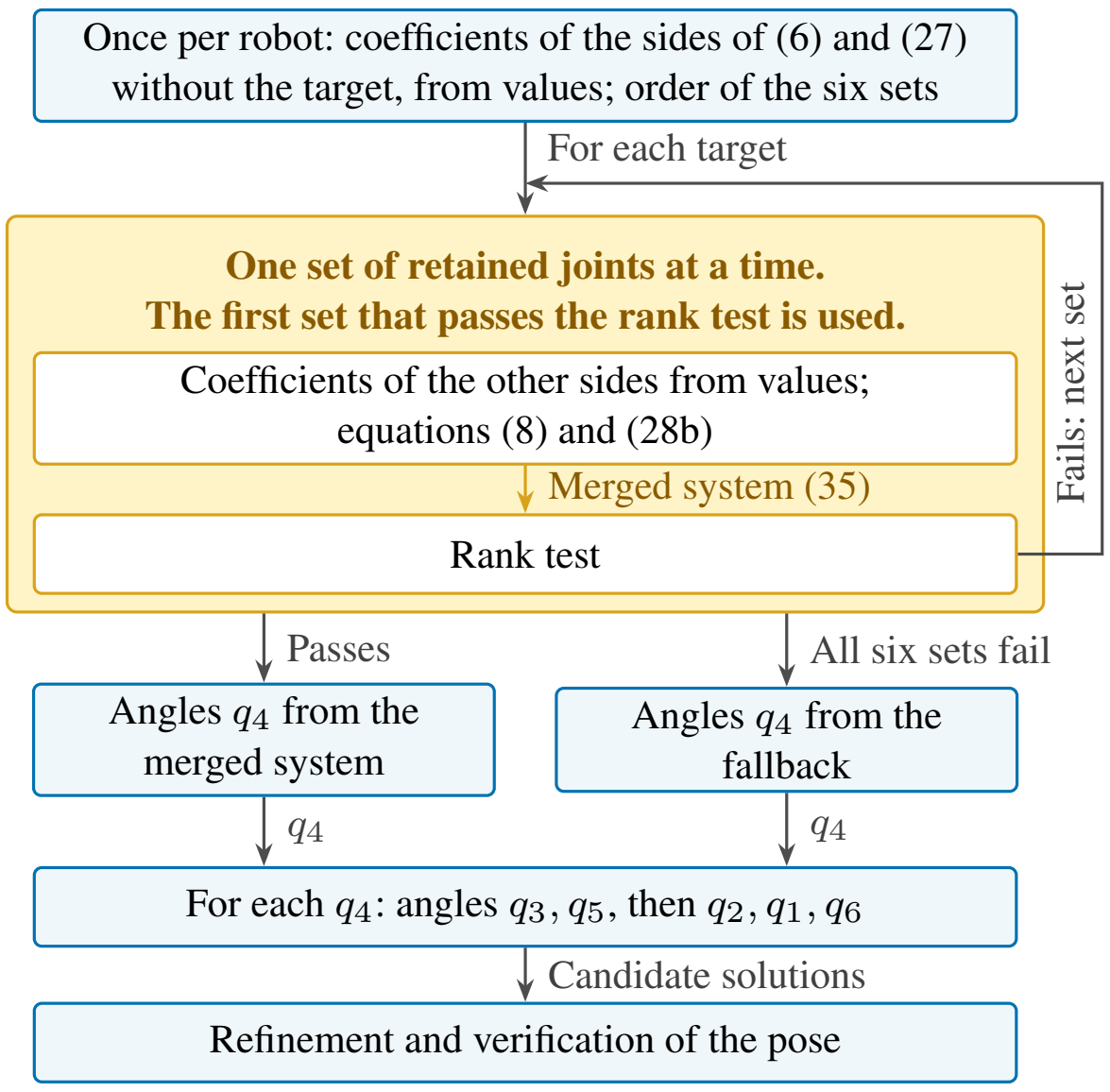
\begin{figure}[t]
\centering
\begin{tikzpicture}[
  st/.style={draw=#1, line width=0.6pt, rounded corners=1.5pt, align=flush center, font=\footnotesize,
             text width=67mm, inner sep=2.5pt, minimum height=5.5mm},
  st/.default=neutral,
  hf/.style={draw=neutral, line width=0.6pt, rounded corners=1.5pt, align=flush center, font=\footnotesize,
             text width=30.5mm, inner sep=2.5pt, minimum height=5.5mm},
  arr/.style={-{Stealth[length=1.6mm]}, line width=0.6pt, draw=#1},
  arr/.default=black!70,
  lab/.style={font=\footnotesize, anchor=west, inner sep=0pt, text=#1, xshift=1.5mm},
  lab/.default=black!75]
\node[st, fill=neutral!6] (pre) at (0,0.55)
  {Once per robot: coefficients of the sides of~\eqref{eq:A} and~\eqref{eq:B}\\ without the target, from values; order of the six sets};
\node[font=\footnotesize\bfseries, text=keyink, align=center] (hdr) at (0,-1.05)
  {One set of retained joints at a time.\\ The first set that passes the rank test is used.};
\node[st=keyline, fill=white] (eq) at (0,-1.85)
  {Coefficients of the other sides from values;\\ equations~\eqref{eq:sixA} and~\eqref{eq:sixB}};
\node[st=keyline, fill=white] (rt) at (0,-2.87) {Rank test};
\begin{scope}[on background layer]
  \node[draw=keyline, fill=keyfill, line width=0.6pt, rounded corners=2pt, inner xsep=1.8mm,
        inner ysep=1.2mm, fit=(hdr)(eq)(rt)] (key) {};
\end{scope}
\node[hf, fill=neutral!6] (e16) at (-1.83,-4.17) {Angles $q_4$ from the\\ merged system};
\node[hf, fill=neutral!6] (e24) at (1.83,-4.17) {Angles $q_4$ from the\\ fallback};
\node[st, fill=neutral!6] (rest) at (0,-5.34) {For each $q_4$: angles $q_3,q_5$, then $q_2,q_1,q_6$};
\node[st, fill=neutral!6] (out) at (0,-6.29) {Refinement and verification of the pose};
\coordinate (join) at ($(key.north)+(0,0.22)$);
\draw[arr] (pre) -- (key.north);
\node[lab] at ($(pre.south)+(0,-0.2)$) {For each target};
\draw[arr=keyline] (eq) -- (rt) node[lab=keyink, midway] {Merged system~\eqref{eq:lin}};
\draw[arr] (key.south -| e16) -- (e16) node[lab, midway] {Passes};
\draw[arr] (key.south -| e24) -- (e24) node[lab, midway] {All six sets fail};
\draw[arr] (e16) -- (e16 |- rest.north) node[lab, midway] {$q_4$};
\draw[arr] (e24) -- (e24 |- rest.north) node[lab, midway] {$q_4$};
\draw[arr] (rest) -- (out) node[lab, midway] {Candidate solutions};
\draw[arr] (rt.east) -| ($(key.east)+(0.4,0)$) |- (join);
\node[font=\footnotesize, text=black!75, rotate=90, anchor=south] at ($(key.east)+(0.4,0.15)$)
  {Fails: next set};
\end{tikzpicture}
\caption{Flow of the proposed solver. The steps run from top to bottom. Once per robot, the coefficients that do
not depend on the target are computed, and the six sets of retained joints are ordered
(Sections~\ref{sec:dft} and~\ref{sec:fallback}). For each target, the highlighted steps are carried out for one
set at a time until the rank test passes. If the test fails for all six sets, the fallback is used (Section~\ref{sec:exception}). The remaining angles follow for each $q_4$
(Appendix~\ref{app:rest}), and every solution is refined and verified.}
\label{fig:solverflow}
\end{figure}

Figure~\ref{fig:solverflow} summarizes the algorithm of Sections~\ref{sec:background} and~\ref{sec:merge}. Once
per robot, the coefficients that do not depend on the target are computed from values, and the six sets of
retained joints are ordered. For each target, the sets are taken in this order until the rank test passes. The
angles $q_4$ then follow from the merged system (Section~\ref{sec:linsys}), or from the fallback if the test
fails for all six sets (Section~\ref{sec:exception}). The remaining angles follow for each $q_4$. Each candidate
is then verified against the target pose, and repeated candidates are merged. A few Gauss--Newton steps on the
pose error precede the verification. These steps only improve the accuracy of the angles and are not part
of the method. Without them, a candidate already lies within $10^{-3}$\,rad of every solution of sets A and~B
(Section~\ref{sec:exp-limits}).

\emph{Implementation.} The implementation differs from this description in one respect. In
Sections~\ref{sec:q3}, \ref{sec:linsys}, and~\ref{sec:exception}, the angles are roots of trigonometric
polynomials whose coefficients follow from values. This form shows most directly what is computed, but it is not
suited for computation. The roots of a polynomial of high degree are sensitive to rounding errors in its
coefficients \citep{wilkinson1963}, and every coefficient requires many evaluations of a determinant. The
implementation therefore computes the same angles as eigenvalues. Section~\ref{sec:exp-trigpoly} compares the two
forms. For the angle $q_4$ of the merged formulation,
they are the eigenvalues of a real $16\times16$ matrix that is formed from the merged system. For the fallback and
for the classical elimination, they are the eigenvalues of a generalized problem of size~24.
Appendix~\ref{app:eig} derives these eigenvalue problems and describes the rank test as it is implemented. All
results of Section~\ref{sec:exp} are obtained in this way.

\emph{Computational cost.} The constant left-hand sides are computed once per robot
from 27 products of three link transforms each. For each target, the right-hand sides require 18 such products.
All further steps are dense linear algebra operations of fixed size. They comprise two QR factorizations of
$14\times8$ matrices, one QR factorization of a $32\times16$ matrix, and the eigenvalues of one real
$16\times16$ matrix. For each root, an elimination on a $12\times9$ matrix is added. Apart from the eigenvalue iteration and the
final refinement, the algorithm contains no iteration whose length depends on the data. It requires no initial
guess, and nothing has to be derived for a particular robot. The reference implementation consists of
\LinesNumpy\ lines of Python code with NumPy. The C++ implementation consists of \LinesCpp\ lines, which include its own
eigenvalue routine, and it has no dependency beyond the standard library.

\section{Effect of intersecting and parallel axes}\label{app:failure}\label{sec:analysis}
Section~\ref{sec:special} listed the common relations between joint axes for which the classical matrix is
identically rank deficient. This section analyzes these relations in detail. It proves the statements of
Section~\ref{sec:special}, and for each relation it shows why the merged system~\eqref{eq:lin} is not affected.
Other special cases, such as particular proportions of the links or a geometry that is close to a special one,
are not analyzed here. Table~\ref{tab:special} summarizes the results
for the classical matrix, for the merged formulation, and for the fallback. The two
relations that defeat the classical elimination are not relations between the free axes of the merged
formulation. The entries of the table on the retained axes are derived in Sections~\ref{sec:fallback}
and~\ref{sec:exception}, and Section~\ref{sec:exp} confirms all entries experimentally.

\begin{table*}[t]
\centering
\caption{Effect of intersecting or parallel axes on the classical elimination, the merged formulation, and the fallback}
\label{tab:special}
\footnotesize
\setlength{\tabcolsep}{3pt}
\begin{tabular*}{\textwidth}{@{\extracolsep{\fill}}>{\raggedright\arraybackslash}p{50mm}>{\raggedright\arraybackslash}p{36mm}>{\raggedright\arraybackslash}p{44mm}>{\raggedright\arraybackslash}p{36mm}@{}}
\toprule
Method & Classical elimination\newline (Section~\ref{sec:sigma}) & Merged formulation\newline (Section~\ref{sec:linsys}) & Fallback\newline (Section~\ref{sec:exception})\\
\midrule
Arrangements & First & First and second & First and second\\
Fixed angle & $q_3$ & $q_4$ (middle) & $q_4$ (middle)\\
Multiplication & By $z_4$ & None & By $z_3$\\
Equations & 12 & 8 & 12 or 16\\
Unknowns & 12 monomials & 8 products & 12 monomials\\
\midrule
\multirow{2}{=}[-2pt]{Axes that intersect or are parallel} & \multicolumn{3}{c}{Effect on the rank of the respective matrices}\\
\cmidrule{2-4}
 & $\Sigma(q_3)$ & $A(q_4)$ & $\Gamma(q_4)$\\
\midrule
Eliminated axes 1, 2 (in other orders 6, 1, also through the target) & Rank at most~10 for every~$q_3$ & No effect & No effect\\
\addlinespace[3pt]
Axes 4, 5, 6 concurrent or all parallel (e.g., a spherical wrist) & Rank at most~8 for every~$q_3$ & No effect & No effect\\
\addlinespace[3pt]
Adjacent retained axes 3,~4 or 4,~5 & No effect & No effect. Rank at most~6 if $q_3$ or $q_5$ were fixed (Lemma~\ref{prop:six}) & No effect\\
\addlinespace[3pt]
Retained axes 3, 4, 5 concurrent or parallel & No effect & Rank at most~6 (Lemma~\ref{prop:six}). Other retained joints are used (Section~\ref{sec:fallback}) & No effect\\
\bottomrule
\end{tabular*}
\end{table*}
For the merged formulation, the arguments of the following two subsections show that the two causes of this
failure do not act on it. That the
rank of $A(q_4)$ is~8 then follows for almost all manipulators with either relation. For a general value of $q_4$, the number of
independent equations is a difference of ranks of matrices whose entries are polynomials in the link parameters,
in the entries of the target, and in $\cos q_4$ and $\sin q_4$. The rank of such a matrix takes its largest value
except on a set of measure zero. The number of independent equations is therefore the same for almost all
manipulators with the relation, and the random manipulators of Section~\ref{sec:exp-checks} show that it is~8.
The remaining manipulators and targets are covered by the rank test of the solver.
For particular arms, the outcome of this test can differ from the entries of Table~\ref{tab:special}
(Section~\ref{sec:fallback}).

\subsection{Eliminated axes}\label{sec:elim}
Suppose that the axes of joints~1 and~2 intersect at a point $\bv a$
(Figure~\ref{fig:geometry}(a1)). The classical method eliminates $q_1$ and $q_2$ by the matrix $N$
of~\eqref{eq:sixA}. This algebraic elimination applies to every geometry, but it does not show how the
intersection affects the six equations. We therefore eliminate $q_1$ and $q_2$ a second time, now
geometrically from the point $\bv a$. This gives five equations. We then show that they can be taken as five
of the six equations~\eqref{eq:sixA} and that they have four common solutions for every value of $q_3$. The
rank of the classical matrix follows from these two facts.

The point $\bv a$ lies on both axes, so that rotations of joints~1 and~2 do not move it. We therefore form
the 14 quantities~\eqref{eq:rho} with the vector $\bv r=\bv p-\bv a$ in place of the point $\bv p$ of the
axis of joint~6. The left column of the following list holds these quantities. The right column expresses
them by the quantities~\eqref{eq:rho} formed with $\bv p$.
\begin{equation}
\begin{aligned}
\bv u&=\bv u\\
\bv r&=\bv p-\bv a\\
\bv r\!\cdot\!\bv r&=\bv p\!\cdot\!\bv p-2\bv a\!\cdot\!\bv p+\bv a\!\cdot\!\bv a\\
\bv r\!\cdot\!\bv u&=\bv p\!\cdot\!\bv u-\bv a\!\cdot\!\bv u\\
\bv r\times\bv u&=\bv p\times\bv u-\bv a\times\bv u\\
(\bv r\!\cdot\!\bv r)\bv u-2(\bv r\!\cdot\!\bv u)\bv r&=(\bv p\!\cdot\!\bv p)\bv u-2(\bv p\!\cdot\!\bv u)\bv p\\
&\quad{}+2\bv a\times(\bv p\times\bv u)+2(\bv p\!\cdot\!\bv u)\bv a\\
&\quad{}+(\bv a\!\cdot\!\bv a)\bv u-2(\bv a\!\cdot\!\bv u)\bv a
\end{aligned}\label{eq:shift}
\end{equation}
The two scalar quantities $\bv r\!\cdot\!\bv r$ and $\bv r\!\cdot\!\bv u$ do not depend on $q_1$ and $q_2$,
because a rotation does not change a scalar product. The target gives their values $\gamma_1$ and $\gamma_2$
and thus the following two scalar equations
\begin{equation}
\bv r\!\cdot\!\bv r=\gamma_1,\qquad \bv r\!\cdot\!\bv u=\gamma_2.\label{eq:two}
\end{equation}
Three further equations follow from the last quantity of~\eqref{eq:shift}. By~\eqref{eq:two}, it is equal to
$\gamma_1\bv u-2\gamma_2\bv r$, a combination of the first two quantities $\bv u$ and $\bv r$. Hence
\begin{equation}
(\bv r\!\cdot\!\bv r-\gamma_1)\,\bv u-2\,(\bv r\!\cdot\!\bv u-\gamma_2)\,\bv r=\bv 0.\label{eq:three}
\end{equation}
The three further equations are the three components of~\eqref{eq:three}. Equation~\eqref{eq:three} is
$\bv u$ times the first equation of~\eqref{eq:two} minus $2\bv r$ times the second. Its three components
therefore hold wherever the two equations~\eqref{eq:two} hold.

We now show that these five equations are combinations of the six equations~\eqref{eq:sixA}. In~\eqref{eq:two} and~\eqref{eq:three}, we replace the quantities
formed with $\bv r$ by the right column of~\eqref{eq:shift}. The five equations are then linear in the 14
quantities~\eqref{eq:rho}. On the left-hand side of~\eqref{eq:A}, these quantities are
the entries of $P\bv m$ by~\eqref{eq:lA}. The five equations can therefore be written as
\begin{equation}
\begin{gathered}
\Omega\,P\bv m=\bv\kappa,\qquad
\bv\kappa=\bigl(\gamma_1-\bv a\!\cdot\!\bv a,\ \ \gamma_2,\ \ 2\gamma_2\bv a^\top\bigr)^\top,\\[3pt]
\setlength{\arraycolsep}{3.0pt}\Omega=\begin{bmatrix}
\bv 0^\top & -2\bv a^\top & 1 & 0 & \bv 0^\top & \bv 0^\top\\
-\bv a^\top & \bv 0^\top & 0 & 1 & \bv 0^\top & \bv 0^\top\\
(\bv a\!\cdot\!\bv a-\gamma_1)I_3-2\bv a\bv a^\top & 2\gamma_2I_3 & \bv 0 & 2\bv a & 2[\bv a]_\times & I_3
\end{bmatrix}.
\end{gathered}\label{eq:omega}
\end{equation}
The matrix $\Omega\in\mathbb R^{5\times14}$ and the vector $\bv\kappa$ are constants, because the point
$\bv a$ and the numbers $\gamma_1$ and $\gamma_2$ are constants. Here, $I_3$ is the $3\times3$ identity
matrix, and $[\bv a]_\times$ is the matrix of the cross product with $\bv a$. The six blocks of columns of
$\Omega$ follow the order of the quantities in~\eqref{eq:rho}.

On the right-hand side of~\eqref{eq:A}, the same 14 quantities are $Q\,\bv m_8(q_1,q_2)+\bv d$
by~\eqref{eq:lA}. On this side, the two equations~\eqref{eq:two} hold for all values of $q_1$ and $q_2$,
not only at a solution. The five equations~\eqref{eq:omega} then read
\begin{equation}
\Omega\,\bigl(Q\,\bv m_8(q_1,q_2)+\bv d\bigr)=\bv\kappa\quad\text{for all }q_1,q_2.\label{eq:omegarhs}
\end{equation}
The vector $\bv\kappa$ is constant, whereas the eight entries of $\bv m_8(q_1,q_2)$ are linearly independent
functions, none of which is constant. Equation~\eqref{eq:omegarhs} therefore requires
\begin{equation}
\Omega\,Q=0,\qquad \Omega\,\bv d=\bv\kappa.\label{eq:omegaQ}
\end{equation}
The rows of $\Omega$ are thus combinations of the rows of $N$, and the first equation of~\eqref{eq:omega} is
$\Omega(P\bv m-\bv d)=\bv 0$. The five equations are therefore combinations of the six
equations~\eqref{eq:sixA}. In general, they are linearly independent. The rows of $N$ can then be chosen so
that the six equations~\eqref{eq:sixA} are these five equations and one further equation.

\begin{figure}[t]
\centering
\includegraphics[width=\columnwidth]{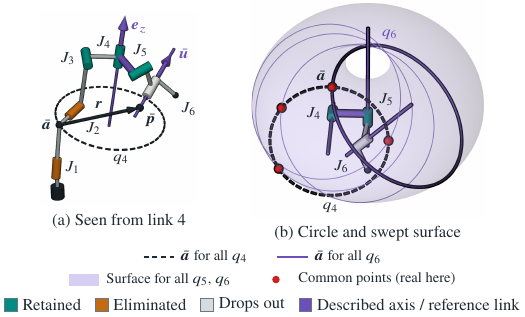}
\caption{Common solutions of the two equations~\eqref{eq:two} for a fixed $q_3$, shown for a general 6R chain
whose axes of joints 1 and 2 intersect. (a)~Relative to link~4, the point $\bar{\bv a}$ moves on a circle
about the axis of joint~4 as $q_4$ varies. The axis of joint~6, with the point $\bar{\bv p}$ and the direction
$\bar{\bv u}$, depends on $q_5$ only. The violet parts are link~4, the $z$ axis of its frame, and the axis of
joint~6. (b)~The same from another side, drawn with joints 4, 5, and 6 only. The two equations place
$\bar{\bv a}$ on a circle about the axis of joint~6, which is drawn in violet. Joint~5 turns this circle about
its axis, so that it sweeps a surface. The dashed circle of~(a) meets this surface at four points, which are the
four common solutions. The thin circles show the positions of the violet circle at the other three of these points.}
\label{fig:fourpoints}
\end{figure}

We now count the common solutions of the two equations~\eqref{eq:two} for a fixed $q_3$. A bar marks
coordinates in a frame attached to link~4 whose $z$ axis, with the unit vector $\bv e_z$, is the axis of
joint~4 (Figure~\ref{fig:fourpoints}(a)). In this frame, the point $\bar{\bv p}$ and the direction
$\bar{\bv u}$ of the axis of joint~6 depend on $q_5$ only. The point $\bar{\bv a}$ depends on $q_4$ only and
moves on a circle about the $z$ axis, so that
$\beta_0=\bar{\bv a}\!\cdot\!\bar{\bv a}$ and $\beta_1=\bv e_z\!\cdot\!\bar{\bv a}$ are constants.
Geometrically, the two equations place $\bar{\bv a}$ on a circle about the axis of joint~6. As $q_5$ varies,
this circle turns about the axis of joint~5 and sweeps a surface, and the common solutions are the points at
which the circle of $\bar{\bv a}$ meets this surface (Figure~\ref{fig:fourpoints}(b)). This is the situation of
Figure~\ref{fig:loopsides}(b) with other joints. The number of these points follows from the equations. With
$\bv r=\bar{\bv p}-\bar{\bv a}$, the two equations~\eqref{eq:two} and the constant $\beta_1$ give the
following three linear equations for $\bar{\bv a}$.
\begin{equation}
\begin{gathered}
\bar{\bv p}\!\cdot\!\bar{\bv a}=\tfrac12\bigl(\bar{\bv p}\!\cdot\!\bar{\bv p}+\beta_0-\gamma_1\bigr),\\
\bar{\bv u}\!\cdot\!\bar{\bv a}=\bar{\bv p}\!\cdot\!\bar{\bv u}-\gamma_2,\qquad
\bv e_z\!\cdot\!\bar{\bv a}=\beta_1
\end{gathered}\label{eq:threelin}
\end{equation}
Solving them for $\bar{\bv a}$ gives
\begin{equation}
\begin{gathered}
\bigl(\bv e_z\!\cdot\!(\bar{\bv p}\times\bar{\bv u})\bigr)\,\bar{\bv a}
=\tfrac12\bigl[(\bar{\bv p}\!\cdot\!\bar{\bv p})\bar{\bv u}-2(\bar{\bv p}\!\cdot\!\bar{\bv u})\bar{\bv p}\bigr]\times\bv e_z\\
{}+\tfrac12(\beta_0-\gamma_1)\,\bar{\bv u}\times\bv e_z+\gamma_2\,\bar{\bv p}\times\bv e_z
+\beta_1\,\bar{\bv p}\times\bar{\bv u}.
\end{gathered}\label{eq:cramer}
\end{equation}
For each value of $q_5$, this is one point in the plane of the circle. As $q_5$ varies, the point describes a
curve, and the common solutions are the points at which this curve meets the circle. By property~(i) of Section~\ref{sec:rr}, the factor of $\bar{\bv a}$ and the right-hand side
of~\eqref{eq:cramer} are of degree one in $\cos q_5$ and $\sin q_5$. With
$\bar{\bv a}\!\cdot\!\bar{\bv a}=\beta_0$, the squared length of~\eqref{eq:cramer} is therefore an equation of
degree two in $\cos q_5$ and $\sin q_5$. It is of degree four in $t_5=\tan(q_5/2)$ and has four roots. Each
root determines $\bar{\bv a}$ and thereby $q_4$. The two equations~\eqref{eq:two} thus have four common
solutions $(q_4,q_5)$ in general when complex solutions are included. The same holds for the free angles $q_3$
and $q_5$ when $q_4$ is fixed instead of $q_3$.

In the classical method (Section~\ref{sec:classical}), $q_3$ is fixed, and the two equations~\eqref{eq:two}
contain the two free angles $q_4$ and $q_5$. As shown above, they have four common solutions in general.
The five equations~\eqref{eq:two} and~\eqref{eq:three} hold at each of these four solutions, and so do their products with $z_4$.
The six equations~\eqref{eq:sixA} are these five equations and one further equation. The five equations and
their products with $z_4$ are therefore ten of the twelve equations of the classical method. Let $\bv v_1,\dots,\bv v_4$ denote the vector $\bv v$ of~\eqref{eq:classical} at the four
solutions. The corresponding ten rows of the classical matrix form a matrix
$\Sigma_{10}(q_3)\in\mathbb C^{10\times12}$ with
\begin{equation}
\Sigma_{10}(q_3)\,\bigl[\,\bv v_1\ \ \bv v_2\ \ \bv v_3\ \ \bv v_4\,\bigr]=0.\label{eq:ten}
\end{equation}
The four vectors are linearly independent in general. The rank of $\Sigma_{10}(q_3)$ is therefore at most
$12-4=8$. The classical matrix has two further rows, which stem from the sixth equation and from its product
with $z_4$. Its rank is therefore at most $8+2=10$ for every value of $q_3$. The classical matrix is thus identically rank
deficient, and the classical method fails for this geometry.
For parallel axes of joints~1 and~2 with the common direction $\bv u_2$, the two equations are
$\bv u_2\!\cdot\!\bv u=\gamma_1$ and $\bv u_2\!\cdot\!\bv p=\gamma_2$, and the same argument applies to them.

\emph{Relation created by the target.} The same failure occurs in a robot without any intersecting or parallel
axes. In the closed loop, the target is the link between joint~6 and joint~1, so that the axes of these two joints
are adjacent as well. The target decides whether they intersect or are parallel
(Figure~\ref{fig:geometry}(a3)). An order of elimination that eliminates $q_6$ and $q_1$ is obtained by starting
the chain at another joint (Section~\ref{sec:fallback}). In this chain, joints 6 and~1 take the places of
joints 1 and~2, and their common point takes the place of $\bv a$. The argument above then applies without
change. The classical matrix of such an order is therefore identically rank deficient for every target that makes
the axis of joint~6 intersect the axis of joint~1 or be parallel to this axis.

\emph{Merged formulation.} The same intersection does not affect the merged formulation
(Section~\ref{sec:linsys}). There, $q_4$ is fixed, and the merged system~\eqref{eq:lin} is
formed from the equations~\eqref{eq:sixA} and~\eqref{eq:sixB} without any multiplication. It therefore
contains the five equations~\eqref{eq:two} and~\eqref{eq:three} but not their products with $z_4$. Each of
the five equations is linear in nine quantities, namely the eight entries of the unknown vector
$\bv x$ of~\eqref{eq:x} and the constant~$1$. We collect these nine quantities in the vector
$\bv y=(\bv x^\top,\,1)^\top\in\mathbb R^9$. The five equations then read $\Psi(q_4)\,\bv y=\bv 0$, where
$\Psi(q_4)\in\mathbb R^{5\times9}$ holds their coefficients. Let $\bv y_1,\dots,\bv y_4$ denote the vector
$\bv y$ at the four common solutions $(q_3,q_5)$ of~\eqref{eq:two}. The five equations hold at each of these four solutions, so that
\begin{equation}
\Psi(q_4)\,\bigl[\,\bv y_1\ \ \bv y_2\ \ \bv y_3\ \ \bv y_4\,\bigr]=0.\label{eq:five}
\end{equation}
The four vectors are linearly independent in general. The rank of $\Psi(q_4)$ is therefore at most $9-4=5$,
which is no restriction for a matrix with five rows.
By contrast, the multiplication of the classical method adds five rows but only three monomials. Its ten
rows are subject to the bound $12-4=8$. The same holds for the relation created by the target. The merged system
contains the equations of the second arrangement, which eliminates $q_6$ and $q_1$. If the axes of these two
joints intersect or are parallel, five of these equations again have four common solutions, and the bound
$9-4=5$ is again no restriction for them.

\subsection{Axes of joints 4, 5, and 6}\label{sec:wrist}
Suppose that the axes of joints~4, 5, and~6 intersect at a point $\bv c$
(Figure~\ref{fig:geometry}(a2)).
This point is fixed on link~3, and the axis of joint~6 passes through it for all values of $q_4$ and $q_5$. On the left-hand side of~\eqref{eq:A}, the point of this axis can therefore be written as $\bv p=\bv c+\lambda\bv u$, where $\lambda$ is
a constant and $\bv c$ depends on $q_3$ only. The left column of the following list holds the
quantities~\eqref{eq:rho}, and the right column holds what they become.
\begin{equation}
\begin{aligned}
\bv u&=\bv u\\
\bv p&=\bv c+\lambda\bv u\\
\bv p\!\cdot\!\bv p&=\bv c\!\cdot\!\bv c+2\lambda\,\bv c\!\cdot\!\bv u+\lambda^2\\
\bv p\!\cdot\!\bv u&=\bv c\!\cdot\!\bv u+\lambda\\
\bv p\times\bv u&=\bv c\times\bv u\\
(\bv p\!\cdot\!\bv p)\bv u-2(\bv p\!\cdot\!\bv u)\bv p&=(\bv c\!\cdot\!\bv c-\lambda^2)\bv u\\
&\quad{}-2(\bv c\!\cdot\!\bv u)\bv c-2\lambda\bv c
\end{aligned}\label{eq:wrist}
\end{equation}
Every entry of the right column is the sum of a constant and a linear combination of the three components of
$\bv u$. The constant and the coefficients depend on $q_3$ only. For a given value of $q_3$, each of the six
equations~\eqref{eq:sixA} is therefore a linear combination of only four functions of $q_4$ and $q_5$. These
are the constant~$1$ and the three components of $\bv u$. At most four of the six equations are therefore
independent as linear equations in the products of the sines and cosines of $q_4$ and $q_5$. The twelve rows of the classical matrix,
which consist of these six equations and of their multiples, consequently have rank at most eight for every
value of $q_3$. The classical matrix is thus identically rank deficient, and the classical method fails for
this geometry.

Suppose now that the axes of joints~4, 5, and~6 are parallel. Their common direction $\bv u$ is fixed on
link~3. Joints~4 and~5 rotate about axes with this direction, so that the point $\bv p$ of the axis of joint~6
moves in a plane perpendicular to $\bv u$. Let $\bv e_1$ and $\bv e_2$ denote two orthogonal unit vectors of
this plane with $\bv e_1\times\bv e_2=\bv u$. The point can then be written as
$\bv p=\xi\bv e_1+\eta\bv e_2+\zeta\bv u$, where $\xi$ and $\eta$ are its coordinates in the plane and $\zeta$
is a constant. The left column of the following list holds the quantities~\eqref{eq:rho}. The right column
holds what they become with this substitution.
\begin{equation}
\begin{aligned}
\bv u&=\bv u\\
\bv p&=\xi\bv e_1+\eta\bv e_2+\zeta\bv u\\
\bv p\!\cdot\!\bv p&=\xi^2+\eta^2+\zeta^2\\
\bv p\!\cdot\!\bv u&=\zeta\\
\bv p\times\bv u&=\eta\bv e_1-\xi\bv e_2\\
(\bv p\!\cdot\!\bv p)\bv u-2(\bv p\!\cdot\!\bv u)\bv p&=(\xi^2+\eta^2-\zeta^2)\bv u\\
&\quad{}-2\zeta\xi\bv e_1-2\zeta\eta\bv e_2
\end{aligned}\label{eq:planar}
\end{equation}
For a given value of $q_3$, the three vectors of the right column are constants. The coordinates $\xi$ and
$\eta$ depend on $q_4$ and $q_5$. Every entry of the right column is therefore the sum of a constant and a
linear combination of three functions of $q_4$ and $q_5$. These are $\xi$, $\eta$, and $\xi^2+\eta^2$. As for
intersecting axes, each of the six equations~\eqref{eq:sixA} is thus a linear combination of only four
functions, and at most four of them are independent. The classical matrix again has rank at most eight for
every value of $q_3$. It is identically rank deficient, and the method fails.

\emph{Merged formulation.} The two arguments above do not apply to the merged formulation. Its free angles
are $q_3$ and $q_5$. The point $\bv c$ of the first argument and the direction $\bv u$ of the second are fixed on
link~3, so that they vary with $q_3$, which is now one of the free angles. The reduction to four functions
therefore does not take place.

\section{Experiments}\label{sec:exp}
\begin{figure*}[t]
\centering
\includegraphics[width=\textwidth]{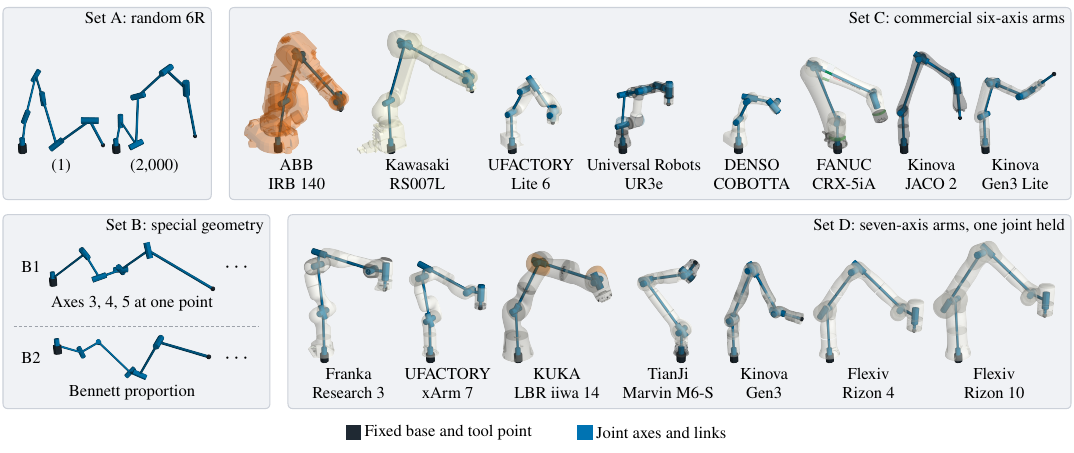}
\caption{Manipulators of the experiments. Set A consists of random manipulators without special geometry.
Set B has special geometry by construction. In its
part B1, each of the five pairs of adjacent axes is skew, intersecting, or parallel. Its part B2 consists of
random manipulators with special parameter values. Two manipulators of set A and one of each part of set B are shown. Set C consists of eight commercial six-axis arms. Set D consists of seven seven-axis arms
with one joint held. Every manipulator is drawn as a skeleton of joint axes and links, and the arms of sets C and D
are drawn to a common scale with their meshes. The same program solves all of them without any robot-specific setting.}
\label{fig:robots}
\end{figure*}
This section evaluates the proposed solver experimentally on the manipulators of
Figure~\ref{fig:robots}. The experiments answer the following questions.
\begin{enumerate}
\item Is the trigonometric polynomial method exact, what does it cost, and do the polynomial form and the
  eigenvalue form give the same angles (Section~\ref{sec:exp-trigpoly})?
\item Are the statements of Sections~\ref{sec:eight}--\ref{sec:fallback} confirmed numerically
  (Section~\ref{sec:exp-checks})?
\item Do the compared methods find all solutions for general manipulators (Section~\ref{sec:exp-random})?
\item Does the proposed solver find all solutions for manipulators and targets with special geometry, where
  the classical elimination degenerates, and which ingredients of the formulation are responsible for the difference
  (Section~\ref{sec:exp-special})?
\item Does it find all solutions for commercial arms and for seven-axis arms with one joint held
  (Section~\ref{sec:exp-arms})?
\item How much time does a query require (Section~\ref{sec:exp-time})?
\item How do three public solvers perform on the same targets (Section~\ref{sec:exp-compare})?
\end{enumerate}
All experiments share the following setup.

\emph{Implementation.} The proposed solver is implemented in C++, in Python, and in JavaScript, and the three
implementations are part of the released code. Figure~\ref{fig:solverflow} shows its steps. The C++ implementation
uses only the standard library, including its own routines for linear algebra, and is compiled with
g++~15.2 (\texttt{-O3 -march=native}). The Python implementation uses NumPy. The implementations compute the angles of
Sections~\ref{sec:linsys} and~\ref{sec:exception}. As explained in Section~\ref{sec:algorithm}, they obtain them as
eigenvalues instead of roots of trigonometric polynomials, which is the numerically stable form of the same
computation. For the merged system, this is the
$16\times16$ problem of Section~\ref{sec:fallback}. For the fallback, the eigenvalue problem is of size~24. The C++ and the Python implementation find the same
number of solutions for every target of sets A to D, so that the reported numbers of solutions hold for both.
All times are measured per IK query that returns all solutions, on a single core of an
Intel Core Ultra~9 285K processor. They exclude the computation of the coefficients that do not depend on the target, which is carried out once
for each robot. The time of this computation is reported separately (Section~\ref{sec:exp-time}).

\emph{Compared methods.} The proposed solver is compared with the classical elimination in two variants. Both
variants compute the coefficients in the same way from values at equally spaced angles, that is, by the
trigonometric polynomial method of Section~\ref{sec:dft}. They also use the same refinement and the same
verification of the pose as the proposed solver. The classical variants thus already have the benefit of the
first contribution of this paper, and the comparison measures the effect of the merged formulation alone. Both variants are implemented in Python with NumPy, and they are compared with the Python implementation of
the proposed solver, both in the solutions found and in the computation time (Section~\ref{sec:exp-time}). The variant \emph{Classical, fixed order} is the classical method of Section~\ref{sec:classical}, which uses only
the six equations~\eqref{eq:sixA} of the first arrangement \citep{raghavan1993,manocha1994}. The variant \emph{Classical, order selected} additionally selects the order
of elimination once per robot. It tests the rank of the classical matrix on random targets for the twelve
equivalent orders, which result from six starting joints and two directions. This variant represents the remedy
adopted by existing implementations in its most thorough form. Five ablations each modify one ingredient of the
solver (Section~\ref{sec:exp-special}). Section~\ref{sec:exp-compare} reports the results of three public solvers on the targets of sets A and B.

\emph{Reference solutions.} The reference solutions are computed by a numerical solver that is independent of
all compared methods. It is a Gauss--Newton iteration on the twelve pose residuals that is started from 6{,}000
random joint vectors per target. A run is regarded as converged when the largest residual is below $10^{-9}$,
and solutions that are closer than $10^{-5}$ to each other are merged. A target is counted as nondegenerate
(Section~\ref{sec:completeness}) if the reference finds between 1 and 40 solutions and the Jacobian is nonsingular
at each of them. The Jacobian is
regarded as nonsingular if its smallest singular value is at least $10^{-5}$. Since the completeness claim concerns
nondegenerate targets, the solution counts reported below refer to them. The degenerate targets are examined
separately in Section~\ref{sec:exp-special}.

\emph{Test sets.} Four test sets are used (Figure~\ref{fig:robots}). They proceed from general geometry to
special geometry and then to real arms. \emph{Set A} consists of \ND\ random manipulators without special
geometry, whose link lengths and offsets are uniformly distributed in $[-0.6,0.6]$\,m and whose twist angles
are uniformly distributed in $[-\pi,\pi)$. \emph{Set B} consists of manipulators with special geometry and
has two parts. \emph{Set B1} covers special geometry systematically. Each of the five
pairs of adjacent axes is skew, intersecting, or parallel. This gives $3^5=243$ structures. Each structure is
generated in three variants, which results in 729 manipulators. The first variant has random offsets, the second
lets consecutive intersecting pairs share a common point, and the third sets all remaining twist angles to
$90^\circ$. Each manipulator is combined
with up to five kinds of targets, two of each kind. One kind consists of general targets. The other four kinds create a relation between
the tool axis and the first joints. In the first, the axis of joint~6 intersects the axis of joint~1. In the
second, it is parallel to this axis. In the third, it passes through the common point of the axes of joints 1
and 2. In the fourth, its common point with the axis of joint~5 lies on the axis of joint~1. The third kind
requires that the axes of joints 1 and~2 intersect, and the fourth that the axes of joints 5 and~6 intersect.
Each of these two kinds therefore applies to one third of the manipulators, which gives \NCandA\ combinations of a
manipulator and a target in total.
\emph{Set B2} consists of \NCandB\ manipulators whose link parameters are
drawn at random from distributions that contain special values. These values are zero link lengths and offsets,
twist angles of $0^\circ$ and $90^\circ$, and equal link lengths. Consecutive links that satisfy the relation of the
Bennett linkage (Section~\ref{sec:exception}) and concurrent or parallel triples of axes are included as well. Each manipulator is paired with one target of the kinds listed above.
\emph{Set C}
consists of eight commercial six-axis arms. Some of
them have neither a spherical wrist nor three parallel axes. Examples are the FANUC CRX-5iA, the
Kinova JACO~2, and the Kinova Gen3 Lite. \emph{Set D} consists of seven seven-axis arms with each joint held in
turn, which gives seven 6R manipulators per arm (Figure~\ref{fig:fr3held}). Three of them have a shoulder that is not spherical. They are the
Kinova Gen3, the Flexiv Rizon~4, and the Flexiv Rizon~10. Arms of both kinds are named in
ssik \citep{srinivasa2026} as examples of the classes that it solves without a closed form. In all
sets, the targets are obtained by forward kinematics from random joint vectors. In set B, they
are chosen so that the requested relation holds.

\subsection{Trigonometric polynomial method}\label{sec:exp-trigpoly}
All methods compared in this section obtain their coefficients by the trigonometric polynomial method of
Section~\ref{sec:dft}. The comparisons of the following subsections therefore do not measure this method. This
subsection examines the method itself in four respects.

\emph{Exactness.} The method states that the explicit form obtained from values is exact. We tested this
statement on the first \TpRobots\ manipulators of set A. For each of them, five functions were obtained from their
values at equally spaced angles and compared with the implicit form at \TpAngles\ random angles, none of which is
among the angles of the values. The first three functions are the 14 quantities of the left-hand side
of~\eqref{eq:A} from 27 values, those of its right-hand side from nine values, and the six
equations~\eqref{eq:sixA}. For them, the largest deviation is $\TpDevCoef$ times the largest value of the
function. The other two functions are the determinant~\eqref{eq:detfourier} of the classical matrix from 25
values and the six relations~\eqref{eq:sixpoly} from 33 values. Their largest deviations are $\TpDevDet$ and
$\TpDevRel$. All deviations are at the level of rounding errors. The larger ones belong to the functions that are
determinants or are formed from determinants.

\emph{Cost.} The values are products of link transforms. The sides of~\eqref{eq:A} and~\eqref{eq:B} that do
not contain the target require 27 such products each and are computed once for each robot. The sides that contain
the target require 18 products for each query (Section~\ref{sec:algorithm}). In the C++ implementation, all
equations of a query are obtained from these values in \BrkCoef\,$\mu$s. This is \BrkCoefPct\% of the
\BrkTotal\,$\mu$s of a query in the time breakdown of Section~\ref{sec:exp-time}. The eigenvalue problem with the
rank test takes \BrkEig\,$\mu$s. The computation of the coefficients is therefore not the dominant cost of a query.

\emph{Generality.} No expression was derived for any manipulator of this paper. One program computed the
equations of the \ND\ manipulators of set A, of the 729 and \NCandB\ manipulators of sets B1 and B2, of the
\NSixArms\ arms of set C, and of the \NCombos\ combinations of an arm and a held joint of set D. In set D, the
angle of the held joint differs from target to target, so that every target belongs to another 6R manipulator.

\begin{table}[t]
\centering
\caption{Angles from the roots of a trigonometric polynomial and from an eigenvalue problem}
\label{tab:routes}
\footnotesize
\begin{tabular*}{\columnwidth}{@{\extracolsep{\fill}}lrrrr@{}}
\toprule
 & \multicolumn{3}{c}{Angles with an error below} & Time, C++\\
\cmidrule{2-4}
Angle and form & $10^{-8}$ & $10^{-6}$ & $10^{-2}$ & ($\mu$s)\\
\midrule
$q_4$, polynomial of degree 16 & 3{,}072 & 3{,}325 & 3{,}501 & 114\\
$q_4$, eigenvalues of size 16 & 3{,}590 & 3{,}592 & 3{,}592 & 15.3\\
\addlinespace[2pt]
$q_3$, polynomial of degree 12 & 3{,}549 & 3{,}581 & 3{,}590 & ---\\
$q_3$, eigenvalues of size 24 & 3{,}592 & 3{,}592 & 3{,}592 & ---\\
\bottomrule
\end{tabular*}\\[2pt]
\parbox{\columnwidth}{\footnotesize The 1{,}000 manipulators have 3{,}592 solutions. The error is the distance in radians between the angle of a solution and the nearest computed angle, before the refinement. The time is that of a C++ implementation of the form per query, without the equations, measured in a separate benchmark program that contains both forms. The two forms of $q_3$ belong to the classical method, which exists in Python only.}
\end{table}

\emph{Polynomial roots and eigenvalues.} Sections~\ref{sec:q3} and~\ref{sec:linsys} obtain the angles $q_3$ and
$q_4$ as roots of trigonometric polynomials of degree 12 and 16, and Section~\ref{sec:algorithm} states that the
implementation computes the same angles as eigenvalues. Table~\ref{tab:routes} compares the two forms on the
first \TpRouteRobots\ manipulators of set A, which have \TpRouteSol\ solutions. Each computed angle is compared
with the angle of the solution before any refinement. Both forms use the same equations, which are obtained from
values. As can be seen, the roots of the polynomials are accurate for most solutions. With the polynomial of
degree 16, \TpQfPPct\% of the angles $q_4$ have an error below $10^{-8}$\,rad. However, \TpQfPLost\ of the
\TpRouteSol\ angles (\TpQfPLostPct\%) have an error above $10^{-2}$\,rad, so that the corresponding solutions
would be lost. The polynomial of degree 12 for $q_3$ is less affected and loses \TpQtPLost\ angles. The
loss is caused by the computation of roots from the coefficients of a polynomial of this degree. The coefficients
themselves are exact up to rounding errors, as shown above. The
eigenvalue problems give every angle with an error below $10^{-6}$\,rad. The largest error of $q_4$ is
$\TpQfEMax$\,rad. For $q_4$, both forms were also implemented in C++. The C++ implementation of the
polynomial form shows the same loss of accuracy. It retains joints 3, 4, and 5 and was run on the
\TpCppRobots\ of these manipulators for which the solver uses these joints. Of their \TpCppSol\ angles,
\TpCppLost\ have an error above $10^{-2}$\,rad. The eigenvalue form is also faster. In C++, it takes
\TpCppEig\,$\mu$s per query for $q_4$, and the polynomial form takes \TpCppPoly\,$\mu$s. For $q_3$, the
Python implementation of the polynomial form takes \TpQtRatio\ times as long as that of the eigenvalue form.
These results confirm that the two forms give the same angles and
that the eigenvalue form is the one to be used for computation.

\subsection{Numerical verification of the statements}\label{sec:exp-checks}
This subsection verifies the statements of Sections~\ref{sec:eight} to~\ref{sec:fallback} numerically on random manipulators.

\emph{Eight equations (Proposition~\ref{prop:eight}).} For the first \ChkN\ manipulators of set A, the six
equations of each arrangement are independent, and the twelve equations together have rank 8 as functions of
$q_3,q_4,q_5$ in every case. The rank is unambiguous. Among the singular values of the $12\times27$ coefficient
matrix, the eighth is at least $\ChkGapLo$ times the largest one, whereas the ninth is at most $\ChkGapHi$ times
the largest one. The two arrangements thus share exactly four equations, as stated in the proposition.
Furthermore, when any one of the three retained angles is fixed at a random value, the eight equations
form a linear system of rank 8 in the products of the two free angles. With the middle angle as the fixed
angle, this system is the merged system.

\emph{Sixteen eigenvalues (Appendix~\ref{sec:sixteen}).} For \ChkEigRobots\ of these manipulators, we computed all
16 real and complex eigenvalues of the $16\times16$ problem. At the angle $q_4$ of each eigenvalue, we evaluated
the matrix of the equations from which this problem is formed, which is the matrix $M(q_4)$ of
Appendix~\ref{app:eig}. For each of the \ChkEig\ eigenvalues, the smallest singular value of this matrix is at
most $\ChkEigTol$ times the largest one, so that the equations have a common solution. This result confirms that
every eigenvalue is a solution of the IK problem over the complex numbers and that the reduction to a
$16\times16$ matrix introduces no root that is not a solution. For general geometry, it thus supports the
statement of Section~\ref{sec:linsys} that only the angles of solutions satisfy the six relations. On all \ChkN\
manipulators, the number of real eigenvalues equals the number of IK solutions, \ChkRealSol\ in total. The
condition number that the rank test examines has a median of $\ChkCondMed$ and a maximum of $\ChkCondMax$.

\begin{table}[t]
\centering
\caption{Rank of the eight merged equations with each retained angle fixed in turn}
\label{tab:ranks}
\footnotesize
\begin{tabular*}{\columnwidth}{@{\extracolsep{\fill}}lccc@{}}
\toprule
Special pairs among the retained axes & $q_3$ fixed & $q_4$ fixed & $q_5$ fixed\\
\midrule
None & 8 & 8 & 8\\
Axes 3, 4 intersect & 8 & 8 & 6\\
Axes 3, 4 parallel & 8 & 8 & 6\\
Axes 4, 5 intersect & 6 & 8 & 8\\
Axes 4, 5 parallel & 6 & 8 & 8\\
Axes 3, 4 and axes 4, 5 intersect & 6 & 8 & 6\\
Axes 3, 4 parallel, axes 4, 5 intersect & 6 & 8 & 6\\
\bottomrule
\end{tabular*}\\[2pt]
\parbox{\columnwidth}{\footnotesize Each row covers 100 manipulators, each with one target and a random value of the fixed angle. The rank is the same for all of them.}
\end{table}

\emph{Six equations (Lemma~\ref{prop:six}).} Table~\ref{tab:ranks} lists the rank of the eight merged
equations for manipulators whose retained axes form special pairs. Each retained angle is fixed in turn, and the
equations are taken as a linear system for the products of the two free angles. As can be seen,
the rank is 6 exactly when the free axes intersect or are parallel. In these cases, each
arrangement alone also has rank 6, which confirms that the two arrangements yield the same six equations. With
the middle angle fixed, the rank is 8 in every case, in agreement with the discussion of the middle angle in Section~\ref{sec:unknown}.

\emph{Eliminated axes (Section~\ref{app:failure}).} We generated 100 manipulators whose axes~1 and~2 intersect and
100 whose axes~1 and~2 are parallel. For every one of them, the five equations of Section~\ref{app:failure} are linearly independent, and the classical
$12\times12$ matrix has rank 10 at a random value of $q_3$. The matrix $A(q_4)$ has rank 8 at a random value of $q_4$.

\subsection{Random general manipulators}\label{sec:exp-random}
The \ND\ targets of set A have \PoolD\ solutions in total, with between 2 and \MaxSolD\ solutions per target
(\HistD). The proposed solver finds all of these solutions. Both variants of the classical elimination and
all ablations of Section~\ref{sec:exp-special} find them as well. The reference solutions computed for
the first \NDRef\ targets (\SDRef\ solutions) are all found, too. Random manipulators therefore do not
distinguish the methods. The differences reported in Sections~\ref{sec:exp-special} and~\ref{sec:exp-arms} are
caused exclusively by special geometry, which a random manipulator practically never has and a real manipulator
almost always has. This suggests that evaluations on random manipulators alone, although common, do
not suffice to assess a general 6R solver.

\subsection{Manipulators with special geometry}\label{sec:exp-special}
\begin{figure}[t]
\centering
\includegraphics[width=\columnwidth]{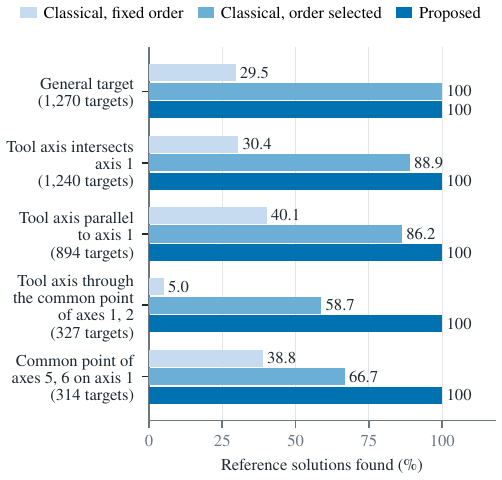}
\caption{Results on set B1 by kind of target. The bars show the percentage of the reference solutions that are found by the
classical elimination, in fixed order and with the order selected per robot, and by the proposed solver.}
\label{fig:special}
\end{figure}

\emph{Composition of the sets.} Set B1 comprises \NCandA\ combinations of a manipulator and a target. For
\NNoConfA\ of these combinations, the generator finds no configuration that satisfies the requested relation.
In addition, \NNonA\ targets are degenerate, \NContA\ of them because they admit a continuum of solutions.
A continuum is the rule for \NStructNone\ of the 243 structures, namely those with four consecutive parallel
axes or with two triples of parallel axes. Special targets add further cases. The remaining \NA\ nondegenerate targets, which
belong to \NManipA\ manipulators of \NStructReg\ structures, have \SA\ reference solutions. Set B2 contains \NB\
nondegenerate targets with \SB\ reference solutions. For each method, Table~\ref{tab:special-results} reports the
number of reference solutions found and the number of targets with at least one missed solution.
Figure~\ref{fig:special} shows the results of set B1 separately for each kind of target.
\begin{table}[t]
\centering
\caption{Solutions found on special geometry}
\label{tab:special-results}
\footnotesize
\setlength{\tabcolsep}{2.5pt}
\begin{tabular*}{\columnwidth}{@{\extracolsep{\fill}}lrrrrr@{}}
\toprule
 & \multicolumn{3}{c}{Set B1} & \multicolumn{2}{c}{Set B2}\\
Method & Found & Missed & $16{\times}16$ & Found & Missed\\
\midrule
Proposed & 19{,}380 & 0 & 4{,}045 & 2{,}937 & 0\\
\midrule
\multicolumn{6}{@{}l}{Ablations (retained joints 3, 4, 5 only):}\\
\quad Without joint selection & 19{,}380 & 0 & 3{,}668 & 2{,}937 & 0\\
\quad $q_3$ fixed instead of $q_4$ & 19{,}379 & 1 & 1{,}996 & 2{,}937 & 0\\
\quad $q_5$ fixed instead of $q_4$ & 19{,}380 & 0 & 1{,}927 & 2{,}937 & 0\\
\quad Fallback only & 19{,}380 & 0 & 0 & 2{,}937 & 0\\
\quad First arrangement only & 8{,}738 & 2{,}188 & 0 & 2{,}296 & 168\\
\midrule
Classical, order selected & 16{,}780 & 462 & --- & 2{,}917 & 5\\
Classical, fixed order & 5{,}947 & 2{,}763 & --- & 1{,}881 & 273\\
\bottomrule
\end{tabular*}\\[2pt]
\parbox{\columnwidth}{\footnotesize Set B1 has 4{,}045 nondegenerate targets with 19{,}380 reference solutions, and set B2 has 740 with 2{,}937. Found is the number of reference solutions found. Missed is the number of targets with a missed reference solution. The column $16{\times}16$ gives the number of targets solved through the $16\times16$ eigenvalue problem (the others through the fallback).}
\end{table}

\emph{Proposed solver.} The proposed solver finds every reference solution of sets B1 and B2.
Every nondegenerate target is solved through the $16\times16$ eigenvalue problem, and none of them is reported
as degenerate. The rank test selects joints 3, 4, and 5 for \KeptAZero\ targets of set B1. It selects joints 2, 3, and 4
for \KeptAFive\ targets. For the remaining \KeptAOther\ targets, it selects the first three or the last three
joints. The pose error of
the returned solutions is below $10^{-12}$ for all except \NResBig\ of the \NAB\ targets of the two sets. The
exceptions have nearly singular solutions. The pose error never exceeds the acceptance threshold of
$10^{-8}$. For three targets, the
solver returns valid solutions that are not contained in the reference (\ExtraA\ solutions in set B1 and \ExtraB\
in set B2). A reference with 60{,}000 random starts finds these solutions as well, which indicates that the
reference itself is not perfectly complete.

\emph{Classical elimination.} With a fixed order, the classical elimination finds only \FoundACla\ of the \SA\
solutions of set B1 (\PctACla\%) and misses at least one solution for \MissACla\ of the \NA\ targets. Solutions
are lost even for general targets (\KindGCla\ of \KindGRef), because most of the structures have special pairs
among the first two axes or the last three axes (Table~\ref{tab:special}). The two relations analyzed in
Section~\ref{sec:special} account for every one of these losses. Of the \KindGInst\ general targets,
\RelWith\ belong to a manipulator with one of the two relations, and the classical elimination loses a solution
for each of them. It loses no solution for the other \RelWithout\ targets. Set B2 shows that these two relations are
not the only cause. Among its \BenGen\ general targets, the classical elimination also loses all solutions of
\BenFail\ targets whose manipulators have neither relation. In each of them, links~4 and~5 satisfy the relation
of the Bennett linkage. The proposed solver finds all solutions of these targets with the retained joints 3, 4,
and~5. Selecting the order of elimination
per robot remedies this deficiency. For general targets, all solutions are then found. However, the selection cannot
compensate for relations that are created by the target. When the tool axis intersects the axis of joint~1 or
is parallel to it, the selected order finds \KindMeetSel\ of \KindMeetRef\ and \KindParSel\ of \KindParRef\
solutions, respectively. When the tool axis passes through the common point of the first two axes, it finds
\KindThruSel\ of \KindThruRef. When the common point of the last two axes lies on the first axis, it finds
\KindWrSel\ of \KindWrRef. The reason is that an order chosen in advance for the robot cannot anticipate a
relation that only the target creates. In total, the selected order finds \FoundASel\ solutions of set B1
(\PctASel\%) and \FoundBSel\ solutions of set B2. It misses solutions for \MissASel\ targets of set B1 and
\MissBSel\ targets of set B2. By contrast, neither the structure nor the target affects the proposed solver
(Figure~\ref{fig:special}).

\emph{Ablations.} The rows in the middle of Table~\ref{tab:special-results} quantify the contribution of each
ingredient of the formulation. All ablations retain joints 3, 4, and 5. (i)~\emph{Two arrangements.}
When only the six equations~\eqref{eq:sixA} of the first arrangement are used, fixing the middle angle does not help, and only
\FoundARouteA\ solutions are found. The additional equations provided by the second arrangement are therefore
essential. (ii)~\emph{Middle angle.} With the middle angle fixed, the rank test passes for
\PathPctAFixed\% of the targets. With the first or the last retained angle fixed instead, it passes for
only \PathPctAFirst\% and \PathPctALast\% of the targets, respectively. This observation is in agreement with
Lemma~\ref{prop:six}, since a large fraction of the structures have adjacent retained axes that intersect
or are parallel. (iii)~\emph{Selection of the retained joints.} Selecting among the six sets of retained joints
raises the fraction of targets that pass the rank test from \PathPctAFixed\% to 100\%.
(iv)~\emph{Fallback only.} The fallback alone finds all solutions of these sets, which explains
why the ablations in which the rank test fails find nearly all solutions. However, it is
more expensive (Section~\ref{sec:exp-time}).

\emph{Targets with a continuum of solutions.} The solver reports a target as degenerate in three cases. In the
first, the rank test fails for every set and the fallback fails its test as well. In the second, one of the angles is not determined at
a root. In the third, the Jacobian is singular at a returned solution. With these criteria, the solver reports as degenerate \ContFlagA\ of the \NContA\ targets of set B1
that admit a continuum of solutions. In set B2, it reports \ContFlagB\ of the \NContB\ such targets. For the remaining
\ContNoneA\ and \ContNoneB\ targets, the rank test or the test of the fallback passes although the solutions are not
isolated, and the solver returns no solution without a report. The report is thus a sufficient but not a necessary indication of
a continuum.

\subsection{Commercial and seven-axis arms}\label{sec:exp-arms}
\begin{table*}[t]
\centering
\caption{Sets C and D: commercial six-axis arms and seven-axis arms with one joint held}
\label{tab:arms}
\footnotesize
\setlength{\tabcolsep}{3pt}
\begin{tabular*}{\textwidth}{@{\extracolsep{\fill}}llrcrrrrcr@{}}
\toprule
 & & Number of & Solutions & Pooled & \multicolumn{3}{c}{Solutions found} & \multicolumn{2}{c}{Time, C++ ($\mu$s)}\\
Arm & Retained joints & targets & per target & solutions & Proposed & Classical, sel. & Classical & Median & 99th pct.\\
\midrule
\multicolumn{10}{@{}l}{\emph{Set C: six-axis arms}}\\
ABB IRB 140 & 345 & 999 & 4--8 & 7{,}240 & 7{,}240 & 7{,}240 & 0 & 28.3 & 71.3\\
Kawasaki RS007L & 234 & 1{,}000 & 8 & 8{,}000 & 8{,}000 & 8{,}000 & 0 & 41.6 & 51.7\\
UFACTORY Lite 6 & 234 & 999 & 8 & 7{,}992 & 7{,}992 & 7{,}992 & 0 & 40.9 & 52.5\\
UR3e & 345 & 1{,}000 & 2--8 & 6{,}714 & 6{,}714 & 6{,}714 & 0 & 27.0 & 36.9\\
DENSO COBOTTA & 345 & 999 & 2--12 & 7{,}456 & 7{,}456 & 7{,}456 & 0 & 30.5 & 45.5\\
FANUC CRX-5iA & 345 & 2{,}999 & 4--16 & 24{,}432 & 24{,}432 & 24{,}431 & 0 & 30.6 & 59.0\\
Kinova JACO 2 & 345 & 1{,}000 & 2--12 & 6{,}770 & 6{,}770 & 6{,}770 & 0 & 31.7 & 49.2\\
Kinova Gen3 Lite & 345 & 999 & 2--14 & 8{,}014 & 8{,}014 & 8{,}014 & 0 & 32.0 & 54.7\\
\midrule
\multicolumn{10}{@{}l}{\emph{Set D: seven-axis arms with one joint held}}\\
Franka Research 3 & 123, 123, 234, 234, 345, 456, 456 & 6{,}971 & 2--12 & 45{,}004 & 45{,}004 & 45{,}004 & 0 & 25.1--36.3 & 76.3\\
UFACTORY xArm 7 & 234, 234, 234, 234, 345, 345, 345 & 6{,}975 & 2--12 & 45{,}364 & 45{,}364 & 45{,}364 & 0 & 27.2--46.6 & 72.9\\
KUKA LBR iiwa 14 & 123, 123, 234, --, 345, 456, 456 & 5{,}990 & 8 & 47{,}920 & 47{,}920 & 47{,}920 & 0 & 31.3--40.0 & 129.0\\
TianJi Marvin M6-S & 123, 123, 234, --, 345, 456, 456 & 5{,}982 & 4--8 & 43{,}924 & 43{,}924 & 43{,}924 & 0 & 30.2--39.8 & 111.1\\
Kinova Gen3 & 345, 345, 345, 345, 345, 345, 345 & 6{,}986 & 2--12 & 53{,}982 & 53{,}982 & 52{,}959 & 7{,}697 & 29.4--43.8 & 200.2\\
Flexiv Rizon 4 & 345, 345, 345, 345, 345, 345, 345 & 6{,}998 & 2--14 & 43{,}650 & 43{,}650 & 43{,}649 & 5{,}432 & 25.7--30.4 & 54.9\\
Flexiv Rizon 10 & 345, 345, 345, 345, 345, 345, 345 & 6{,}999 & 2--14 & 43{,}496 & 43{,}496 & 43{,}496 & 5{,}716 & 27.5--31.3 & 54.6\\
\bottomrule
\end{tabular*}\\[2pt]
\parbox{\textwidth}{\footnotesize Only nondegenerate targets are counted. The column Retained joints gives the set that is used for most targets, in the numbering of the 6R chain (345 stands for joints 3, 4, 5). For set D, it has one entry per held joint, 1 to 7, with -- where every target has a continuum of solutions. The rows of set D are totals over the held joints, with the range of the median times and the largest 99th percentile. In Classical, sel., the order of elimination is selected per robot. In Classical, the order of elimination is fixed for all robots.}
\end{table*}

\emph{Targets.} Sets C and D comprise \NCAll\ targets. Set C has 1{,}000 targets for each arm except the CRX, for
which 3{,}000 are used. Set D has 1{,}000 targets for each of the \NCombos\
combinations of a seven-axis arm and a held joint. The angle of the held joint is drawn anew for every target. Because the
reference is too slow to be run on all targets, it is run on the first \NCRef\ of them. For all targets, every
solver is compared with the pool of the distinct valid solutions returned by all solvers. Whether a target is
nondegenerate is decided on this pool with the thresholds that are used for the reference.

When joint~4 of the iiwa or of the Marvin is held, the shoulder and the wrist are two fixed points. The
arm can then rotate about the line through them, and every target admits a continuum of solutions. The solver
reports all \NCSelf\ of these targets as degenerate. A further \NCSingOther\ targets possess a solution at
which the smallest singular value of the Jacobian is below $10^{-5}$ and are therefore degenerate as well.

\emph{Results.} Table~\ref{tab:arms} summarizes the results for the remaining \NCReg\ nondegenerate targets, whose
pool contains \PoolC\ solutions. The proposed solver finds all of these solutions, and the \SCRef\ solutions of
the reference are all found.

\emph{Classical elimination.} The arms of set C and the combinations of set D give
\NCChains\ chains with nondegenerate targets. The classical elimination in fixed order returns no solution for
\NCChainsNone\ of them. In each of these chains, the first two axes intersect or are parallel, or the last three
axes are concurrent. These are the two relations of Section~\ref{sec:special}. The three exceptions are the
Kinova Gen3 and the two Flexiv arms with joint~2 held. The shoulder of these arms is not spherical, so that
neither relation holds, and the classical elimination finds \ClaCFound\ of the \ClaCPool\ solutions. With the order
selected per robot, it finds \FoundCSel\ of the \PoolC\ solutions of sets C and D, and at least one solution is missed for
\MissCSel\ of the targets. Of these targets, \MissCSelGen\ belong to one arm, the Kinova Gen3.

\emph{Retained joints.} The rank test selects joints 3, 4, and 5 for six of the eight six-axis arms. The other two arms fail the rank test for these joints (Section~\ref{sec:fallback}). The rank test
selects joints 2, 3, and 4 for them. For
the seven-axis arms, the selection depends on the held joint, and four of the six sets occur. For \NCOtherKept\
targets, the set listed in Table~\ref{tab:arms} does not pass the rank test, and another set is used. For
\NCFallback\ targets, the rank test fails for all six sets. The fallback is used for them, and it finds all of
their solutions.
Retaining joints 3, 4, and 5 for every arm would require the fallback for
\FixedCFallback\ of the \NCReg\ nondegenerate targets of sets C and D.

\emph{Nearly special geometry.} The Kinova Gen3 accounts for \NCOtherKeptGen\ of the \NCOtherKept\ targets for
which another set is used and for all \NCFallback\ targets of the fallback. In the model of this arm, the axes of
joints 5 and~6 meet at one point, and the axes of joints 6 and~7 meet at another point. The two points are
0.35\,mm apart. The wrist is therefore nearly spherical. If the two points coincided, the wrist would be spherical, as it is for the
Kawasaki RS007L. For that arm, the rank test fails for joints 3, 4, and~5 (Section~\ref{sec:fallback}). With the small
distance, this set nearly fails the test for many targets. A test with joint~3 held and 400 targets confirms this
cause. If the distance is set to zero, the solver uses this set for none of the targets. For the model as it is,
it uses the set for 245 targets. If the distance is enlarged to 3.5\,mm, it uses the set for 350 targets. A nearly special geometry is more
demanding than a special one, because the eigenvalue problem is ill-conditioned but not singular. The solver
nevertheless finds all solutions of all nondegenerate targets of this arm.

\emph{Targets of the fallback.} The \NCFallback\ targets for which the rank test fails for all six sets belong
to the Kinova Gen3 with joint~4 held. Both were generated from configurations in which the arm lies nearly along
the axis of joint~1. Joint~2 is within $5^\circ$ of $0^\circ$ or $180^\circ$, so that the axis of joint~3 is
nearly parallel to the axis of joint~1, and the held joint~4 is within $10^\circ$ of the straight position. Such
a configuration does not decide the outcome alone, because a set passes the rank test for nine other targets of
this chain that were generated from similar configurations. For these two targets, the six sets are rejected for a
numerical reason. The merged system has rank~8 for at least five of the sets, but the condition number that the rank
test examines exceeds its threshold, which is discussed below. This case therefore differs from the failure case of
Section~\ref{sec:exception}, in which at most six equations are independent for every set. The fallback finds all solutions of both targets.

\emph{Threshold of the rank test.} The rank test accepts a set of retained joints if the condition number of the matrix that it examines does not exceed $10^{7}$ (Appendix~\ref{app:eig}).%
\footnote{The threshold only selects the set of retained joints. It does not decide whether a returned solution is
valid, because every returned solution is verified against the target pose. Its value is related to the working
precision and not to a particular robot. With a condition number of $10^{7}$, the eigenvalues keep about nine of
the sixteen digits of double precision. A larger threshold accepts sets whose eigenvalues are too inaccurate for
the solutions to be recovered. A smaller threshold rejects sets that could be used, so that more targets reach
the fallback.}
This value was chosen on sets C and D. With a threshold of $10^{10}$, the solver lost ten
solutions of four targets of the Kinova Gen3 and the Flexiv Rizon~10. For these targets, the condition number is
of the order of $10^{9}$ for joints 3 to~5, whereas it is below $10^{6}$ for joints 2 to~4. An
ill-conditioned set was thus accepted although a well-conditioned one was available. With the threshold of
$10^{7}$, no solution is lost in sets C and D. Sets A and B were not used for this choice. With the same
threshold, all of their solutions are found as well (Sections~\ref{sec:exp-random}
and~\ref{sec:exp-special}).

\emph{Number of solutions.} The CRX has 16 solutions, the largest number that a 6R manipulator can have, for
\CrxSixteen\ of its targets and 12 solutions for \CrxTwelve\ of them. It
should be emphasized that the same program solves all of these arms without any robot-specific setting. They
include an arm with a spherical wrist, an arm with an offset wrist, and a seven-axis arm with an arbitrary
joint held.

\subsection{Computation time}\label{sec:exp-time}
\begin{table}[t]
\centering
\caption{Median time per query for all solutions on a single core, in microseconds}
\label{tab:time}
\footnotesize
\setlength{\tabcolsep}{3pt}
\begin{tabular*}{\columnwidth}{@{\extracolsep{\fill}}llrrr@{}}
\toprule
Method & Implementation & Set A & IRB 140 & CRX-5iA\\
\midrule
Proposed & C++ & 23.2 & 28.3 & 30.6\\
Proposed & Python & 1{,}400 & 1{,}720 & 1{,}780\\
\addlinespace[2pt]
Classical, order selected & Python & 1{,}100 & 1{,}240 & 1{,}340\\
Classical, fixed order & Python & 1{,}010 & --- & ---\\
\bottomrule
\end{tabular*}\\[2pt]
\parbox{\columnwidth}{\footnotesize The classical elimination in fixed order returns no solution for the two arms. The classical variants exist in Python only.}
\end{table}

Table~\ref{tab:time} lists the median time per query of the C++ and the Python implementation of the proposed
solver and of the classical variants, which exist in Python only. The times are given for set A and for two arms.

\emph{Time per query.} Set A is used with ten targets per manipulator, which gives \TimeQueries\ queries with \SolPerQuery\
solutions per query on average. The C++ implementation requires a median of \TimeUsExact\,$\mu$s per query on
a single core. The mean is \TimeMean\,$\mu$s, the 99th percentile is \TimePNN\,$\mu$s, and the maximum is
\TimeMax\,$\mu$s. This corresponds to a rate of approximately \TimeHz\,kHz. The Python implementation of the same algorithm requires \PyNumpy\,ms per query on set~A. A breakdown of the time of the C++
implementation was measured on a sample of these
queries with a mean of \BrkTotal\,$\mu$s. The equations take \BrkCoef\,$\mu$s, the eigenvalue problem with the rank test takes \BrkEig\,$\mu$s, and
the angles $q_3,q_5$ take \BrkRead\,$\mu$s. The angles obtained in closed form take
\BrkClosed\,$\mu$s, and the refinement and the verification take \BrkRefine\,$\mu$s. When the fallback is
used in place of the $16\times16$ problem, the same queries take \TimeTwentyFour\,$\mu$s. The arms of
Table~\ref{tab:arms} have about twice as many solutions per target. For these arms, the median is
\TimeSix\,$\mu$s for the six-axis arms and \TimeSeven\,$\mu$s for the seven-axis arms with one joint held. The
99th percentile is at most \TimeArmsPNN\,$\mu$s. The coefficients that do not depend on the target and the order of the six sets are computed once for each
robot, which takes \InitUs\,ms. For a seven-axis arm, each choice of the held joint and of its angle gives
another 6R manipulator, so that this computation is repeated when the choice changes. Such a change thus costs
\InitUs\,ms and requires no other step.

Since the queries are independent of each other, they can be processed in parallel. A batch of targets is
solved at a rate of \ThrOne\ targets per second on one thread and of \ThrAll\ on the 24
threads of the processor (\ThrCrxAll\ for the CRX).

\emph{Comparison with the classical elimination.} The classical elimination is available in Python only. In
this language, it requires \PyOld\,ms per query on set A with the order selected, compared with the
\PyNumpy\,ms of the proposed solver (Table~\ref{tab:time}). The merged formulation thus costs about one quarter
more time in the same language.

\subsection{Comparison with public solvers}\label{sec:exp-compare}
\emph{Solvers.} Three solvers of Table~\ref{tab:related} are public software that can be called for an arbitrary
manipulator. They are EAIK, IK-Geo, and ssik. We ran them on the targets of sets A and B on the machine that was used for all
experiments. EAIK \citep{ostermeier2025} was used in version 1.2.2. IK-Geo \citep{elias2025} was used in the Rust
implementation of its authors with their settings. These are 200 samples for the one-dimensional search and a grid
of $100\times100$ points for the two-dimensional search. This implementation provides eight kinematic families.
For each manipulator, we selected the most special family that fits the chain or the reversed chain. The
software ssik \citep{srinivasa2026} was used in version 9.1.0, both with its compiled solvers and with its solvers in
Python.\footnote{With version 9.1.0, we observed wrong solutions for manipulators in which the frames of two
parallel joints are not at the same position along their axes. We therefore moved these frames to a common
position before a manipulator was passed to ssik, which leaves the manipulator unchanged. The software was run under
Linux on the same machine, because its compiled solvers are not provided for Windows. An identical single-thread
program runs at the same speed in the two environments to within 5\%.}
Every solver received only the manipulator and the target, and its solutions were evaluated as returned.

\emph{Targets and counting.} Set A is used with ten targets per manipulator, as in Section~\ref{sec:exp-time}. For
this comparison, the reference solutions were computed for all \CmpTargetsA\ queries, of which \CmpRegA\ are
nondegenerate. Sets B1 and B2 are used with their \NA\ and \NB\ nondegenerate targets. As in
Section~\ref{sec:exp-arms}, every solver is compared with the pool of the distinct valid solutions of a target.
The pool consists of the reference solutions and of the valid solutions that any solver returns in addition. It
contains \CmpPoolA\ solutions for set A, \CmpPoolBone\ for set B1, and \CmpPoolBtwo\ for set B2. For sets B1 and
B2, these are the reference solutions of Table~\ref{tab:special-results} and the further valid solutions
mentioned in Section~\ref{sec:exp-special}. A solution of the pool counts as found if the solver returns a joint
vector that satisfies two conditions. Its pose error is below $10^{-6}$, and its angles agree with the solution to
within $10^{-5}$\,rad. Sets A and B are released with the code, together with their targets and pools. Other
solvers can thus be evaluated by the same rule.

\emph{Solutions.} Table~\ref{tab:compare} lists the results. The proposed solver accepts every manipulator and
finds every solution of the three pools. None of the other solvers returns a valid solution that the proposed
solver does not return.
\begin{table*}[t]
\centering
\caption{Comparison with public solvers on the targets of sets A and B}
\label{tab:compare}
\footnotesize
\setlength{\tabcolsep}{3pt}
\begin{tabular*}{\textwidth}{@{\extracolsep{\fill}}lrrrrrrrrrr@{}}
\toprule
 & \multicolumn{3}{c}{Set A} & \multicolumn{3}{c}{Set B1} & \multicolumn{3}{c}{Set B2} & First query,\\
Solver & Accepted & Found & Time ($\mu$s) & Accepted & Found & Time ($\mu$s) & Accepted & Found & Time ($\mu$s) & new manipulator\\
\midrule
Proposed & \CmpRegA & \CmpPoolA & \CmpTimeOursA & \CmpRegBone & \CmpPoolBone & \CmpTimeOursBone & \CmpRegBtwo & \CmpPoolBtwo & \CmpTimeOursBtwo & \CmpFirstOurs\,ms\\
EAIK 1.2.2 & 0 & --- & --- & \CmpEaikAccBone & \CmpEaikFoundBone\rlap{\textsuperscript{a}} & \CmpTimeEaikBone & \CmpEaikAccBtwo & \CmpEaikFoundBtwo\rlap{\textsuperscript{a}} & \CmpTimeEaikBtwo & \CmpFirstEaik\,ms\\
IK-Geo, Rust & \CmpIkgeoAccA & \CmpIkgeoFoundA & \CmpTimeIkgeoA & \CmpIkgeoAccBone & \CmpIkgeoFoundBone & \CmpTimeIkgeoBone & \CmpIkgeoAccBtwo & \CmpIkgeoFoundBtwo & \CmpTimeIkgeoBtwo & None\\
ssik 9.1.0, compiled & \CmpSsikCAccA & \CmpSsikCFoundA & \CmpTimeSsikCA & \CmpSsikCAccBone & \CmpSsikCFoundBone & \CmpTimeSsikCBone & \CmpSsikCAccBtwo & \CmpSsikCFoundBtwo & \CmpTimeSsikCBtwo & \CmpSsikPrep\,s\\
ssik 9.1.0, Python & \CmpSsikPyAccA & \CmpSsikPyFoundA & \CmpTimeSsikPyA & \CmpSsikPyAccBone & \CmpSsikPyFoundBone & \CmpTimeSsikPyBone & \CmpSsikPyAccBtwo & \CmpSsikPyFoundBtwo & \CmpTimeSsikPyBtwo & \CmpSsikPrep\,s\\
\bottomrule
\end{tabular*}\\[2pt]
\parbox{\textwidth}{\footnotesize Accepted is the number of nondegenerate targets whose manipulator the solver accepts. Found is the number of solutions found as returned. The targets have \CmpPoolA\ solutions in set A, \CmpPoolBone\ in set B1, and \CmpPoolBtwo\ in set B2. Time is the median time per query in microseconds on a single core. The last column gives the median time of the first query for a manipulator that the solver has not processed before. For ssik, it is the time for a manipulator without a closed form. \textsuperscript{a}The accepted targets have \CmpEaikPoolBone\ solutions in set B1 and \CmpEaikPoolBtwo\ in set B2.}
\end{table*}

EAIK accepts a manipulator only if it finds a decomposition into subproblems. It rejects all manipulators of set
A. It accepts the manipulators of \CmpEaikAccBone\ of the \NA\ targets of set B1 and of \CmpEaikAccBtwo\ of the
\NB\ targets of set B2. For the accepted targets, it finds \CmpEaikFoundBone\ of \CmpEaikPoolBone\ solutions in
set B1 and \CmpEaikFoundBtwo\ of \CmpEaikPoolBtwo\ in set B2. In set B1, it finds all \CmpEaikGenPool\ solutions
of the general targets. All solutions that it misses belong to special targets, for which it finds
\CmpEaikSpecFound\ of \CmpEaikSpecPool\ solutions.

IK-Geo accepts every manipulator. For set A, it applies the two-dimensional search and finds \CmpIkgeoFoundA\ of
the \CmpPoolA\ solutions (\CmpIkgeoPctA\%). The search ends at a tolerance, so that most of the returned joint
vectors do not reach a pose error of $10^{-6}$. If the pose error is disregarded and the tolerance on the angles
is relaxed to $10^{-3}$\,rad, a returned joint vector lies near \CmpIkgeoNearPctA\% of the solutions. In set B1,
the closed-form families apply to \CmpIkgeoCfTargetsBone\ targets and find \CmpIkgeoCfFoundBone\ of their
\CmpIkgeoCfPoolBone\ solutions. They find all solutions (\CmpIkgeoCfPureFound\ of \CmpIkgeoCfPurePool) if the
manipulator has no intersecting or parallel pair of adjacent axes besides those that define the family. They
lose solutions if it has further such pairs. The one-dimensional search finds \CmpIkgeoOneFoundBone\ of
\CmpIkgeoOnePoolBone\ solutions, and the two-dimensional search finds \CmpIkgeoTwoFoundBone\ of
\CmpIkgeoTwoPoolBone.

The software ssik accepts every manipulator. For set A, it finds all solutions except one. For special geometry,
it loses solutions. Its compiled solvers find \CmpSsikCPctBone\% of the solutions of set B1 and
\CmpSsikCPctBtwo\% of those of set B2. Its solvers in Python find \CmpSsikPyPctBone\% and \CmpSsikPyPctBtwo\%.
The losses of the compiled solvers are concentrated on the special targets of set B1, for which they find
\CmpSsikCSpecFound\ of \CmpSsikCSpecPool\ solutions, compared with \CmpSsikCGenFound\ of \CmpSsikCGenPool\ for
the general targets. These results agree with the observation of Section~\ref{sec:exp-random}. Random
manipulators do not reveal the losses, whereas special geometry does.

\emph{Time per query.} The times of Table~\ref{tab:compare} were measured in one session. For the proposed solver,
EAIK, and ssik, they include the call from Python. This call adds about 2\,$\mu$s to the time of the proposed
solver, which requires \CmpTimeOursLibA\,$\mu$s inside the library for set A in this session. The times of
IK-Geo are measured inside a compiled program. EAIK is the fastest solver for the manipulators that it accepts.
It requires \CmpTimeEaikBone\,$\mu$s and \CmpTimeEaikBtwo\,$\mu$s in sets B1 and B2, which is about half the time
of the proposed solver. The closed-form families of IK-Geo require about \CmpTimeIkgeoCfBone\,$\mu$s. Its
one-dimensional search requires about \CmpMsIkgeoOneBone\,ms, and its two-dimensional search requires
\CmpMsIkgeoTwoA\,ms for set A and \CmpMsIkgeoTwoBone\,ms for set B1. The compiled solvers of ssik require
\CmpTimeSsikCA\,$\mu$s for set A, which is \CmpSsikRatioA\ times the time of the proposed solver. In Python, its solvers take \CmpMsSsikPyMin--\CmpMsSsikPyMax\,ms.

\emph{First query for a new manipulator.} The solvers also differ in the preparation that a new manipulator
requires. The proposed solver computes the coefficients that do not depend on the target
(Section~\ref{sec:exp-time}), and its first query takes \CmpFirstOurs\,ms in total. EAIK requires
\CmpFirstEaik\,ms. IK-Geo requires no preparation once the family is selected. For a manipulator without a
closed form, ssik derives a solver symbolically. This derivation takes a median of \CmpSsikPrep\,s per
manipulator in the three sets. Its result is stored and is reloaded in about one second. For the families with a
closed form, the preparation of ssik takes \CmpSsikPrepOther\,s. The preparation determines the cost when the
manipulator changes between queries. This is the case for a seven-axis arm with one joint held, because every
angle of the held joint gives another 6R manipulator.

\emph{Solvers without public code.} For other general 6R solvers in compiled code, only reported times are
available. The solver of \citet{cao2023} takes 0.45--0.51\,ms. The solver of \citet{liu2007} takes
1.2--2.4\,ms and that of \citet{husty2007} approximately 10\,ms, both as measured by \citet{angerer2013}. These
times were measured on different processors, so that only the order of magnitude can be compared. With this
reservation, the \TimeUs\,$\mu$s of the proposed solver are one order of magnitude below the fastest of them.
The times measured here for IK-Geo and ssik are consistent with the values that their authors report. For
IK-Geo, these values are less than 6\,$\mu$s for a closed form and approximately 19\,ms for the two-dimensional
search \citep{elias2025}. For ssik, they are 10--20\,$\mu$s for a closed form and 0.35--0.7\,ms without
one \citep{srinivasa2026}.

\subsection{Limitations}\label{sec:exp-limits}
The proposed approach has several limitations. First, three statements of this paper rest on experiments
rather than on proofs. The most important one is completeness. The solver is complete for every geometry only
if Conjecture~\ref{conj:rank} holds, and this conjecture is not proved. If it did not hold for a target, the solver would report this target as
degenerate instead of returning its solutions. No such target occurred in the experiments. Likewise, the number of shared equations is proved as a lower bound and is verified only
numerically to be exact for general geometry. The report of a continuum of solutions is also incomplete, as
shown in Section~\ref{sec:exp-special}. Second, there is a numerical limitation. A solution at which the
Jacobian is nearly singular is a nearly multiple root, for which the eigenvalue is computed less accurately.
The solver relies on the general computation of $q_3,q_5$ to obtain such a solution and on the refinement to
restore its accuracy. We ran the Python implementation without the refinement on sets A and B. Its candidates lie
within $10^{-3}$\,rad of every solution, and all except \CmpRawMiss\ of the \CmpPoolAll\ solutions are found even
without the refinement. The refinement thus improves the accuracy of the solutions and does not recover lost
ones. The test
sets contain such solutions down to a smallest singular value of $10^{-5}$, and all of them were found. Closer
to a singularity, however, solutions may merge or be lost. The threshold of the rank test is an empirical value
(Section~\ref{sec:exp-arms}). Third, the comparison with public solvers holds for the versions and settings stated in
Section~\ref{sec:exp-compare}. For IK-Geo, we ran the Rust implementation with a family selected by our program.
Its MATLAB implementation provides further families and was not run. For the solvers without public code, the
comparison of the computation times is based on reported values that were obtained on different hardware.

\section{Conclusion}\label{sec:conclusion}
This paper has presented a unified, fast, and complete algebraic IK solver for 6R manipulators. It rests on two results.
First, the elimination of Raghavan and Roth requires no symbolic derivation, because its matrices follow exactly
from values of the forward kinematics at equally spaced angles. Second, the elimination fails for intersecting
and parallel axes because it creates the equations that it lacks by multiplication, and this cause can be
avoided. When the elimination is arranged from both ends of the kinematic loop, it provides eight equations in
the three retained angles instead of six. With the middle angle fixed, these eight equations determine the
eight products of the sines and cosines of the other two angles uniquely. No solution is lost whenever a rank
test succeeds, and the relations that defeat the classical elimination do not affect the merged system. For
computation, it yields a real $16\times16$ eigenvalue problem whose eigenvalues are the solutions. Because the
kinematic loop can be started at any joint, six sets of retained joints are available, and a rank test selects
one of them for each target. In the one kind of geometry in which all six sets fail, a fallback with one multiplication restores
the rank, and we conjecture that the solver is then complete for every geometry. The same program therefore applies to general manipulators, industrial arms, and
seven-axis arms with one joint held. The test sets cover the combinations of skew, intersecting, and parallel
adjacent axes. On all nondegenerate targets of these sets, the solver found every solution of an independent numerical
reference. On sets A and B, each of three public solvers rejects some manipulators or misses solutions. A query takes \TimeUs\,$\mu$s for general geometry and \TimeArms\,$\mu$s for
commercial six-axis arms.

Future work will address three open questions. The first is a proof of Conjecture~\ref{conj:rank}, which
would make the completeness of the solver independent of the test of the fallback. The second is a
complete test for a continuum of solutions. The third is a description of such continua, which would extend the
solver to redundant arms without holding a joint.

\begin{acks}
The authors thank Professor Joo-Ho Lee of Ritsumeikan University for the counterexample in Section~\ref{sec:exception}, which
led to the present form of Conjecture~\ref{conj:rank}.
\end{acks}

\begin{dci}
The authors declared no potential conflicts of interest with respect to the research, authorship, and/or
publication of this article.
\end{dci}

\begin{funding}
The authors disclosed receipt of the following financial support for the research, authorship, and/or publication
of this article: This work was partially supported by the Japan Society for the Promotion of Science (JSPS)
KAKENHI [grant number JP26K03009].
\end{funding}

\subsection*{\normalsize\sagesf\bfseries Use of generative AI tools}
\begin{refsize}\noindent
The authors used the generative AI model Claude (Anthropic), accessed through the tool Claude Code, throughout
this work. The model assisted in three ways. First, it drafted and revised the text of all sections under the
direction of the authors. Second, it wrote software, namely the implementations of the solver, the scripts of
the experiments, and the scripts that produce the figures. Third, it assisted in the derivations and in their
numerical verification. The authors directed the work, and they reviewed and verified the text, the
derivations, the software, and the results. They take full responsibility for the content of this article.
\end{refsize}

\bibliographystyle{SageH}
\bibliography{refs_ijrr}

\appendix
\makeatletter
\renewcommand{\@seccntformat}[1]{\ifnum\pdfstrcmp{#1}{section}=0 Appendix~\fi\csname the#1\endcsname\quad}
\makeatother
\section{Eigenvalue problems}\label{app:eig}
This appendix gives the eigenvalue problems from which the implementation computes the angle $q_3$ of the
classical method and the angle $q_4$ of the proposed solver. The first subsection concerns the angle $q_3$ of the classical
method. The second and the third subsection derive the eigenvalue problem from which the proposed solver computes
$q_4$. The last subsection gives two details of the implementation.

\subsection{Angle $q_3$ of the classical elimination}\label{app:block}
The computation of Section~\ref{sec:q3} requires 25 matrices and 25 determinants. In
addition, the roots of a polynomial of high degree are sensitive to rounding errors in its
coefficients \citep{wilkinson1963}. Both drawbacks are avoided if the coefficients are read from the matrix instead of
its determinant, because an entry of $\Sigma$ is only of degree one.
With~\eqref{eq:zsub}, such an entry is
\begin{equation}
a+b\cos q_3+c\sin q_3=\tfrac12(b+\ii c)\,z_3^{-1}+a+\tfrac12(b-\ii c)\,z_3.\label{eq:entry}
\end{equation}
The three constants on the left-hand side are complex numbers that belong to this entry. The matrix $\Sigma_{-}$ collects the
coefficients of $z_3^{-1}$ of all entries, $\Sigma_{0}$ their constants, and $\Sigma_{+}$ their coefficients of
$z_3$. Hence
\begin{equation}
\Sigma(q_3)=\Sigma_{-}\,z_3^{-1}+\Sigma_{0}+\Sigma_{+}\,z_3.\label{eq:sigma3}
\end{equation}
The three matrices are constant and belong to $\mathbb C^{12\times12}$. They follow from only three values of $\Sigma(q_3)$ by~\eqref{eq:dftc} with $n=3$,
\begin{equation}
\begin{aligned}
\Sigma_{0}&=\frac13\sum_{j=0}^{2}\Bigl[\Sigma(q_3)\Bigr]_{q_3=2\pi j/3},\\
\Sigma_{\pm}&=\frac13\sum_{j=0}^{2}\Bigl[z_3^{\mp1}\,\Sigma(q_3)\Bigr]_{q_3=2\pi j/3}.
\end{aligned}\label{eq:sigmadft}
\end{equation}
Each value is computed by~\eqref{eq:gdft} as in Section~\ref{sec:q3}. It remains to find the values of $z_3$ at
which the matrix is singular. Multiplying~\eqref{eq:classical} by $z_3$ gives
\begin{equation}
\bigl(\Sigma_{-}+\Sigma_{0}\,z_3+\Sigma_{+}\,z_3^{2}\bigr)\bv v=\bv 0.\label{eq:quad}
\end{equation}
The left-hand side contains a polynomial of degree two in $z_3$ whose coefficients are matrices. The companion
matrix of Section~\ref{sec:q3} has a counterpart for such a polynomial \citep{tisseur2001}. A second
vector $\bv w=z_3\bv v$ turns~\eqref{eq:quad} into an equation of degree one for twice as many unknowns. In block
form, it reads
\begin{equation}
\begin{bmatrix}0&I\\-\Sigma_{-}&-\Sigma_{0}\end{bmatrix}\!
\begin{bmatrix}\bv v\\\bv w\end{bmatrix}
=z_3\begin{bmatrix}I&0\\0&\Sigma_{+}\end{bmatrix}\!
\begin{bmatrix}\bv v\\\bv w\end{bmatrix}.\label{eq:geneig}
\end{equation}
The blocks $I$ and $0$ are the identity matrix and the zero matrix of size $12\times12$. The upper twelve rows state
$\bv w=z_3\bv v$, and the lower twelve rows are~\eqref{eq:quad}. Both matrices are constant and of size
$24\times24$, which is also the size of that companion matrix. Equation~\eqref{eq:geneig} is a
generalized eigenvalue problem, in which $z_3$ is the eigenvalue. It
differs from an ordinary eigenvalue problem only by the matrix on its right-hand side. This matrix stays there,
because $\Sigma_{+}$ need not be invertible, and standard routines accept it \citep{moler1973}.

This problem gives the same values of $z_3$ as Section~\ref{sec:q3}. The determinant of the matrix in~\eqref{eq:quad} is
$z_3^{12}\det\Sigma(q_3)$, which is the polynomial of that section. The finite eigenvalues
of~\eqref{eq:geneig} are therefore the roots of this polynomial, and those with $|z_3|=1$ give the angles $q_3$.
However, no determinant is computed and no polynomial coefficient occurs. \citet{manocha1994} introduced this reduction to an eigenvalue problem for the symbolic matrix. The
implementation that is compared in Section~\ref{sec:exp} uses this problem.

\subsection{Condition on $q_4$ as a matrix singularity}
The solver does not form the polynomials of Section~\ref{sec:compute}. It uses a linear condition that combines
the merged system~\eqref{eq:lin} and the six relations~\eqref{eq:consistent}. It is obtained in three steps.

\emph{Step 1: the variables $z_3$ and $z_5$.} The relations~\eqref{eq:consistent} state that the entries of $\bv x$
are the cosines and sines of two angles and their products. They hold automatically if the cosines and sines are
written with $z_3=e^{\ii q_3}$ and $z_5=e^{\ii q_5}$ by~\eqref{eq:zsub}. The vector $\bv x$ formed with these
expressions satisfies~\eqref{eq:consistent} for every pair of nonzero numbers $z_3$ and $z_5$.

\emph{Step 2: polynomial equations.} Written with $z_3$ and $z_5$, the eight equations
$A(q_4)\,\bv x-\bv b(q_4)=\bv 0$ contain these variables with exponents from $-1$ to $1$. A multiplication by $z_3z_5$ as in~\eqref{eq:gjk} turns them
into the polynomial equations
\begin{equation}
\sum_{j=0}^{2}\sum_{k=0}^{2}\bv a_{jk}(q_4)\,z_3^{j}z_5^{k}=\bv 0.\label{eq:ajk}
\end{equation}
They are of degree two in each variable. Each $\bv a_{jk}$ holds one coefficient for each of the eight equations. The coefficients are of degree one in $\cos q_4$ and
$\sin q_4$. A common root $(z_3,z_5)$ of these eight equations is equivalent to a solution of the merged system that
satisfies the six relations.

\emph{Step 3: multiplication.} A common root $(z_3,z_5)$ of the eight equations is detected as in
Section~\ref{sec:sigma}. The monomials are regarded as unknowns, and further equations are obtained by
multiplication. One multiplication would suffice for a condition on $q_4$. The eight equations and their products
with $z_3$ are 16 equations for the 12 monomials $z_3^{j}z_5^{k}$ with $j\le3$ and $k\le2$. As there are more
equations than unknowns, they have a nonzero solution only at particular values of $q_4$. However, the problem
for $q_4$ that results from them is of size~24, whereas a general 6R manipulator has only 16 solutions. This
problem is larger than necessary, and it has additional roots that are not solutions. The solver therefore uses
one multiplication only as the fallback (Section~\ref{sec:exception}). For the $16\times16$ problem, we multiply
each equation by four \emph{multipliers}, which are the products of $1$ or $z_3$ with $1$ or $z_5$. The
resulting 32 equations are linear in the 16 monomials $z_3^{j}z_5^{k}$ with $j,k\le3$, which form a vector
$\bv n$. With twice as many equations as unknowns, they reduce to a square problem of size~16, which has one
eigenvalue for each of the 16 solutions (Appendix~\ref{sec:sixteen}). The following array shows
these monomials. The four frames mark the nine monomials of the original equations and of the equations
multiplied by $z_3$, by $z_5$, and by $z_3z_5$. Multiplying by $z_3$ shifts the frame by one row, and
multiplying by $z_5$ shifts it by one column.
\begin{equation}
\begin{tikzpicture}[baseline=(current bounding box.center), every node/.style={inner sep=1.5pt}]
\foreach \j/\zj in {0/,1/z_3,2/z_3^2,3/z_3^3}
  \foreach \k/\zk in {0/,1/z_5,2/z_5^2,3/z_5^3}
    \node[minimum width=9mm, minimum height=3.6mm] (m\j\k) at (1.2*\k,-0.52*\j) {$\zj\zk$};
\node at (m00) {$1$};
\begin{scope}[on background layer]
\node[draw=keyline, fill=keyfill, line width=0.6pt, rounded corners=2pt, inner xsep=1.5pt, inner ysep=1pt,
      fit=(m00)(m22)] (w0) {};
\end{scope}
\node[draw=neutral, dashed, line width=0.6pt, rounded corners=2pt, inner xsep=3.5pt, inner ysep=2.5pt,
      fit=(m10)(m32)] (w1) {};
\node[draw=violet, line width=0.6pt, dash pattern=on 3pt off 1.4pt on 0.8pt off 1.4pt, rounded corners=2pt,
      inner xsep=5.5pt, inner ysep=4pt, fit=(m01)(m23)] (w2) {};
\node[draw=black!65, densely dotted, line width=0.7pt, rounded corners=2pt, inner xsep=7.5pt, inner ysep=5.5pt,
      fit=(m11)(m33)] (w3) {};
\node[text=keyink, anchor=east] at ($(m00.west)+(-0.28,0)$) {Original};
\node[text=neutral, anchor=east] at ($(m30.west)+(-0.28,0)$) {Times $z_3$};
\node[text=violet, anchor=west] at ($(m03.east)+(0.32,0)$) {Times $z_5$};
\node[text=black!65, anchor=west] at ($(m33.east)+(0.32,0)$) {Times $z_3z_5$};
\end{tikzpicture}\label{eq:array16}
\end{equation}
The 32 equations read
\begin{equation}
M(q_4)\,\bv n=\bv 0,\qquad M=M_0+M_c\cos q_4+M_s\sin q_4,\label{eq:M}
\end{equation}
with three constant matrices in $\mathbb C^{32\times16}$. At the angle $q_4$ of an IK solution, the eight
equations~\eqref{eq:ajk} have the
common root $(z_3,z_5)$ of this solution. The vector $\bv n$ of the 16 monomials at this root satisfies all 32
equations, and it is not zero because its first entry is~$1$. \emph{Hence $M(q_4)$ has a nonzero null vector at the
angle $q_4$ of every IK solution.}

This is the linear condition that combines~\eqref{eq:lin} and~\eqref{eq:consistent}. The converse holds for
general geometry and follows from a count of eigenvalues in the next subsection.

\subsection{Square problem by a reference angle}\label{sec:sixteen}
The matrix $M(q_4)$ of~\eqref{eq:M} has twice as many rows as columns. To obtain a square problem, we choose a reference angle
$q^*$ at which $M(q^*)$ has full column rank. Let the columns of $N_*\in\mathbb C^{32\times16}$ form an
orthonormal basis of the left null space of $M(q^*)$, which is computed by a QR factorization. The resulting square matrix
\begin{equation}
S(q_4)=N_*^{\mathsf H}M(q_4)\in\mathbb C^{16\times16}\label{eq:S}
\end{equation}
has two properties, where $N_*^{\mathsf H}$ is the conjugate transpose of $N_*$. First, $M(q_4)\bv n=\bv0$ implies $S(q_4)\bv n=\bv0$, so that $S$ is singular wherever $M$
has a null vector. Second, $S$ vanishes at $q^*$, because the columns of $N_*$ are orthogonal to the columns of
$M(q^*)$. Hence $S(q_4)=N_*^{\mathsf H}\bigl(M(q_4)-M(q^*)\bigr)$, in which the constant matrix $M_0$ cancels. Let
$\psi=(q_4-q^*)/2$, $S_c=N_*^{\mathsf H}M_c$, and
$S_s=N_*^{\mathsf H}M_s$. Both $\cos q_4-\cos q^*$ and $\sin q_4-\sin q^*$ contain the factor
$2\sin\psi$, so that
\begin{equation}
\begin{aligned}
S(q_4)&=2\sin\psi\,\bigl(\cos\psi\,R-\sin\psi\,U\bigr),\\
U&=\cos q^*\,S_c+\sin q^*\,S_s,\\
R&=-\sin q^*\,S_c+\cos q^*\,S_s .
\end{aligned}\label{eq:pencil}
\end{equation}
The factor $\sin\psi$ vanishes at $q_4=q^*$. This zero is introduced by the projection and carries no information
about the solutions. The zeros of interest are those of the second factor. They satisfy
$\det(R-\tan\psi\,U)=0$. Hence
\begin{equation}
q_4=q^*+2\arctan\lambda,\quad \lambda\ \text{a real eigenvalue of}\ U^{-1}R .
\label{eq:eig}
\end{equation}
We refer to the pair $(R,U)$ as the pencil and call it regular if $\det(R-\lambda U)\neq0$ for at least one
value of $\lambda$. Otherwise we call it singular. In the terms of Section~\ref{sec:special}, the matrix
$R-\lambda U$ of a singular pencil is identically rank deficient, and so is $S(q_4)$. The rank test of
Section~\ref{sec:fallback} tests this property numerically for each target.
Since $U=-\tfrac12S(q^*+\pi)$, the matrix $U$ is invertible unless $q^*+\pi$ is itself a root, in which case
another reference angle is chosen. The value $\lambda=\infty$ corresponds to the angle $q^*+\pi$, and no
other angle plays a special role. The rank test accepts a reference angle only if the condition number of $U$ does not exceed $10^{7}$
(Sections~\ref{sec:exp-checks} and~\ref{sec:exp-arms}).
The problem is therefore solved as a standard eigenvalue problem, which is less expensive than the QZ
algorithm \citep{moler1973} required for a generalized one. A real eigenvalue $\lambda$ corresponds to the point
$z_4=e^{\ii q^*}(1+\ii\lambda)/(1-\ii\lambda)$ on the unit circle of $z_4$.

\emph{Every solution is an eigenvalue.} By the previous subsection, the matrix $M(q_4)$ has a null vector at
the angle $q_4$ of every IK solution, and so has $S(q_4)$. This also holds for a solution with complex angles.
Consequently, every real or complex IK solution gives an eigenvalue whenever $U$ is invertible. This
property does not depend on the condition $D(q_4)\neq0$. Conversely, $\det(R-\lambda U)$ is a polynomial of
degree 16 in $\lambda$, so that there are exactly 16 eigenvalues. A general 6R problem has 16 solutions,
and each of them contributes one eigenvalue. For general geometry, the 16 solutions therefore contribute all 16
eigenvalues, so that every eigenvalue is a solution. In other
words, the 16 eigenvalues of a $16\times16$ matrix are the 16 solutions of the IK problem, and the real
eigenvalues are its real solutions. This count proves the converse statement of Section~\ref{sec:linsys}. If $A(q_4)$
is nonsingular and $\bv x$ satisfies~\eqref{eq:consistent}, the eight equations~\eqref{eq:ajk} have a common root,
and $M(q_4)$ has a null vector. The angle
$q_4$ is then an eigenvalue and therefore belongs to an IK solution. Sixteen is the minimal size. \citet{kohli1993}, \citet{liu2007}, and \citet{cao2023} attain it by different eliminations. In the merged formulation, it follows from the
merged system by a single QR factorization. When special geometry reduces the number of solutions below 16, one of two cases occurs. In the first, the
pencil possesses surplus eigenvalues, which are rejected by the tests of Appendix~\ref{app:rest}.
In the second case, the pencil is singular, and another set of retained joints is used (Section~\ref{sec:fallback}).

\emph{Singular pencil with a matrix $A(q_4)$ of full rank.} The pencil can be singular although $A(q_4)$
has rank~8. An example is an arm whose first two axes intersect and whose wrist is spherical, such as the Kawasaki RS007L. The equations of Section~\ref{sec:linsys} then still determine $q_4$, and the loss of rank occurs only in the reduction to a square problem. The
matrix $A(q_4)$ of this arm has rank 8 when joints 3, 4, and 5 are retained. The 32 rows of $M$ are then
independent functions. Nevertheless, $S(q_4)$ is identically rank deficient, with rank at most 12. The reason is that there exist four functions $w(q_3,q_5)$ for which $w$,
$w\cos q_4$, and $w\sin q_4$ are all linear combinations of the multiplied equations. These functions vanish at
the wrist singularity $q_5\in\{0,\pi\}$ for every $q_3$. Each such function gives three combinations of the
multiplied equations that differ only by the factors $1$, $\cos q_4$, and $\sin q_4$. The projection relies on
the dependence on $q_4$ and cannot separate them. As a consequence, $S(q_4)$ loses four dimensions of
rank at every angle, although each of its building blocks has full rank. We examined two arms with joints 3, 4, and 5 retained, the Kawasaki RS007L and the UFACTORY Lite~6. For both
of them, $A(q_4)$ has rank 8, the matrix $M(q_4)$ has rank 16, and its 32 rows are independent
functions. Nevertheless, $S(q_4)$ has rank 12 at every angle tested, and the solver uses joints 2, 3, and 4 for
these arms. The matrix $S(q_4)$ has rank 16 for the ABB IRB~140, the UR3e, and the FANUC CRX-5iA, for which joints
3, 4, and 5 are therefore used.

\emph{Regular pencil with an identically rank-deficient $A(q_4)$.} The converse also occurs. For the manipulators of
Section~\ref{sec:exception} with targets that do not coincide with the base frame, four of the six sets have only
six independent equations, so that $A(q_4)$ is identically rank deficient. At least three of these four sets
nevertheless pass the rank test. The rank test and the rank of $A(q_4)$ are therefore not equivalent, and the
solver relies on the test alone.

\subsection{Form used by the solver}\label{app:fallback}\label{app:real}
\emph{Real multipliers.} This paper writes all equations with the complex variables $z=e^{\ii q}$. This choice
serves the presentation only. It gives the classical method, the merged formulation, and the fallback one common
notation, in which a multiplication is a shift of monomials. The solver itself does not use complex numbers. It
replaces the multipliers $1$ and $z$ of an angle $q$ by the two half-angle functions $\cos(q/2)$ and
$\sin(q/2)$. They are combinations of $z^{-1/2}$ and
$z^{1/2}$ and thus differ from combinations of $1$ and $z$ only by the common factor $z^{-1/2}$. The purpose of this
factor is to keep all quantities real. An equation of degree one in $\cos q$ and $\sin q$ contains the powers
$z^{-1}$, $1$, and $z$. Multiplied by $z^{\pm1/2}$, it contains the powers $z^{\pm1/2}$ and $z^{\pm3/2}$, which
occur in pairs with opposite exponents. Each pair combines into a cosine and a sine with real coefficients. The
four multipliers are then the products of $\cos(q_3/2)$ or $\sin(q_3/2)$ with $\cos(q_5/2)$ or $\sin(q_5/2)$. The 16
unknowns are the products of the entries of $\bv h(q_3)$ and $\bv h(q_5)$ with
$\bv h(q)=(\cos(q/2),\,\sin(q/2),\,\cos(3q/2),\,\sin(3q/2))^\top$. The matrix $M$ has the form~\eqref{eq:M} with
real constant matrices, and all matrices formed from it are real as well. The angle $q_4$ of a solution is then a real
eigenvalue of a real $16\times16$ matrix.

\emph{Fallback.} The fallback of Section~\ref{sec:exception} multiplies the rows by $1$ and by $z_3$. The solver
uses the two multipliers $\cos(q_3/2)$ and $\sin(q_3/2)$ instead, for the same reason. The rows
of~\eqref{eq:sixA} and~\eqref{eq:sixB} multiplied by the two functions are linear in the
12 real unknowns $\bv h(q_3)\otimes\bv\phi(q_5)$, and all coefficients are real. A fixed random matrix combines these rows into
12 rows. With a reference angle $\delta$, $q_4=\delta+\varphi$, and $\mu=\cot(\varphi/2)$, the resulting $12\times12$ matrix is quadratic in
$\mu$. Its real eigenvalues give the candidates for $q_4$. They follow from the real $24\times24$ companion
matrix of this matrix polynomial \citep{tisseur2001,mackey2006}.

\section{Remaining joint angles}\label{app:rest}
This appendix details Section~\ref{sec:rest}. Once a root $q_4$ has been computed, the remaining angles are obtained in two steps.

\emph{Angles $q_3$ and $q_5$.} At a root $q_4$, we form the matrix $H(q_4)$ of the merged
system~\eqref{eq:lin} from all rows of~\eqref{eq:sixA} and~\eqref{eq:sixB}, which is of size $12\times9$ in general. If its rank
is 9, the root does not correspond to a solution and is discarded. If its rank is 8, its null vector is scaled
so that its first entry equals one, which gives $(1,\bv x)$. If $\bv x$ satisfies~\eqref{eq:consistent} to
within $10^{-6}$, the angles follow as $q_3=\operatorname{atan2}(x_2,x_1)$ and
$q_5=\operatorname{atan2}(x_4,x_3)$.
This is the case encountered for the vast majority of the roots.

In the remaining cases, the null vector is not used. The rank of $H(q_4)$ is below 8 when several solutions
share the same $q_4$ or when $q_4$ is a zero of $D$. Furthermore, when $A(q_4)$ is nearly singular, the null
vector amplifies the rounding error of the eigenvalue by the condition number of $A$. It then fails the
test of the six relations~\eqref{eq:consistent} although the root is valid. In these cases, we exploit the fact that the equations take the
form $E(q_3)\,\bv\phi(q_5)=\bv0$ for a known $q_4$. Here, $E$ is a matrix with three columns whose entries are
of degree one in $\cos q_3$ and $\sin q_3$. Three fixed linear combinations of its rows give a $3\times3$ matrix
of the same kind. The angles $q_3$ at which it is singular follow from a $6\times6$ eigenvalue problem of the
form~\eqref{eq:geneig}. The angle $q_5$ then follows from
the null space of $E(q_3)$, which defines a conic when it is two-dimensional. A solution satisfies these equations
to the accuracy with which the eigenvalue is known, without amplification. Since the roles of $q_3$ and $q_5$
can be exchanged, the better conditioned of the two $6\times6$ problems is used.

\emph{Angles $q_1$, $q_2$, and $q_6$.} With $X=L_3L_4L_5$ known, the axis of joint~6
as seen from frame~2 is known. We denote it by $(\bv v_u,\bv v_p)$. Its location in the base frame, denoted by
$(\bv w_u,\bv w_p)$, is obtained from $W$. Equation~\eqref{eq:A} states that the transform
$R_z(q_1)F_1R_z(q_2)$ carries $(\bv v_u,\bv v_p)$ to $(\bv w_u,\bv w_p)$. A rotation about the axis of
joint~1 leaves four numbers unchanged. Two of them are the components of the direction and of the point along
this axis. The other two are the squared distance of the point from the origin and the scalar product of the
point and the direction. Equating
these four numbers for $F_1R_z(q_2)(\bv v_u,\bv v_p)$ and for $(\bv w_u,\bv w_p)$ eliminates $q_1$ and yields
four equations that are linear in $\cos q_2$ and $\sin q_2$. In general, they determine $q_2$ uniquely. The angle $q_1$ follows from an $\operatorname{atan2}$ operation, and $q_6$
from the remaining rotation about the $z$ axis. The four equations have rank one when the axes
of joints~6, 1, and~2 are concurrent or all parallel in the target pose. They then admit two values of $q_2$,
and both are kept.

\emph{Refinement and validation.} Each candidate is refined by Gauss--Newton steps on the twelve entries of the
pose error. Seven steps are performed in general, and up to 30 for a candidate that has not converged.
A candidate is accepted if its pose error is below $10^{-8}$. A returned solution is therefore always correct,
which allows the tests that select the candidates to be permissive. In contrast, completeness
rests on three conditions, which the solver checks numerically. First, the pencil of Appendix~\ref{app:eig}
must be regular, so that the angle $q_4$ of every solution is an eigenvalue. Second, for each $q_4$ the matrix
$A(q_4)$ must have rank 8 or the matrix polynomial $E$ must not be identically rank deficient, so that all pairs $(q_3,q_5)$ are found.
Third, the four equations for $q_2$ must have rank at least one, so that $q_2$ is determined.

\end{document}